\documentclass{article}
\usepackage{tabularx}
\PassOptionsToPackage{hyphens}{url}
\PassOptionsToPackage{numbers,sort&compress}{natbib}
\usepackage[preprint]{neurips_2026}
\usepackage {graphicx}
\usepackage{forest}
\usepackage{forest}
\usepackage{xcolor}   
\usepackage{tikz}
\usepackage{tikz-qtree}
\usepackage{amssymb}
\usepackage{type1cm}
\usetikzlibrary{
    trees,
    decorations.text,
    math,
    calc,
    positioning,
    arrows.meta
}
\definecolor{Red}{RGB}{190,20,42}
\definecolor{CY}{RGB}{233,246,254}

\usepackage[utf8]{inputenc} 
\usepackage[T1]{fontenc}    
\usepackage{hyperref}       
\usepackage{url}            
\usepackage{booktabs}       
\usepackage{amsfonts}       
\usepackage{nicefrac}       
\usepackage{microtype}      
\usepackage{array}
\usepackage{longtable}

\title{Recursive Self-Improvement for Chip Design: From AI-Assisted EDA Toward the Compute Flywheel}

\makeatletter
\author{%
  \renewcommand{\@makefnmark}{\hbox{\textsuperscript{\normalfont\@thefnmark}}}%
  Biao Shi\textsuperscript{1}\thanks{Equal contribution.},
  Zhongxin Huang\textsuperscript{1}\footnotemark[1],
  Xing Zhang\textsuperscript{1}\footnotemark[1],
  Ke Sun\textsuperscript{2},
  Chao Gao\textsuperscript{3}\\
  \bf Fengshuo Bai\textsuperscript{4},
  Lei Ma\textsuperscript{5},
  Yanna Wang\textsuperscript{1},
  Hongming Zhang\textsuperscript{1}\thanks{Corresponding authors.},
  Bo Xu\textsuperscript{1}\footnotemark[2]
  \\[6pt]
  \textsuperscript{1} Institute of Automation, Chinese Academy of Sciences \\
  \textsuperscript{2} University of Alberta \\
  \textsuperscript{3} Edmonton Research Center, Huawei Canada \\
  \textsuperscript{4} Shanghai Jiao Tong University \\
  \textsuperscript{5} Peking University \\
  \texttt{\{hongming.zhang, boxu\}@ia.ac.cn}
}
\makeatother

\begin{document}

\maketitle

\begin{abstract}

Compute is a core pillar of artificial intelligence, making increasingly capable and energy-efficient chips essential for continued scaling. Rising hardware complexity, full-flow verification demands, and expensive, irreversible advanced-node tape-outs severely strain engineering capacity. Relieving this pressure calls for autonomous design systems that improve the machinery producing their own improvements, moving beyond AI-assisted electronic design automation (EDA) toward Recursive Self-Improvement (RSI). However, RSI has been studied primarily in virtual domains where feedback is inexpensive but rarely grounded in physical outcomes. By contrast, chip design combines editable and executable design representations with external verification mechanisms to provide objective and reproducible engineering feedback. In this survey, we first distinguish \emph{evolution}, \emph{self-improvement}, and \emph{recursion}, trace the development of RSI from self-reproducing automata to agentic code self-rewriting, and formalize its \emph{weak} and \emph{strong} forms according to whether the meta-level improvement process itself evolves. We then propose an L0--L5 hierarchy of chip design automation, in which L5 denotes a design agent that can modify and retain its own strategies, workflows, tools, code, and memory. From a review of eight application domains, we further distill four environmental factors that explain why chip design is especially well suited to this pursuit. Mapping academic and industrial systems onto this hierarchy, we find that first-order loops over design artifacts are relatively mature and that weak second-order evolution has begun to appear, whereas strong second-order RSI remains an open objective that depends as much on protected verification boundaries as on stronger models. Finally, we review benchmarks for measuring recursive improvement, analyze failure modes specific to self-modifying loops and the governance mechanisms that bound them, and discuss the compute flywheel as a longer-term feedback loop between design capability and computing hardware.

\end{abstract}



\clearpage
\setcounter{secnumdepth}{3} 
\setcounter{tocdepth}{3}
\tableofcontents
\clearpage

\section{Introduction}

\begin{figure}[htbp]
    \centering
    \includegraphics[trim=29.3bp 0bp 19.3bp 0bp,clip,width=\linewidth]{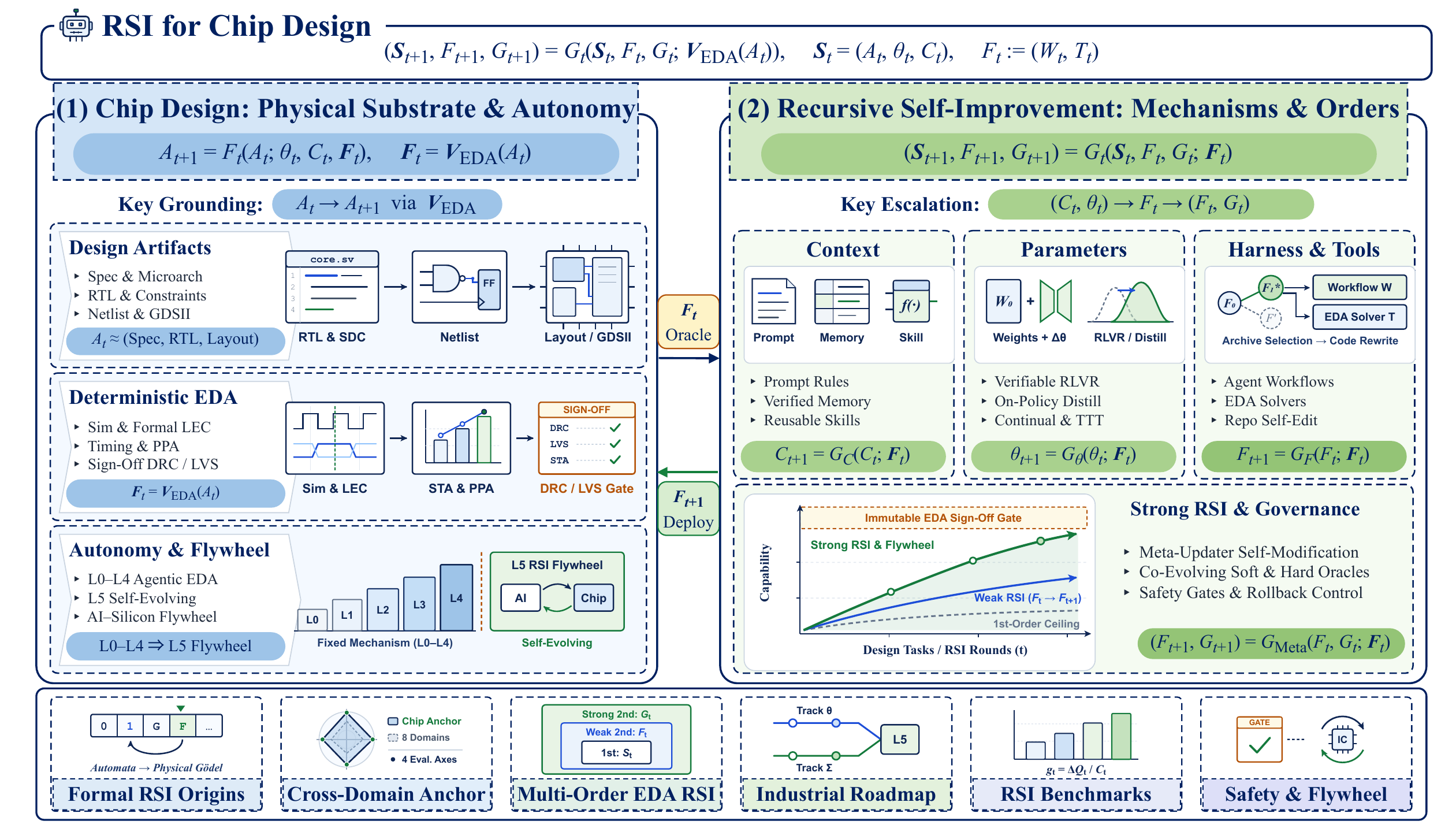}
    \caption{Overview of Recursive Self-Improvement (RSI) for chip design. Panel (1) depicts design artifacts $A_t \to A_{t+1}$ spanning specifications, RTL, netlists, and GDSII layouts, each grounded by deterministic EDA verification $V_{\mathrm{EDA}}$, with autonomy rising from fixed-mechanism L0--L4 toward the L5 AI-silicon flywheel. Panel (2) illustrates RSI mechanisms driven by EDA feedback, escalating from first-order context and parameter updates to weak second-order evolution of agent harnesses and EDA tools ($F_t \to F_{t+1}$) and strong second-order meta-updater evolution ($G_t \to G_{t+1}$) under immutable sign-off gates and rollback control. The bottom strip maps the six themes of this survey, from RSI origins and cross-domain anchors to multi-order EDA RSI, industrial roadmaps, benchmarks, and safety governance.}
    \label{fig:suy_fig}
\end{figure}

Chips are the hardware foundation of modern computing and information systems, performing key functions such as computation, storage, and communication. Their design quality directly affects system performance, energy consumption, and implementation cost~\cite{hennessy2019new}. The rapid growth of artificial intelligence, big data and cloud computing has continuously raised the requirements on hardware computing capability, data throughput, and energy efficiency~\cite{sze2017efficient,wang2014bigdatabench,ferdman2012clearing,lin2018architectural}. Chip design must translate requirements into physical implementations that satisfy functional specifications and process constraints while balancing mutually constrained objectives such as performance, power, and area (PPA). Because local modifications propagate across design levels through structural, interconnect, and timing relationships, chip design typically requires multiple rounds of analysis, verification, and revision to narrow the gap between design objectives and actual results~\cite{ajayi2019toward}. This rising complexity has driven the development of electronic design automation (EDA)~\cite{gajski1983guest}.

EDA tools apply algorithms to logic synthesis, simulation and verification, physical design, and testing, progressively transforming design descriptions into chip layouts that satisfy manufacturing requirements~\cite{macmillen2000industrial}. Although these tools turn many design, analysis, and verification operations into executable computational processes, designers must still propose design solutions, identify bottlenecks from feedback, select modification directions, and coordinate subsequent experiments~\cite{gusmao2022exploiting,cirstea2024digital}. As design scale grows, this manual decision-making and the repeated iterations have become a major bottleneck in chip development. Chip design automation therefore needs to extend to solution generation, feedback analysis, and iterative decision-making, so that systems can adjust designs from execution results and produce implementations that satisfy design constraints with less trial and error.

Large language models (LLMs) provide a new technological foundation for autonomous iterative chip design. Combined with task planning, external tool interfaces, and execution feedback, they yield agents that can organize and execute design tasks, propose candidate modifications from design requirements and execution feedback, and adjust subsequent solutions according to the results~\cite{wu2024chateda,thakur2023autochip}. Chip design also offers relatively well-defined evaluation criteria. Given specified design requirements, process conditions, and tool configurations, the functional behavior of candidate solutions can be verified through executable checks. Performance, power, and area can then be quantified by design tools, and physical implementations must satisfy explicit design rules~\cite{kumar2014rtl2rtl,rovinski2020bridging}. Digital representations further allow modifications to be evaluated and rolled back before tape-out, with validated versions retained as starting points for later exploration. 
Therefore, combining LLM-generated improvement solutions with EDA execution and verification enables chip design to form a continuous loop of generation, execution, verification, and optimization. Existing studies have incorporated compilation, simulation, and physical design feedback into LLM-driven workflows, demonstrating the feasibility of iterative design revision and workflow configuration optimization~\cite{ghose2025orfs}.

On this basis, chip design automation can also be extended to the continuous improvement of the design system itself. Beyond producing a new design version, each iteration yields experience about problem diagnosis, solution selection, and tool use~\cite{alrabah2026chipmem}. When such experience shapes design decisions in later projects and changes how the system develops and evaluates improvements, the design process becomes a process of accumulating design capability. Recursive Self-Improvement (RSI) offers a research perspective on this development by bringing the mechanisms that generate improvements into the scope of optimization~\cite{zelikman2023self}. Early RSI research primarily focused on theoretical issues such as self-reproducing automata, self-modifying programs, and formal mechanisms for self-improvement. Its engineering realization was constrained by proposal generation, execution environments, evaluation reliability, and the verification of modifications~\cite{von1966theory,schmidhuber2007godel}. The combination of LLMs and chip design provides such an environment. Chip design has a highly open optimization space spanning RTL implementations, microarchitectures, design constraints, and physical layouts, requiring agents to continuously explore and improve their problem-solving strategies. It also has a mature EDA toolchain in which simulation, formal verification, logic equivalence checking, static timing analysis (STA), design rule checking (DRC), and layout versus schematic (LVS) return observable results and reproducible verification feedback at different levels. This acceptance signal is far more rigid than the subjective or learned evaluators on which many open-ended tasks rely. Chip design is therefore suited not only to studying how agents perform complex engineering tasks autonomously but also to investigating how externally verifiable feedback can constrain and drive the improvement of the agents themselves.

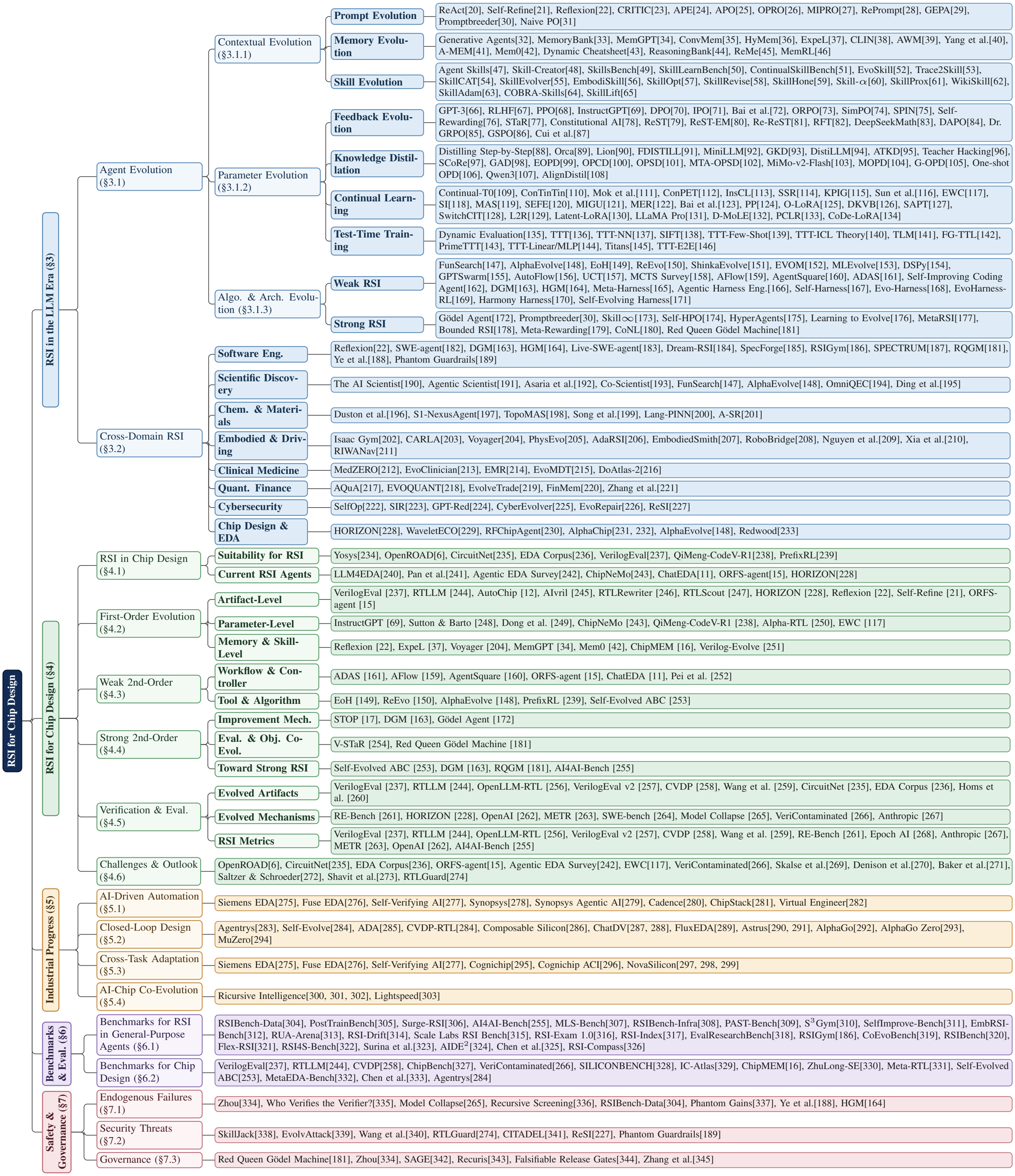
\begin{figure}[p]
\centering
\begingroup
\hypersetup{hidelinks}
\makeatletter
\def\NAT@cmprs{0}
\patchcmd{\pgfmergesubpicture}
  {\pgflowlevelobj{\pgftransformshift{\pgfqpoint{\the\pgf@subpicminx}{\the\pgf@subpicminy}}}{\pgfqbox\pgf@hbox}}
  {\pgfscope
     \pgftransformshift{\pgfqpoint{\the\pgf@subpicminx}{\the\pgf@subpicminy}}%
     \pgfqboxsynced{\pgf@hbox}%
   \endpgfscope}
  {}
  {\PackageError{hierarchy-links}{Unable to patch tikz-qtree link placement}{Check the installed tikz-qtree version.}}
\makeatother
\definecolor{tRootFill}{HTML}{132B54}
\definecolor{tRootBorder}{HTML}{0B1C38}
\definecolor{tCh4Fill}{HTML}{DFECF7}
\definecolor{tCh4Node}{HTML}{F2F7FC}
\definecolor{tCh4Line}{HTML}{5B89B5}
\definecolor{tCh4Text}{HTML}{16324F}
\definecolor{tCh5Fill}{HTML}{E1F0E4}
\definecolor{tCh5Node}{HTML}{F3FAF4}
\definecolor{tCh5Line}{HTML}{5D9B6B}
\definecolor{tCh5Text}{HTML}{1A3A22}
\definecolor{tCh6Fill}{HTML}{FBEFD9}
\definecolor{tCh6Node}{HTML}{FEF9F0}
\definecolor{tCh6Line}{HTML}{C5893D}
\definecolor{tCh6Text}{HTML}{4D310D}
\definecolor{tCh7Fill}{HTML}{EBE5F6}
\definecolor{tCh7Node}{HTML}{F7F4FC}
\definecolor{tCh7Line}{HTML}{886AB0}
\definecolor{tCh7Text}{HTML}{311F4B}
\definecolor{tCh8Fill}{HTML}{F8E5E7}
\definecolor{tCh8Node}{HTML}{FDF4F5}
\definecolor{tCh8Line}{HTML}{BC6B75}
\definecolor{tCh8Text}{HTML}{4D1D24}
\newcommand{\vnode}[2]{\rotatebox{90}{\parbox{#1}{\centering #2}}}
\newcommand{\hierarchyref}[1]{\hyperref[#1]{\S\ref*{#1}}}
\newcommand{\nodefont}{\fontsize{5.9pt}{6.9pt}\selectfont}
\newcommand{\nodefontB}{\fontsize{5.9pt}{6.9pt}\selectfont\bfseries}
\newcommand{\leaffont}{\fontsize{5.5pt}{6.4pt}\selectfont}
\vspace*{-1.5cm}
\newsavebox{\hierarchybox}
\sbox{\hierarchybox}{%
\scalebox{0.95}{%
\begin{tikzpicture}
\tikzset{
  grow'=right,
  level distance=23.0mm,
  level 1/.style={level distance=7.7mm},
  level 2/.style={level distance=10.6mm},
  level 3/.style={level distance=23.0mm},
  level 4/.style={level distance=22.6mm},
  level 5/.style={level distance=20.4mm},
  sibling distance=0.50mm,
  basebox/.style={
    line width=0.47pt,
    rounded corners=1.8pt,
    anchor=west,
    inner sep=1.7pt,
    align=left,
    font=\nodefont
  },
  every tree node/.style={basebox, text width=1.90cm, draw=tCh5Line, fill=tCh5Node, text=tCh5Text},
  rootnode/.style={
    draw=tRootBorder,
    line width=0.58pt,
    rounded corners=2.2pt,
    fill=tRootFill,
    text=white,
    text width=,
    inner sep=2.55pt,
    anchor=west,
    align=center,
    font=\nodefontB
  },
  vlevel1/.style={
    line width=0.55pt,
    rounded corners=1.8pt,
    anchor=west,
    text width=,
    inner sep=1.9pt,
    align=center,
    font=\nodefontB
  },
  ch4lvl1/.style={vlevel1, draw=tCh4Line, fill=tCh4Fill, text=tCh4Text},
  ch4node/.style={basebox, text width=1.93cm, draw=tCh4Line, fill=tCh4Node, text=tCh4Text},
  ch4para/.style={basebox, text width=1.68cm, draw=tCh4Line, fill=tCh4Fill, text=tCh4Text, font=\nodefontB},
  ch4leafW/.style={basebox, line width=0.4pt, text width=15.4cm, draw=tCh4Line, fill=tCh4Fill, text=black!88, font=\leaffont},
  ch4cite/.style={basebox, line width=0.4pt, text width=11.1cm, draw=tCh4Line, fill=tCh4Fill, text=black!88, font=\leaffont},
  ch4citeB/.style={basebox, line width=0.4pt, text width=13.1cm, draw=tCh4Line, fill=tCh4Fill, text=black!88, font=\leaffont},
  ch5lvl1/.style={vlevel1, draw=tCh5Line, fill=tCh5Fill, text=tCh5Text},
  ch5node/.style={basebox, text width=1.90cm, draw=tCh5Line, fill=tCh5Node, text=tCh5Text},
  ch5leaf/.style={basebox, line width=0.4pt, text width=13.1cm, draw=tCh5Line, fill=tCh5Fill, text=black!88, font=\leaffont},
  ch5leafW/.style={basebox, line width=0.4pt, text width=15.4cm, draw=tCh5Line, fill=tCh5Fill, text=black!88, font=\leaffont},
  ch6lvl1/.style={vlevel1, draw=tCh6Line, fill=tCh6Fill, text=tCh6Text},
  ch6node/.style={basebox, text width=1.93cm, draw=tCh6Line, fill=tCh6Node, text=tCh6Text},
  ch6leafW/.style={basebox, line width=0.4pt, text width=15.4cm, draw=tCh6Line, fill=tCh6Fill, text=black!88, font=\leaffont},
  ch7lvl1/.style={vlevel1, draw=tCh7Line, fill=tCh7Fill, text=tCh7Text},
  ch7node/.style={basebox, text width=1.93cm, draw=tCh7Line, fill=tCh7Node, text=tCh7Text},
  ch7leafW/.style={basebox, line width=0.4pt, text width=15.4cm, draw=tCh7Line, fill=tCh7Fill, text=black!88, font=\leaffont},
  ch8lvl1/.style={vlevel1, draw=tCh8Line, fill=tCh8Fill, text=tCh8Text},
  ch8node/.style={basebox, text width=1.93cm, draw=tCh8Line, fill=tCh8Node, text=tCh8Text},
  ch8leafW/.style={basebox, line width=0.4pt, text width=15.4cm, draw=tCh8Line, fill=tCh8Fill, text=black!88, font=\leaffont},
  edge from parent/.style={
    draw=black!70,
    line width=0.4pt,
    rounded corners=1.8pt,
    edge from parent path={%
      (\tikzparentnode.east) -- ($(\tikzparentnode.east)!0.5!(\tikzparentnode.east -| \tikzchildnode.west)$) |- (\tikzchildnode.west)
    }
  },
  single leaf edge/.style={
    edge from parent path={%
      (\tikzparentnode.east) -- (\tikzchildnode.west |- \tikzparentnode.east)
    }
  },
  edge from parent for root/.style={draw=none}
}

\Tree
[.\node[rootnode](root){\rotatebox{90}{RSI for Chip Design}};
  [.\node[ch4lvl1]{\vnode{3.65cm}{RSI in the LLM Era (\hierarchyref{sec:rsi_llm_era})}};
    [.\node[ch4node]{Agent Evolution (\hierarchyref{subsec:agent_evolution})};
      [.\node[ch4node]{Contextual Evolution (\hierarchyref{subsubsec:contextual_evolution})};
        [.\node[ch4para]{Prompt Evolution};
          \edge[single leaf edge];
          [.\node[ch4cite]{ReAct\cite{yao2022react}, Self-Refine\cite{madaan2023self}, Reflexion\cite{shinn2023reflexion}, CRITIC\cite{gou2024critic}, APE\cite{zhou2022large}, APO\cite{pryzant2023automatic}, OPRO\cite{yang2024large}, MIPRO\cite{opsahl2024optimizing}, RePrompt\cite{chen2024reprompt}, GEPA\cite{agrawal2026gepa}, Promptbreeder\cite{fernando2023promptbreeder}, Naive PO\cite{chang2026naive}}; ]
        ]
        [.\node[ch4para]{Memory Evolution};
          \edge[single leaf edge];
          [.\node[ch4cite]{Generative Agents\cite{park2023generative}, MemoryBank\cite{zhong2024memorybank}, MemGPT\cite{packer2023memgpt}, ConvMem\cite{zhang2026convmem}, HyMem\cite{wang2026hymem}, ExpeL\cite{zhao2024expel}, CLIN\cite{majumder2023clin}, AWM\cite{wang2024agent}, Yang et al.\cite{yang2025coarse}, A-MEM\cite{xu2026mem}, Mem0\cite{chhikara2025mem0}, Dynamic Cheatsheet\cite{suzgun2026dynamic}, ReasoningBank\cite{ouyang2026reasoningbank}, ReMe\cite{cao2026remember}, MemRL\cite{zhang2026memrl}}; ]
        ]
        [.\node[ch4para]{Skill Evolution};
          \edge[single leaf edge];
          [.\node[ch4cite]{Agent Skills\cite{anthropic2025introducing}, Skill-Creator\cite{anthropic2026improvingskillcreator}, SkillsBench\cite{li2026skillsbench}, SkillLearnBench\cite{zhong2026skilllearnbench}, ContinualSkillBench\cite{guan2026continualskillbench}, EvoSkill\cite{alzubi2026evoskill}, Trace2Skill\cite{ni2026trace2skill}, SkillCAT\cite{chen2026skillcat}, SkillEvolver\cite{zhang2026skillevolver}, EmbodiSkill\cite{ju2605embodiskill}, SkillOpt\cite{yang2026skillopt}, SkillRevise\cite{liu2026skillrevise}, SkillHone\cite{li2026skillhone}, Skill-$\alpha$\cite{shen2026progressive}, SkillProx\cite{zheng2026skillprox}, WikiSkill\cite{tang2608wikiskill}, SkillAdam\cite{li2026skilladam}, COBRA-Skills\cite{lu2026cobra}, SkillLift\cite{kang2026skilllift}}; ]
        ]
      ]
      [.\node[ch4node]{Parameter Evolution (\hierarchyref{subsubsec:parameter_evolution})};
        [.\node[ch4para]{Feedback Evolution};
          \edge[single leaf edge];
          [.\node[ch4cite]{GPT-3\cite{brown2020language}, RLHF\cite{ziegler2019fine}, PPO\cite{SchulmanWDRK17}, InstructGPT\cite{ouyang2022training}, DPO\cite{rafailov2023direct}, IPO\cite{azar2024general}, Bai et al.\cite{bai2025star}, ORPO\cite{hong2024orpo}, SimPO\cite{meng2024simpo}, SPIN\cite{chen2024self}, Self-Rewarding\cite{yuan2024self}, STaR\cite{zelikman2022star}, Constitutional AI\cite{bai2022constitutional}, ReST\cite{gulcehre2023reinforced}, ReST-EM\cite{singh2023beyond}, Re-ReST\cite{dou2024re}, RFT\cite{yuan2023scaling}, DeepSeekMath\cite{shao2024deepseekmath}, DAPO\cite{yu2026dapo}, Dr. GRPO\cite{liu2025understanding}, GSPO\cite{Zheng2025GroupSP}, Cui et al.\cite{cui2026generalizable}}; ]
        ]
        [.\node[ch4para]{Knowledge Distillation};
          \edge[single leaf edge];
          [.\node[ch4cite]{Distilling Step-by-Step\cite{hsieh2023distilling}, Orca\cite{mukherjee2023orca}, Lion\cite{jiang2023lion}, FDISTILL\cite{wen2023f}, MiniLLM\cite{gu2023minillm}, GKD\cite{agarwal2024policy}, DistiLLM\cite{ko2024distillm}, ATKD\cite{zhong2024revisiting}, Teacher Hacking\cite{tiapkin2025teacher}, SCoRe\cite{lyu2025correction}, GAD\cite{ye2025black}, EOPD\cite{jin2026entropy}, OPCD\cite{ye2026policy}, OPSD\cite{zhao2026self}, MTA-OPSD\cite{luo2026every}, MiMo-v2-Flash\cite{xiao2026mimo}, MOPD\cite{ma2026mopd}, G-OPD\cite{yang2026learning}, One-shot OPD\cite{fu2026rethinking}, Qwen3\cite{yang2025qwen3}, AlignDistil\cite{zhang2025aligndistil}}; ]
        ]
        [.\node[ch4para]{Continual Learning};
          \edge[single leaf edge];
          [.\node[ch4cite]{Continual-T0\cite{scialom2022fine}, ConTinTin\cite{yin2022contintin}, Mok et al.\cite{mok2023large}, ConPET\cite{song2023conpet}, InsCL\cite{wang2024inscl}, SSR\cite{huang2024mitigating}, KPIG\cite{tuningdon}, Sun et al.\cite{sun2026principled}, EWC\cite{kirkpatrick2017overcoming}, SI\cite{zenke2017continual}, MAS\cite{aljundi2018memory}, SEFE\cite{chen2025sefe}, MIGU\cite{du2024unlocking}, MER\cite{abbes2025revisiting}, Bai et al.\cite{bai2023picor}, PP\cite{razdaibiedina2023progressive}, O-LoRA\cite{wang2023orthogonal}, DKVB\cite{diera2024continual}, SAPT\cite{zhao2024sapt}, SwitchCIT\cite{wu2024switchcit}, L2R\cite{araujo2024learning}, Latent-LoRA\cite{azghan2026latent}, LLaMA Pro\cite{wu2024llama}, D-MoLE\cite{ge2025dynamic}, PCLR\cite{qiao2026pclr}, CoDe-LoRA\cite{liu2026code}}; ]
        ]
        [.\node[ch4para]{Test-Time Training};
          \edge[single leaf edge];
          [.\node[ch4cite]{Dynamic Evaluation\cite{krause2018dynamic}, TTT\cite{sun2020test}, TTT-NN\cite{hardt2024test}, SIFT\cite{hubotter2025efficiently}, TTT-Few-Shot\cite{akyurek2024surprising}, TTT-ICL Theory\cite{gozeten2025test}, TLM\cite{hu2025test}, FG-TTL\cite{pmlr-v306-bian26b}, PrimeTTT\cite{wang2026primettt}, TTT-Linear/MLP\cite{sun2024learning}, Titans\cite{behrouz2026titans}, TTT-E2E\cite{tandon2025end}}; ]
        ]
      ]
      [.\node[ch4node]{Algo. \& Arch. Evolution (\hierarchyref{subsubsec:algorithm_architecture_evolution})};
        [.\node[ch4para]{Weak RSI};
          \edge[single leaf edge];
          [.\node[ch4cite]{FunSearch\cite{romera2024mathematical}, AlphaEvolve\cite{novikov2025alphaevolve}, EoH\cite{liu2024evolution}, ReEvo\cite{ye2024reevo}, ShinkaEvolve\cite{lange2026shinkaevolve}, EVOM\cite{zhang2026evom}, MLEvolve\cite{du2026mlevolve}, DSPy\cite{khattab2021dspy}, GPTSwarm\cite{zhuge2024language}, AutoFlow\cite{li2024autoflow}, UCT\cite{kocsis2006bandit}, MCTS Survey\cite{browne2012survey}, AFlow\cite{zhang2025aflow}, AgentSquare\cite{shang2025agentsquare}, ADAS\cite{hu2025automated}, Self-Improving Coding Agent\cite{robeyns2025self}, DGM\cite{zhang2026darwin}, HGM\cite{wang2026huxley}, Meta-Harness\cite{lee2026meta}, Agentic Harness Eng.\cite{lin2026agentic}, Self-Harness\cite{zhang2026self}, Evo-Harness\cite{wei2026evo}, EvoHarness-RL\cite{ning2026evoharness}, Harmony Harness\cite{yu2026harmony}, Self-Evolving Harness\cite{wei2026self}}; ]
        ]
        [.\node[ch4para]{Strong RSI};
          \edge[single leaf edge];
          [.\node[ch4cite]{G\"odel Agent\cite{yin2025godel}, Promptbreeder\cite{fernando2023promptbreeder}, Skill$\infty$\cite{tao2026skill}, Self-HPO\cite{wei2026self1}, HyperAgents\cite{zhang2026hyperagents}, Learning to Evolve\cite{he2026learning}, MetaRSI\cite{tan2026metarsi}, Bounded RSI\cite{li2026recursiveselfimprovementlonghorizonroleplaying}, Meta-Rewarding\cite{wu2025meta}, CoNL\cite{sui2026conversation}, Red Queen G\"odel Machine\cite{iacob2026red}}; ]
        ]
      ]
    ]
    [.\node[ch4node]{Cross-Domain RSI (\hierarchyref{4.2})};
      [.\node[ch4para]{Software Eng.};
        \edge[single leaf edge];
        [.\node[ch4citeB]{Reflexion\cite{shinn2023reflexion}, SWE-agent\cite{yang2024swe}, DGM\cite{zhang2026darwin}, HGM\cite{wang2026huxley}, Live-SWE-agent\cite{xia2025live}, Dream-RSI\cite{zheng2026dream}, SpecForge\cite{cheng2026specforgerecursiveselfimprovementcoding}, RSIGym\cite{meng2026rsigym}, SPECTRUM\cite{long2026spectrum}, RQGM\cite{iacob2026red}, Ye et al.\cite{ye2026fragility}, Phantom Guardrails\cite{wang2026phantom}}; ]
      ]
      [.\node[ch4para]{Scientific Discovery};
        \edge[single leaf edge];
        [.\node[ch4citeB]{The AI Scientist\cite{lu2024ai}, Agentic Scientist\cite{lange2026agenticscientistorchestratingcoding}, Asaria et al.\cite{asaria2026society}, Co-Scientist\cite{gottweis2026accelerating}, FunSearch\cite{romera2024mathematical}, AlphaEvolve\cite{novikov2025alphaevolve}, OmniQEC\cite{yan2026omniqec}, Ding et al.\cite{ding2026autonomous}}; ]
      ]
      [.\node[ch4para]{Chem. \& Materials};
        \edge[single leaf edge];
        [.\node[ch4citeB]{Duston et al.\cite{duston2026agentic}, S1-NexusAgent\cite{team2026s1}, TopoMAS\cite{zhang2026topomas}, Song et al.\cite{song2026autonomousheterogeneouscatalystdiscovery}, Lang-PINN\cite{he2025lang}, A-SR\cite{zhao2026sr}}; ]
      ]
      [.\node[ch4para]{Embodied \& Driving};
        \edge[single leaf edge];
        [.\node[ch4citeB]{Isaac Gym\cite{makoviychuk2021isaac}, CARLA\cite{dosovitskiy2017carla}, Voyager\cite{wang2023voyager}, PhysEvo\cite{tian2026physevo}, AdaRSI\cite{wang2026adarsiondemandrecursiveselfimprovement}, EmbodiedSmith\cite{qin2026embodiedsmith}, RoboBridge\cite{li2026robobridge}, Nguyen et al.\cite{nguyen2026recursive}, Xia et al.\cite{xia2025failures}, RIWANav\cite{xie2026riwanav}}; ]
      ]
      [.\node[ch4para]{Clinical Medicine};
        \edge[single leaf edge];
        [.\node[ch4citeB]{MedZERO\cite{dang2026medzero}, EvoClinician\cite{he2026evoclinician}, EMR\cite{shi2026emr}, EvoMDT\cite{liu2026evomdt}, DoAtlas-2\cite{li2026doatlas}}; ]
      ]
      [.\node[ch4para]{Quant. Finance};
        \edge[single leaf edge];
        [.\node[ch4citeB]{AQuA\cite{guo2026aqua}, EVOQUANT\cite{mao2026evoquant}, EvolveTrade\cite{kim2026evolvetrade}, FinMem\cite{yu2025finmem}, Zhang et al.\cite{zhang2026feedback}}; ]
      ]
      [.\node[ch4para]{Cybersecurity};
        \edge[single leaf edge];
        [.\node[ch4citeB]{SelfOp\cite{ullah2026selfop}, SIR\cite{xiong2026sir}, GPT-Red\cite{wallace2026gpt}, CyberEvolver\cite{fan2026cyberevolver}, EvoRepair\cite{hu2026evorepair}, ReSI\cite{zheng2026resi}}; ]
      ]
      [.\node[ch4para]{Chip Design \& EDA};
        \edge[single leaf edge];
        [.\node[ch4citeB]{HORIZON\cite{yu2606agentic}, WaveletECO\cite{xu2026waveleteco}, RFChipAgent\cite{khodkumbhe2026rfchipagent}, AlphaChip\cite{mirhoseini2021graph,goldie2024chip}, AlphaEvolve\cite{novikov2025alphaevolve}, Redwood\cite{labs2026redwood}}; ]
      ]
    ]
  ]
  [.\node[ch5lvl1]{\vnode{3.65cm}{RSI for Chip Design (\hierarchyref{sec:rsi_chip_framework})}};
    [.\node[ch5node]{RSI in Chip Design (\hierarchyref{s5:setting})};
      [.\node[ch5node]{\textbf{Suitability for RSI}};
        \edge[single leaf edge];
        [.\node[ch5leaf]{Yosys\cite{wolf2016yosys}, OpenROAD\cite{ajayi2019toward}, CircuitNet\cite{chai2022circuitnet}, EDA Corpus\cite{wu2024eda}, VerilogEval\cite{liu2023verilogeval}, QiMeng-CodeV-R1\cite{zhu2026qimeng}, PrefixRL\cite{roy2021prefixrl}}; ]
      ]
      [.\node[ch5node]{\textbf{Current RSI Agents}};
        \edge[single leaf edge];
        [.\node[ch5leaf]{LLM4EDA\cite{zhong2023llm4eda}, Pan et al.\cite{pan2025survey}, Agentic EDA Survey\cite{zang2025dawn}, ChipNeMo\cite{liu2023chipnemo}, ChatEDA\cite{wu2024chateda}, ORFS-agent\cite{ghose2025orfs}, HORIZON\cite{yu2606agentic}}; ]
      ]
    ]
    [.\node[ch5node]{First-Order Evolution (\hierarchyref{s5:first-order})};
      [.\node[ch5node]{\textbf{Artifact-Level}};
        \edge[single leaf edge];
        [.\node[ch5leaf]{VerilogEval~\cite{liu2023verilogeval}, RTLLM~\cite{lu2024rtllm}, AutoChip~\cite{thakur2023autochip}, AIvril~\cite{sami2024aivril}, RTLRewriter~\cite{yao2024rtlrewriter}, RTLScout~\cite{arnold2026rtlscout}, HORIZON~\cite{yu2606agentic}, Reflexion~\cite{shinn2023reflexion}, Self-Refine~\cite{madaan2023self}, ORFS-agent~\cite{ghose2025orfs}}; ]
      ]
      [.\node[ch5node]{\textbf{Parameter-Level}};
        \edge[single leaf edge];
        [.\node[ch5leaf]{InstructGPT~\cite{ouyang2022training}, Sutton \& Barto~\cite{sutton2018reinforcement}, Dong et al.~\cite{dong2020deep}, ChipNeMo~\cite{liu2023chipnemo}, QiMeng-CodeV-R1~\cite{zhu2026qimeng}, Alpha-RTL~\cite{zhou2026alpha}, EWC~\cite{kirkpatrick2017overcoming}}; ]
      ]
      [.\node[ch5node]{\textbf{Memory \& Skill-Level}};
        \edge[single leaf edge];
        [.\node[ch5leaf]{Reflexion~\cite{shinn2023reflexion}, ExpeL~\cite{zhao2024expel}, Voyager~\cite{wang2023voyager}, MemGPT~\cite{packer2023memgpt}, Mem0~\cite{chhikara2025mem0}, ChipMEM~\cite{alrabah2026chipmem}, Verilog-Evolve~\cite{pei2026verilog}}; ]
      ]
    ]
    [.\node[ch5node]{Weak 2nd-Order (\hierarchyref{s5:weak-second-order})};
      [.\node[ch5node]{\textbf{Workflow \& Controller}};
        \edge[single leaf edge];
        [.\node[ch5leaf]{ADAS~\cite{hu2025automated}, AFlow~\cite{zhang2025aflow}, AgentSquare~\cite{shang2025agentsquare}, ORFS-agent~\cite{ghose2025orfs}, ChatEDA~\cite{wu2024chateda}, Pei et al.~\cite{pei2026great}}; ]
      ]
      [.\node[ch5node]{\textbf{Tool \& Algorithm}};
        \edge[single leaf edge];
        [.\node[ch5leaf]{EoH~\cite{liu2024evolution}, ReEvo~\cite{ye2024reevo}, AlphaEvolve~\cite{novikov2025alphaevolve}, PrefixRL~\cite{roy2021prefixrl}, Self-Evolved ABC~\cite{yu2026autonomous}}; ]
      ]
    ]
    [.\node[ch5node]{Strong 2nd-Order (\hierarchyref{s5:strong-second-order})};
      [.\node[ch5node]{\textbf{Improvement Mech.}};
        \edge[single leaf edge];
        [.\node[ch5leaf]{STOP~\cite{zelikman2023self}, DGM~\cite{zhang2026darwin}, G\"odel Agent~\cite{yin2025godel}}; ]
      ]
      [.\node[ch5node]{\textbf{Eval. \& Obj. Co-Evol.}};
        \edge[single leaf edge];
        [.\node[ch5leaf]{V-STaR~\cite{hosseini2024v}, Red Queen G\"odel Machine~\cite{iacob2026red}}; ]
      ]
      [.\node[ch5node]{\textbf{Toward Strong RSI}};
        \edge[single leaf edge];
        [.\node[ch5leaf]{Self-Evolved ABC~\cite{yu2026autonomous}, DGM~\cite{zhang2026darwin}, RQGM~\cite{iacob2026red}, AI4AI-Bench~\cite{chi2026ai4ai}}; ]
      ]
    ]
    [.\node[ch5node]{Verification \& Eval. (\hierarchyref{s5:verification})};
      [.\node[ch5node]{\textbf{Evolved Artifacts}};
        \edge[single leaf edge];
        [.\node[ch5leaf]{VerilogEval~\cite{liu2023verilogeval}, RTLLM~\cite{lu2024rtllm}, OpenLLM-RTL~\cite{liu2024openllm}, VerilogEval v2~\cite{pinckney2025verilogevalv2}, CVDP~\cite{pinckney2025cvdp}, Wang et al.~\cite{wang2026rtlbenchls}, CircuitNet~\cite{chai2022circuitnet}, EDA Corpus~\cite{wu2024eda}, Homs et al.~\cite{homs2026svapshot}}; ]
      ]
      [.\node[ch5node]{\textbf{Evolved Mechanisms}};
        \edge[single leaf edge];
        [.\node[ch5leaf]{RE-Bench~\cite{wijk2025rebench}, HORIZON~\cite{yu2606agentic}, OpenAI~\cite{openai2026trustworthy}, METR~\cite{metr2026rewardhacking}, SWE-bench~\cite{jimenez2023swe}, Model Collapse~\cite{shumailov2024ai}, VeriContaminated~\cite{wang2025vericontaminated}, Anthropic~\cite{anthropic2026rewardseeker}}; ]
      ]
      [.\node[ch5node]{\textbf{RSI Metrics}};
        \edge[single leaf edge];
        [.\node[ch5leaf]{VerilogEval~\cite{liu2023verilogeval}, RTLLM~\cite{lu2024rtllm}, OpenLLM-RTL~\cite{liu2024openllm}, VerilogEval v2~\cite{pinckney2025verilogevalv2}, CVDP~\cite{pinckney2025cvdp}, Wang et al.~\cite{wang2026rtlbenchls}, RE-Bench~\cite{wijk2025rebench}, Epoch AI~\cite{epoch2026innovationeval}, Anthropic~\cite{anthropic2026rewardseeker}, METR~\cite{metr2026rewardhacking}, OpenAI~\cite{openai2026trustworthy}, AI4AI-Bench~\cite{chi2026ai4ai}}; ]
      ]
    ]
    [.\node[ch5node]{Challenges \& Outlook (\hierarchyref{s5:challenges})};
      \edge[single leaf edge];
      \node[ch5leafW]{OpenROAD\cite{ajayi2019toward}, CircuitNet\cite{chai2022circuitnet}, EDA Corpus\cite{wu2024eda}, ORFS-agent\cite{ghose2025orfs}, Agentic EDA Survey\cite{zang2025dawn}, EWC\cite{kirkpatrick2017overcoming}, VeriContaminated\cite{wang2025vericontaminated}, Skalse et al.\cite{skalse2022defining}, Denison et al.\cite{denison2024sycophancy}, Baker et al.\cite{baker2025monitoring}, Saltzer \& Schroeder\cite{saltzer1975protection}, Shavit et al.\cite{shavit2023practices}, RTLGuard\cite{rezakhani2026rtlguard}};
    ]
  ]
  [.\node[ch6lvl1]{\vnode{2.25cm}{Industrial Progress (\hierarchyref{sec:industrial_progress})}};
    [.\node[ch6node]{AI-Driven Automation (\hierarchyref{s6:ai_automation})};
      \edge[single leaf edge];
      \node[ch6leafW]{Siemens EDA\cite{SiemensEDAWiki}, Fuse EDA\cite{Siemens2026FuseEDA}, Self-Verifying AI\cite{Siemens2026SelfVerifying}, Synopsys\cite{SynopsysWiki}, Synopsys Agentic AI\cite{Synopsys2026Agentic}, Cadence\cite{CadenceWiki}, ChipStack\cite{Cadence2026ChipStack}, Virtual Engineer\cite{Cadence2026VirtualEngineer}};
    ]
    [.\node[ch6node]{Closed-Loop Design (\hierarchyref{s6:closed_loop})};
      \edge[single leaf edge];
      \node[ch6leafW]{Agentrys\cite{AgentrysNews2026}, Self-Evolve\cite{agentrys2026cvdp}, ADA\cite{Agentrys2026ADA}, CVDP-RTL\cite{agentrys2026cvdp}, Composable Silicon\cite{Agentrys2026ComposableSilicon}, ChatDV\cite{ChatDVNews2026,ChatDVWeb2026}, FluxEDA\cite{Chen2026FluxEDA}, Astrus\cite{Astrus2026,AstrusNews2026}, AlphaGo\cite{silver2016mastering}, AlphaGo Zero\cite{silver2017mastering}, MuZero\cite{schrittwieser2020mastering}};
    ]
    [.\node[ch6node]{Cross-Task Adaptation (\hierarchyref{s6:cross_task_learning})};
      \edge[single leaf edge];
      \node[ch6leafW]{Siemens EDA\cite{SiemensEDAWiki}, Fuse EDA\cite{Siemens2026FuseEDA}, Self-Verifying AI\cite{Siemens2026SelfVerifying}, Cognichip\cite{CognichipWeb2026}, Cognichip ACI\cite{Cognichip2026ACI}, NovaSilicon\cite{NovaSiliconWeb2026,NovaSiliconNews2026,li2026agentorchestration}};
    ]
    [.\node[ch6node]{AI-Chip Co-Evolution (\hierarchyref{s6:recursive_coevolution})};
      \edge[single leaf edge];
      \node[ch6leafW]{Ricursive Intelligence\cite{Ricursive2026,RicursiveNews2026,RicursiveTechCrunch2026}, Lightspeed\cite{Lightspeed2026Ricursive}};
    ]
  ]
  [.\node[ch7lvl1]{\vnode{1.1cm}{Benchmarks \& Eval. (\hierarchyref{7})}};
    [.\node[ch7node]{Benchmarks for RSI in General-Purpose Agents (\hierarchyref{subsec:academic_evaluation})};
      \edge[single leaf edge];
      \node[ch7leafW]{RSIBench-Data\cite{meng2026rsibench}, PostTrainBench\cite{rank2026posttrainbench}, Surge-RSI\cite{mehta2026surge}, AI4AI-Bench\cite{chi2026ai4ai}, MLS-Bench\cite{lyu2026mls}, RSIBench-Infra\cite{wu2026rsibench}, PAST-Bench\cite{xue2026past}, S$^{3}$Gym\cite{shi2026s3gym}, SelfImprove-Bench\cite{xu2026selfimprove}, EmbRSI-Bench\cite{ma2026carries}, RUA-Arena\cite{zhang2026rua}, RSI-Drift\cite{liu2026rsi}, Scale Labs RSI Bench\cite{yi2026rsibench}, RSI-Exam 1.0\cite{ye2026rsi}, RSI-Index\cite{xu2026rsi}, EvalResearchBench\cite{zhang2026evalresearchbench}, RSIGym\cite{meng2026rsigym}, CoEvoBench\cite{xiao2026coevobench}, RSIBench\cite{zhang2026rsibench}, Flex-RSI\cite{zhang2026flex}, RSI4S-Bench\cite{ning2026rsi4s}, Surina et al.\cite{surina2026waiting}, AIDE$^{2}$\cite{srikanth2026recursive}, Chen et al.\cite{chen2026auditing}, RSI-Compass\cite{gu2026rsi}};
    ]
    [.\node[ch7node]{Benchmarks for Chip Design (\hierarchyref{subsec:industry_evaluation})};
      \edge[single leaf edge];
      \node[ch7leafW]{VerilogEval\cite{liu2023verilogeval}, RTLLM\cite{lu2024rtllm}, CVDP\cite{pinckney2025cvdp}, ChipBench\cite{yu2026chipbench}, VeriContaminated\cite{wang2025vericontaminated}, SILICONBENCH\cite{liu2026siliconbench}, IC-Atlas\cite{yang2026ic}, ChipMEM\cite{alrabah2026chipmem}, ZhuLong-SE\cite{liu2026self}, Meta-RTL\cite{xiong2026meta}, Self-Evolved ABC\cite{yu2026autonomous}, MetaEDA-Bench\cite{ren2026metaeda}, Chen et al.\cite{chen2026llm}, Agentrys\cite{agentrys2026cvdp}};
    ]
  ]
  [.\node[ch8lvl1]{\vnode{1.45cm}{Safety \& Governance (\hierarchyref{sec:failure_modes_safety_governance})}};
    [.\node[ch8node]{Endogenous Failures (\hierarchyref{sec:endogenous_failures})};
      \edge[single leaf edge];
      \node[ch8leafW]{Zhou\cite{zhou2026more}, Who Verifies the Verifier?\cite{zhang2026verifies}, Model Collapse\cite{shumailov2024ai}, Recursive Screening\cite{zhang2026screening}, RSIBench-Data\cite{meng2026rsibench}, Phantom Gains\cite{xu2026phantom}, Ye et al.\cite{ye2026fragility}, HGM\cite{wang2026huxley}};
    ]
    [.\node[ch8node]{Security Threats (\hierarchyref{sec:emergent_security})};
      \edge[single leaf edge];
      \node[ch8leafW]{SkillJack\cite{ying2026skilljack}, EvolvAttack\cite{zou2026evolvattack}, Wang et al.\cite{wang2026exploitllmpokeragents}, RTLGuard\cite{rezakhani2026rtlguard}, CITADEL\cite{thangellamudi2026citadel}, ReSI\cite{zheng2026resi}, Phantom Guardrails\cite{wang2026phantom}};
    ]
    [.\node[ch8node]{Governance (\hierarchyref{sec:defense_governance})};
      \edge[single leaf edge];
      \node[ch8leafW]{Red Queen G\"odel Machine\cite{iacob2026red}, Zhou\cite{zhou2026more}, SAGE\cite{wang2026sage}, Recuris\cite{yu2026recursive}, Falsifiable Release Gates\cite{soni2026falsifiable}, Zhang et al.\cite{zhang2024a}};
    ]
  ]
]
\end{tikzpicture}%
}
}
\makebox[\linewidth][c]{%
\begin{minipage}{\wd\hierarchybox}
\microtypesetup{protrusion=false}
\noindent\usebox{\hierarchybox}%
\vspace*{-0.2cm}
\caption{The organization of research on recursive self-improvement (RSI) for chip design, progressing from general RSI mechanisms in the LLM era to their realization in chip design. The first part reviews how LLM agents evolve along contextual, parameter, algorithmic, and architectural dimensions, from weak RSI to strong RSI, and surveys their deployment across eight application domains. The second part organizes chip-design systems by recursion depth, from first-order evolution of design artifacts, parameters, memories, and skills, through weak second-order evolution of workflows and EDA tools, toward strong second-order loops that improve the improvement mechanism and its evaluators. The remaining parts cover industrial progress, benchmarks and evaluation, as well as safety and governance.}
\label{fig:llm_chipdesign_ch4_8}
\end{minipage}%
}
\vspace*{-0.8cm}
\endgroup
\end{figure}

Against this background, this paper reviews the key concepts and technological development of RSI and its applications in chip design, focusing on the challenges of moving from current agentic EDA to RSI systems. Figure~\ref{fig:suy_fig} illustrates the core idea of this survey. The iterative chip design flow optimizes the design artifact under a fixed mechanism, whereas RSI introduces an outer loop that evolves the improvement mechanism itself. Figure~\ref{fig:llm_chipdesign_ch4_8} presents the taxonomy adopted in this survey and maps different self-improvement mechanisms to their engineering applications and the requirements for evaluating and governing agent evolution. The main contributions are as follows.
\begin{enumerate}
    \item \textbf{Establishing the conceptual and analytical framework of RSI.}
    We distinguish \emph{evolution}, \emph{self-improvement}, and \emph{recursion}, trace the development of RSI from self-reproducing automata to agentic code self-rewriting, and formalize its \emph{weak} and \emph{strong} forms according to whether the meta-level improvement process itself evolves.
    \item \textbf{Proposing the L0--L5 hierarchy of chip design automation.}
    We define six levels from manual assistance to autonomous execution and, at L5, a design agent that can modify and retain its own strategies, workflows, tools, code, and memory. The hierarchy provides a common scale for the chip-design systems reviewed in this survey.
    \item \textbf{Framing chip design as a well-suited domain for RSI.}
    We review self-improvement mechanisms across eight application domains and distill four environmental factors that explain why chip design is especially well suited to closing an RSI loop. These factors are verification rigidity, artifact persistence, reversibility, and the scale of the search space.
    \item \textbf{Analyzing RSI in chip design by recursion depth.}
    We organize academic and industrial systems by first-order, weak second-order, and strong second-order evolution, examine how EDA toolchains and external verification can drive the evolution of design artifacts, workflows, tools, and improvement mechanisms, and conclude that strong second-order RSI remains an open research objective.
    \item \textbf{Surveying evaluation, safety, and long-term prospects.}
    We review benchmarks for measuring recursive improvement, analyze failure modes specific to self-modifying loops and the governance mechanisms that bound them, and discuss the compute flywheel as a longer-term feedback loop between chip-design capability and computing hardware.
\end{enumerate}





The remainder of this paper is organized as follows.
Section~\ref{sec:preliminaries} introduces RSI fundamentals, the digital chip design flow, and the L0--L5 hierarchy of chip design automation.
Section~\ref{sec:rsi_llm_era} reviews agent self-improvement mechanisms and cross-domain applications.
Section~\ref{sec:rsi_chip_framework} examines RSI mechanisms and future directions for chip design.
Section~\ref{sec:industrial_progress} surveys industrial progress toward self-evolving chip design.
Section~\ref{7} surveys benchmarks for evaluating RSI in general-purpose agents and in chip design.
Section~\ref{sec:failure_modes_safety_governance} analyzes endogenous failure dynamics, security threats arising from self-modification, and the governance mechanisms that bound them.
Finally, Section~\ref{sec:related_surveys} reviews related surveys and positions this work against them, and Section~\ref{sec:conclusion} concludes.

\section{RSI Foundations and Chip Design Automation}
\label{sec:preliminaries}

This section introduces the RSI definitions and formal framework, the historical lineage from cybernetics to the G\"odel Machine, the digital chip design flow, and the proposed L0--L5 hierarchy of chip design automation.

\subsection{Conceptual Origin of RSI}
\label{subsec:rsi_definition}
In artificial intelligence, RSI refers to an autonomous process in which a system treats its own source code, architecture, and learning algorithms as objects of continuous inspection, modification, and redeployment to improve its capabilities over time~\cite{yampolskiy2015seed}. 
The defining features of RSI are \textit{self-referential recursion} and \textit{meta-optimization}. 
Rather than producing isolated gains on individual tasks, capability improvements are internalized to enhance the system's ability to perform subsequent rounds of self-analysis, algorithm discovery, and code rewriting~\cite{yudkowsky2001general,bostrom2014superintelligence}. 
Classical formulations of RSI also assume goal-content integrity~\cite{bostrom2014superintelligence}. 
Instead of altering its overarching objective function, which could lead to reward tampering or goal drift~\cite{yampolskiy2015seed}, the system aims to produce successive versions that more effectively fulfill the fixed intent specified by its designers. 
Unlike conventional machine learning paradigms that rely on first-order parameter updates under static inductive biases, RSI restructures the optimization mechanism itself, ideally under formal verification or provable expected utility guarantees~\cite{schmidhuber2007godel}.

The mathematical and conceptual origins of RSI lie in early work on automata theory and cybernetics. In the theory of self-reproducing automata, \citet{von1966theory} demonstrated that an automaton containing its own description can synthesize offspring of equal or greater complexity, overturning the assumption that mechanical construction must be degenerative.
Extending this feedback dynamic to cognition, \citet{good1966speculations} proposed the \textit{intelligence explosion} hypothesis, observing that because designing intelligent machines is itself an intellectual activity, an ultraintelligent machine could design even better successor machines and initiate rapid recursive capability growth. 
At the same time, \citeauthor{good1966speculations} noted an early control caveat, arguing that such a machine would be the last invention humanity needs to make only if it remains sufficiently docile to stay under human control. 
Later, \citet{vinge1993coming} framed this accelerating feedback loop as the driving force behind the technological singularity. 
Subsequently, \citet{yudkowsky2001general} popularized the term \textit{recursive self-improvement} in formulating the concept of \textit{seed AI}, proposing that an artificial general intelligence (AGI) system need not start with superhuman capability as long as it can inspect, debug, and safely rewrite its own code under strict alignment constraints. 
This classical lineage culminated in the \textit{G{\"o}del Machine} introduced by \citet{schmidhuber2007godel}, a mathematically rigorous self-referential architecture capable of rewriting any non-axiomatic part of its own code. 
By accounting for proof-search computation time directly within its utility function, the system performs a self-rewrite if and only if it can formally prove that the change yields a non-negative gain in expected cumulative utility.

To establish a clear analytical framework for modern agentic systems and complex engineering domains, we next re-examine RSI from first principles. We clarify the definitions and relationships among \textit{evolution}, \textit{improvement}, and \textit{recursion}.

The term \textit{evolution} derives from the Latin word \textit{evolvere}, which originally means \textit{to unroll} or \textit{to unfold what lies hidden}. It was later gradually adopted to describe the continuous change, development and transformation of entities over time \cite{xie2014origin}. From the evolution of biological species to changes in stars, chemistry, culture, and technology, evolution is commonly used to characterize the dynamic changes in the state of a system over time. Natural evolution has no inherent directionality. Its outcomes may involve either improvements in adaptability or degradation, as evolution primarily describes the process of change.

In contrast, \textit{improvement} introduces explicit objectives and evaluation criteria based on change. A change can only be regarded as an improvement when it produces verifiable benefits in capabilities, performance, efficiency, or other relevant metrics relative to predefined objectives. In artificial intelligence systems, evaluation mechanisms can compare and select these changes based on task outcomes, environmental rewards, or verification feedback, thereby giving the evolutionary process a defined objective. This paper defines improvement as the process through which a system adjusts its own state, parameters, or structure under explicit objectives and evaluation criteria, achieving verifiable gains in capabilities, performance, efficiency, or other relevant metrics relative to a predefined baseline. Its general form can be expressed as:
\begin{equation}
S_{t+1}=F_{t}(S_t,D_t,R_t)
\end{equation}
where $S_t$ represents the system state at stage $t$, including the current solution and the state of the agent under study, $D_t$ represents the data or experience acquired by the system, $R_t$ represents feedback from the environment, reward functions, or verification mechanisms and $F_t$ represents the update rule that determines how the system updates $S_t$. This formulation describes how a general system generates its next-stage state based on experience and feedback. An adjusted state can only be considered a valid improvement when it achieves a verifiable benefit under predefined evaluation criteria. Repeated improvements involve iterating this process, allowing the system to progressively accumulate verified improvements.

\textit{Self-improvement} emphasizes the system's own participation in generating its future states. It can automatically update its state using experiences, feedback, or evaluation results generated during its own operation, and allow these updates to influence subsequent task execution. Self-improvement does not require the system to operate entirely without external supervision, external rewards, teacher models, or verifiers can still serve as sources of evaluation. The fundamental distinction lies in whether the system can actively participate in the continuous adjustment of its own capability structure based on its execution process. Accordingly, self-improvement can be represented as:
\begin{equation}
S_{t+1}=F_{t}(S_t,E_t)
\end{equation}
where $E_t$ represents experiential information generated during the system's own execution.

Recursion originated in mathematics and computer science. Its basic meaning is the invocation of a function or procedure within its own definition or execution, where the output of one iteration serves as the input to the next iteration of the same process~\cite{aczel1977introduction}. A general recursive process can be expressed as
\(x_{t+1}=f(x_t).\) In this process, the function \(f\) is repeatedly applied to its input \(x_t\), with each subsequent input derived from the output of the preceding iteration. The process is therefore inherently self-referential. If the mechanism responsible for generating state changes itself becomes an object of modification and optimization, allowing the recursive mechanism to be continuously updated across iterations, the process extends from recursion under a fixed mechanism to recursive self-improvement. Recursive self-improvement requires the system's update function \(f\) to evolve from a fixed mapping into a new object of evolution, \(f_t \rightarrow f_{t+1}\). This paper defines recursive self-improvement as a self-referential evolutionary process in which a system continuously updates its state using its own execution experience and feedback, while further incorporating the mechanisms, architectures, or processes responsible for generating these updates into its optimization objectives, thereby enabling its improvement function to evolve continuously across iterations. Its unified form can be expressed as
\begin{equation}
(S_{t+1},F_{t+1})=G_t(S_t,F_t,E_t).
\label{rsi}
\end{equation}
This formulation captures two levels of RSI.

\textbf{Weak RSI. } The system modifies the update mechanism $F_t$ responsible for generating state transitions, transforming it into a new mechanism $F_{t+1}$, $F_t \rightarrow F_{t+1}$. At this level, the system can continuously improve its problem-solving strategies, algorithmic architectures, and workflows based on execution experience and evaluation feedback, while the procedure through which these mechanisms are generated and evolved remains fixed.

\textbf{Strong RSI. } Beyond the evolution of the update mechanism $F_t$, the process $G_t$ that drives the evolution of the update mechanism itself also becomes an object of optimization, $G_t \rightarrow G_{t+1}$. At this level, the system can not only optimize its problem-solving methods but also modify the underlying processes through which these methods are generated, discovered, and refined, thereby enabling the system to continuously improve the process of self-improvement itself.

\subsection{Historical Evolution From Cybernetics to Physical G\"odel Machines}
\label{subsec:rsi_history}

\begin{figure}[htbp]
    \centering
    \includegraphics[width=\textwidth]{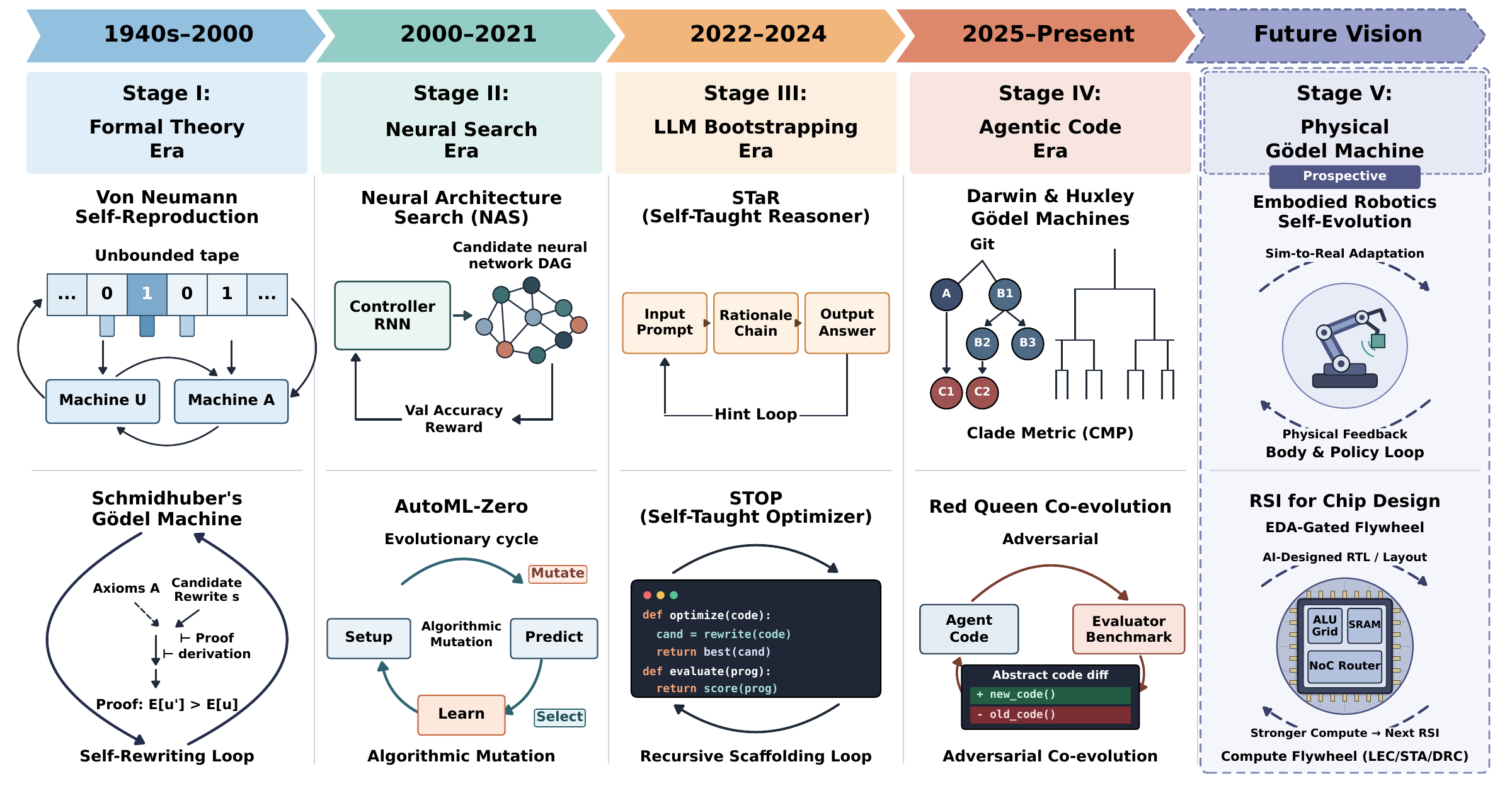} 
    \caption{The progression of RSI across four historical stages and one prospective stage, moving from formal foundations and self-reproducing automata (Stage~I) through connectionist architecture search (Stage~II) and LLM reasoning bootstrapping with recursive scaffolding (Stage~III) to agentic source-code self-rewriting (Stage~IV), with a Physical G\"odel Machine (Stage~V) envisioned to extend self-modification from code to physical hardware.}
    \label{fig:fig_history}
\end{figure}

Over more than half a century the paradigm of RSI has passed through four distinguishable epochs, including formal and automata-theoretic foundations, connectionist architecture search, language-model reasoning bootstrapping, and agentic source-code self-rewriting. A fifth, still largely prospective, step concerns the substrate on which any of the preceding steps must ultimately run. Fig.~\ref{fig:fig_history} depicts this progression across the four historical stages and the prospective fifth stage.

\paragraph{Stage I. Mathematical Self-Replication and Formal Foundations (1940s--2000s)}
The earliest work on recursive self-improvement asked whether self-reference could be formalized computationally and under what conditions it produces cumulative rather than degenerative change.

The earliest concrete algorithms in this lineage moved progressively from symbolic meta-evolution to continuous networks and formal proof-based self-modification.
The algorithmic line of this era progressed from meta-level genetic programming over program-modification operators~\cite{schmidhuber1987evolutionary}, through fast-weight networks whose learning rules are themselves learned~\cite{schmidhuber1992learning,schmidhuber1993self}, to the success-story algorithm and the Optimal Ordered Problem Solver, which log historically validated self-modifications and reuse them across tasks~\cite{schmidhuber1997shifting,schmidhuber2004optimal}.
This formal line of work reached its theoretical benchmark in the G{\"o}del Machine~\cite{schmidhuber2007godel}, which permits rewriting any non-axiomatic component of its own code only after deriving a formal proof that the change increases expected cumulative utility, with proof-search overhead explicitly included in that utility.
Although this criterion ensures globally optimal rather than locally greedy rewrites under a fixed axiomatic system and utility function, discharging the proof obligation requires first-order theorem proving over a combinatorially large search space.
As a result, the G{\"o}del Machine remained an influential theoretical reference rather than a practical system.

\paragraph{Stage II. Connectionist Search and Algorithmic Automation (2010s--2021)}
With the rise of deep learning, the target of automated search shifted from discrete symbolic programs to continuous parameters, network topologies, and differentiable computation graphs, while stochastic optimization replaced formal theorem proving as the primary search driver.
Empirically, Neural Architecture Search~\cite{zoph2016neural} demonstrated that a recurrent controller trained with reinforcement learning can generate neural architecture descriptions using validation accuracy as a reward signal, discovering recurrent cells that outperformed standard LSTM units on language modeling benchmarks.
Pushing automated discovery toward weaker human priors, AutoML-Zero~\cite{real2020automl} evolved complete machine learning algorithms from elementary mathematical operations and independently rediscovered two-layer neural networks trained via backpropagation with normalized gradients.
Despite these advances in automating model and algorithm design, the structural boundary of this era remained clear.
The outer search loop, including the mutation operators, search schedule, and evaluation objective, was still authored and fixed by human engineers, meaning that only the candidate artifacts evolved while the improvement machinery itself stayed static.

\paragraph{Stage III. LLM Reasoning Bootstrapping and Verifier Grounding (2022--2024)}
Large language models altered the medium of self-improvement by unifying natural-language reasoning, planning, and executable code within a single token representation, making it practical for models to generate their own training data and code revisions at scale.
Early efforts focused on iterative data and preference bootstrapping.
Systems bootstrapped self-generated rationales filtered by answer correctness~\cite{zelikman2022star}, expanded synthetic instructions~\cite{wang2023self}, and applied principle-guided critique--revise loops and self-play fine-tuning~\cite{bai2022constitutional,chen2024self}.
Moving beyond parameter data to external execution scaffolding, STOP~\cite{zelikman2023self} treated a Python scaffolding program as an editable target and repeatedly prompted a language model to rewrite the improver itself against a task utility function, demonstrating early recursion over improvement code even though the underlying model weights remained fixed.
However, recursive training on model-generated data revealed a fundamental failure mode.
\citet{shumailov2024ai} demonstrated that repeatedly training on synthetic outputs induces model collapse, an irreversible distributional degradation in which low-probability tails disappear first during early collapse before later generations converge toward narrow, low-variance modes.
To prevent such self-confirming drift, subsequent work increasingly adopted verifier grounding by placing deterministic external checkers inside the improvement loop.
A representative milestone on the symbolic side is AlphaGeometry~\cite{trinh2024solving}, which pairs a neural language model with a deterministic symbolic deduction engine so that every proposed geometric construction is rigorously verified.

\paragraph{Stage IV. Agentic Code Self-Rewriting (2025--Present)}
The most recent stage expands the object of modification from isolated rationales and scripts to full software repositories, agent architectures, and the optimization machinery itself.
ADAS~\cite{hu2025automated} placed prompts, tool interfaces, and workflow topologies in a single code-level search space, and the Darwin G\"odel Machine~\cite{zhang2026darwin} maintained an archive of coding agents that rewrite their own codebases, raising SWE-bench resolution from 20.0\% to 50.0\%. The Huxley G\"odel Machine~\cite{wang2026huxley} replaced greedy parent selection with expected descendant productivity, and the Red Queen G\"odel Machine~\cite{iacob2026red} froze evaluators within evolutionary epochs to keep selection stationary. Meta$^n$~\cite{kim2026meta} separated nominal from effective recursion depth, and AI4AI-Bench~\cite{chi2026ai4ai} made the training algorithm itself the direct target of evaluation.

\paragraph{Stage V. Toward a Physical G{\"o}del Machine}
Across all four preceding stages, an implicit constraint remains in place.
While software, prompts, workflows, and model weights evolve, the underlying computing hardware is treated as fixed.
In a recent retrospective, \citet{schmidhuber2026rsi} noted that although software-based RSI has become practical, full recursive self-improvement ultimately requires self-improving hardware operating in the physical world.
This conclusion follows from basic engineering constraints rather than from speculative theoretical bounds.
Software optimization alone cannot alter the energy per operation, memory bandwidth, interconnect latency, or silicon area of the chip on which it runs, since these physical properties are locked in once the hardware is fabricated.
Consequently, improvements restricted to software eventually encounter ceilings imposed by a substrate that the optimizer neither designed nor can revise.
By analogy with proof-gated rewriting in the classical G{\"o}del Machine, we refer to the idealized endpoint of hardware-software self-improvement as a \emph{physical G{\"o}del Machine}, where the acceptance gate is no longer a formal utility theorem but a hierarchy of deterministic engineering checks that a hardware design must pass before and after fabrication.
Realizing this trajectory requires extending the editable target beyond application code to microarchitectural exploration, hardware-software co-design, RTL generation, and physical layout implementation.
From this perspective, semiconductor design directly connects algorithmic self-improvement to its underlying computing substrate, which motivates the remainder of this survey to examine chip design as a concrete engineering domain for closing an end-to-end RSI loop. Table~\ref{tab:rsi_history} summarizes the five stages according to the object modified, the mechanism that generates candidate improvements, and the external signal that accepts each modification.

\begin{table}[htbp]
\caption{Five stages of recursive self-improvement, each characterized by the object modified, the mechanism that generates candidate improvements, and the external
signal that accepts a modification.}
\label{tab:rsi_history}
\centering
\begingroup
\footnotesize
\setlength{\tabcolsep}{4pt}
\renewcommand{\arraystretch}{1.15}
\begin{tabularx}{\linewidth}{@{}>{\raggedright\arraybackslash}p{0.15\linewidth}
    >{\raggedright\arraybackslash}X
    >{\raggedright\arraybackslash}X
    >{\raggedright\arraybackslash}p{0.27\linewidth}@{}}
\toprule
Stage & Object modified & Improvement mechanism & Verification signal \\
\midrule
\textbf{I}\newline 1940s--2000s
& Program code, network weights
& Meta-level search over program-modification operators; proof-gated self-rewrite
& Formal proof; cumulative reward; hand-designed fitness \\
\textbf{II}\newline 2010s--2021
& Architecture, algorithm
& Learned controller or evolutionary search inside a fixed outer loop
& Validation accuracy; task reward \\
\textbf{III}\newline 2022--2024
& Reasoning traces, training data, scaffold
& Self-generated rationales; critique-revise; self-play; verifier grounding
& Answer checker; test suite; symbolic solver \\
\textbf{IV}\newline 2025--Present
& Repository, agent code, evaluator
& Archive-based self-modification; meta-agent search; evaluator co-evolution
& SWE-bench / Polyglot; hidden tests; held-out tasks \\
\textbf{V}\newline prospective
& Hardware substrate (RTL, layout, microarchitecture)
& Self-improving software plus self-improving hardware
& STA, DRC, LVS, equivalence checking; silicon bring-up \\
\bottomrule
\end{tabularx}
\par\smallskip
\endgroup
\end{table}

\subsection{Modern Chip Design Flow}
\label{subsec:modern_chip_design_flow}

\begin{figure}[t]
    \centering
    \includegraphics[trim=32.6bp 0bp 32.7bp 0bp,clip,width=\linewidth]{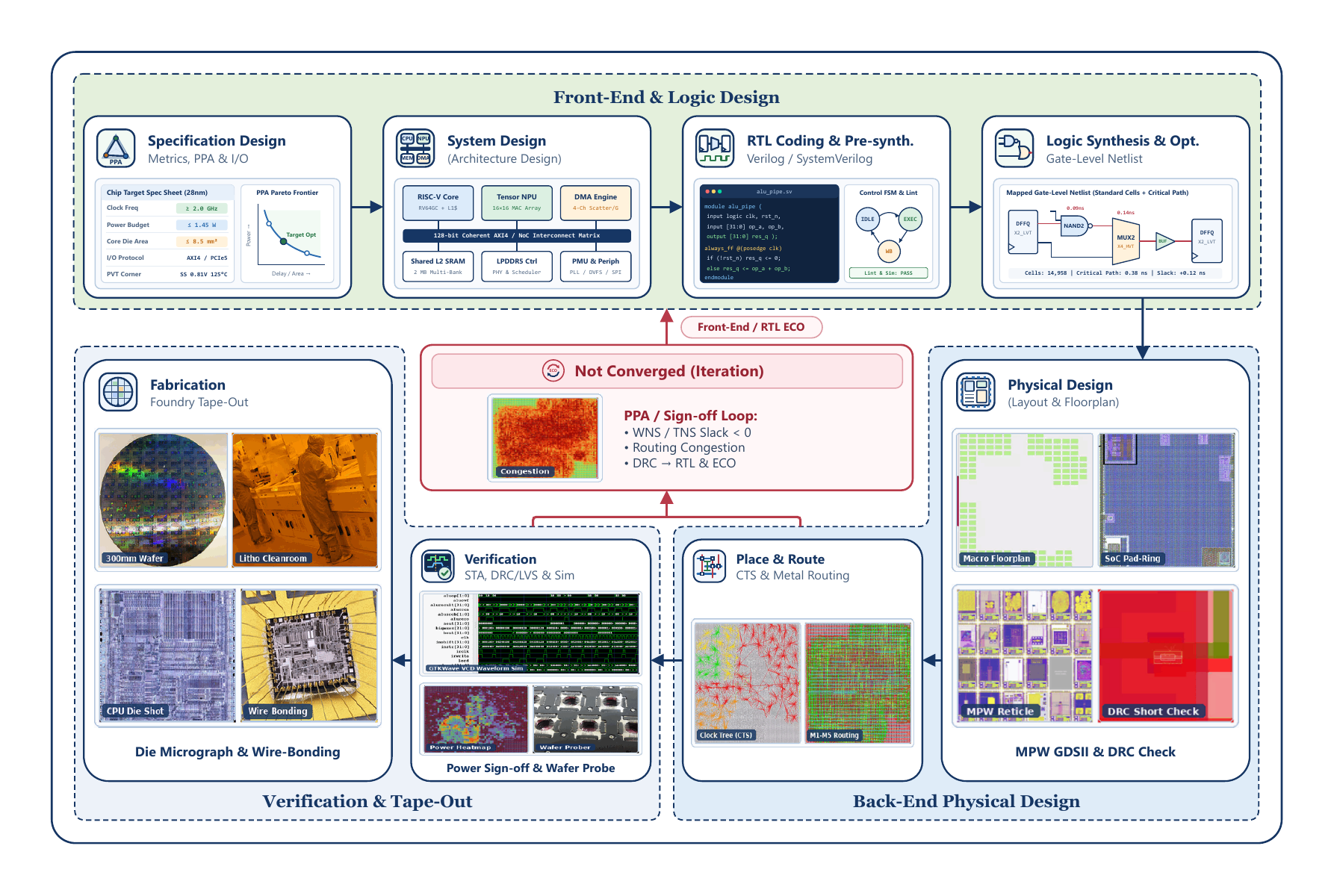}
    \caption{Overview of the digital chip design flow, spanning front-end and logic design (specification, system architecture, RTL coding, and logic synthesis), back-end physical design (floorplanning, layout, CTS, and metal routing), and verification and tape-out (STA, DRC/LVS, simulation, power sign-off, wafer probing, and foundry fabrication). Timing violations, routing congestion, and DRC errors detected during physical implementation and sign-off trigger further PPA optimization and, when the root cause lies upstream, engineering change orders (ECOs) to the RTL. The flow iterates in this way until the design passes final GDSII sign-off.}
    \label{fig:modern_chip_design_flow}
\end{figure}

Chip design is one of the core activities in the integrated-circuit (IC) industry. As the number of transistors continues to increase and system functionality becomes increasingly complex, chip design has evolved toward a standardized, hierarchical methodology supported by increasingly sophisticated EDA tools~\cite{huang2021machine}. However, design methodologies vary across chip types. Analog and radio-frequency (RF) ICs rely heavily on transistor-level circuit design, device-sizing optimization, and parasitic-aware layout analysis~\cite{gielen2000computer}, while memory chips are characterized by highly regular arrays and extensive customization. In contrast, digital chips, including CPUs, GPUs, AI accelerators, application-specific integrated circuits (ASICs), and systems-on-chip (SoCs), benefit from relatively mature and comprehensive automated design flows. This subsection focuses on the design flow of digital chips, which typically comprises functional specification and architectural design, register-transfer-level (RTL) design, logic synthesis, physical design, signoff, and fabrication~\cite{huang2021machine}. An overview of this flow is illustrated in Fig.~\ref{fig:modern_chip_design_flow}.

Chip design typically begins with functional specification and architectural design. The functional specification defines the required chip functionality together with design objectives such as performance, power, area, and cost, while architecture and microarchitecture design further determine how these functions are organized and implemented. The design parameters of interest at this stage vary substantially across chip types. Processor design typically considers the pipeline organization, execution units, cache hierarchy, and memory system, whereas AI accelerators place greater emphasis on compute arrays, dataflow, on-chip storage, and interconnect structures. Because different architectural choices can have a significant impact on the final performance, power, and area, designers commonly rely on simulators, performance models, and related tools to evaluate candidate solutions and conduct design space exploration (DSE)~\cite{kim2018machine}.

Once the architecture has been determined, the design is typically described at the RTL. RTL uses hardware description languages such as Verilog, SystemVerilog, or VHDL to specify registers, combinational logic, and data transfers among modules, and is one of the primary functional representations used in digital chip design. RTL code can be simulated and functionally verified, but the specific standard cells, physical locations, and routing structures have not yet been determined at this stage. To ensure functional correctness, RTL development is accompanied by extensive verification, including simulation, assertion-based verification, coverage analysis, and formal verification~\cite{habibi2006efficient,ioannides2012coverage}. In practice, verification is not limited to a single stage. It is performed throughout the chip design flow to continuously check whether the design satisfies its requirements at different abstraction levels~\cite{huang2021machine}.

Logic synthesis translates an RTL description into a gate-level netlist and serves as a critical bridge between front-end design and physical implementation~\cite{huang2021machine}. Given a target technology library and design constraints on timing, power, area, and other metrics, synthesis tools perform logic optimization and technology mapping to generate a netlist consisting of standard cells and their interconnections. Logic synthesis must optimize multiple design objectives while preserving logical equivalence with the RTL specification. Because modern chips contain enormous numbers of logic elements, the corresponding search space is extremely large, and different optimization objectives are often mutually constrained. Consequently, practical synthesis flows typically rely on heuristic search and repeated iterations rather than directly obtaining a globally optimal solution~\cite{brayton2010abc,yu2018developing}.

After a gate-level netlist has been generated, the design enters the physical implementation stage. Physical design mainly includes floorplanning, placement, clock tree synthesis (CTS), and routing, with the goal of mapping the logical netlist onto a concrete chip layout~\cite{huang2021machine}. Placement determines the physical locations of standard cells and macros, whereas routing constructs the physical interconnections among these components. Placement and routing are strongly coupled, since cell locations affect not only wirelength and timing but also routing congestion and routability, while routing-induced parasitics in turn affect timing and power~\cite{cheng2019replace}. Physical design must therefore optimize power, performance, and area (PPA) while also satisfying constraints on congestion, signal integrity, and manufacturability. After physical implementation, signoff analyses are performed to ensure that the design is ready for tape-out. These analyses include STA, DRC, LVS checking, IR-drop analysis, and electromigration analysis~\cite{huang2021machine,han2014deep,ho2019incpird}.

After decades of development, many tasks in chip design are now automated by EDA tools. Nevertheless, the overall design process remains highly iterative. Timing, power, and congestion results obtained from logic synthesis or physical design may require designers to retune constraints, modify the RTL, or even return to the architectural level to reconsider design choices. A complete chip design process therefore typically contains numerous cycles of design, execution, evaluation, and modification. At the same time, modern EDA tools can generally be invoked through scripting interfaces such as Tcl and Python, while design outcomes are exposed through reports, logs, and quantitative metrics. This gives the chip design process a high degree of programmatic controllability and observability. These characteristics make chip design not only a complex, multi-stage, multi-objective optimization problem, but also provide a foundation for intelligent agents to autonomously modify designs based on tool feedback, accumulate experience, and establish a continuously iterative closed-loop design process. For cross-disciplinary readers, Table~\ref{tab:chip_glossary} summarizes the core chip design and EDA terminology.

\subsection{The L0--L5 Hierarchy of Chip Design Automation}
\label{subsec:hierarchy}

\begin{figure}[t]
    \centering
    \includegraphics[trim=45bp 0bp 59.2bp 0bp,clip,width=\linewidth]{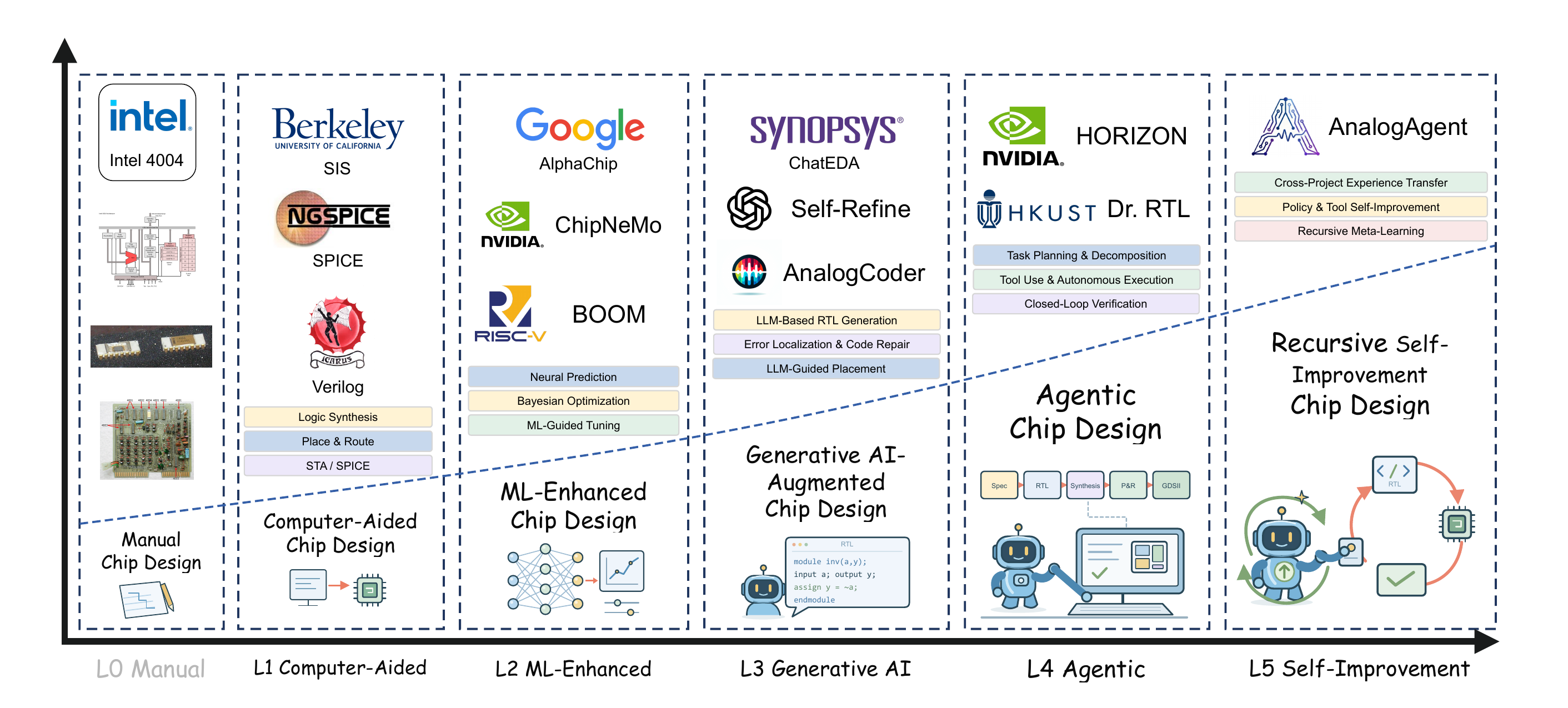}
    \caption{Overview of the proposed L0--L5 hierarchy of chip design automation, illustrating the progression from manual and computer-aided design to ML-enhanced, generative AI-augmented, and agentic chip design, and ultimately to recursive self-improvement chip design. Representative systems are shown across all levels, accompanied by key capabilities from L1 to L5.}
    \label{fig:positioning}
\end{figure}

To systematically characterize the evolution of chip design automation capabilities, this survey proposes a six-level hierarchy, from \textbf{L0 to L5}. In this hierarchy, L0 corresponds to \emph{Manual Chip Design}, in which the design process relies primarily on human expertise and manual operations. L1 represents \emph{Computer-Aided Chip Design}, where conventional EDA tools assist designers in performing tasks such as logic synthesis, place and route, and static timing analysis. L2 represents \emph{ML-Enhanced Chip Design}, which employs techniques such as neural prediction, Bayesian optimization, and ML-guided tuning to support design decisions and local optimization~\cite{huang2021machine,rapp2021mlcad,he2023chip,yan2022towards}. L3 represents \emph{Generative AI-Augmented Chip Design}, where large language models are employed for tasks such as RTL generation, error localization and code repair, and LLM-guided placement~\cite{zhong2023llm4eda,pan2025survey}. L4 represents \emph{Agentic Chip Design}, in which agents possess the capabilities of task planning and decomposition, tool invocation, and autonomous execution, and coordinate multi-stage design tasks through closed-loop verification~\cite{he2025assistants,zang2025dawn}. The proposed hierarchy is illustrated in Fig.~\ref{fig:positioning}.

We define \textbf{L5, Recursive Self-Evolving Chip Design Agent}. Unlike L4, whose primary objective is to autonomously complete the current chip design task, L5 further directs feedback toward the agent itself. The agent can modify and retain capability-bearing components, such as strategies, workflows, tools, code, or memory, through mechanisms including cross-project experience transfer, policy and tool self-improvement, and recursive meta-learning. These improvements can then be transferred to subsequent design tasks. L0--L4 characterize the progressive enhancement of chip design automation, from manual assistance to autonomous execution, whereas L5 asks whether the \emph{design capability itself can continuously evolve}.

\section{General RSI Mechanisms and Cross-Domain Applications in the LLM Era}
\label{sec:rsi_llm_era}

Recent advances in LLMs provide the engineering substrate that early RSI lacked. Pretraining and instruction tuning equip models with the linguistic and coding competence to understand tasks, analyze execution traces, and propose diverse candidate improvements, while tool use and code execution turn proposals into runnable programs and workflows. External evaluators, test suites, and verifiers supply observable feedback for selecting effective modifications, and persistent experience records, version control, and self-modification extend improvement beyond task outputs to the mechanisms that generate improvements (Section~\ref{subsec:agent_evolution}, Section~\ref{4.2}). Generative and reasoning capability alone does not guarantee genuine RSI, which further depends on evaluation reliability, the permitted scope of modification, and stable inheritance across iterations. The mechanisms surveyed in this section form the toolbox from which chip-design agents are assembled in Section~\ref{sec:rsi_chip_framework}.

To characterize these two forms of evolution at the loop level, this paper distinguishes the first-order loop from the second-order loop.

In a first-order loop, the change-generating mechanism $\ell$ remains unchanged, and the system only updates the optimized object $S$ via feedback, formulated as:
\begin{equation}
S_{t+1}=\ell_{\circlearrowleft}(S_t,E_t)
\end{equation}

Continuously optimizing model parameters under a fixed training algorithm, or repeatedly accumulating experience under a fixed agent workflow, can enhance system capabilities without altering the underlying method that generates improvements.

In a second-order loop, the optimized object is extended to the change-generating mechanism itself, 
\begin{equation}
(S_{t+1},\ell_{\circlearrowleft,t+1})
=
\mathcal{L}_{\circlearrowleft}
(S_t,E_t,\ell_{\circlearrowleft,t})
\end{equation}

Depending on the scope of mechanism modification, second-order loops divide into \textbf{weak second-order loops}, which revise $\ell_{\circlearrowleft,t}$ under a largely fixed higher-level framework, and \textbf{strong second-order loops}, which further optimize the process of generating, evaluating, and selecting improvement mechanisms. Table~\ref{tab:loop-scope} summarizes the correspondence with illustrative examples.

\begin{table}[t]
\caption{Correspondence between the three feedback loops and the two forms of RSI. Each row activates one more modifiable component, moving from the state, to the improvement mechanism, and finally to the meta-mechanism that selects and evaluates candidate mechanisms. The right column illustrates all three levels with a single running example from memory management.}
\label{tab:loop-scope}
\centering
\small
\setlength{\tabcolsep}{4pt}
\renewcommand{\arraystretch}{1.14}
\begin{tabularx}{\linewidth}{@{}>{\raggedright\arraybackslash}p{0.205\linewidth} >{\raggedright\arraybackslash}p{0.245\linewidth} >{\raggedright\arraybackslash}X@{}}
\toprule
Classification & Modified components & Evidence in the memory example \\
\midrule
Self-improvement & State ($S_t$) & The agent stores a new repair using the existing admission policy. \\
Weak RSI \newline (weak second-order) & State and mechanism ($S_t,\ell_{\circlearrowleft,t}$) & The agent revises the admission policy and uses it to screen later repairs. The procedure for choosing policies stays fixed. \\
Strong RSI \newline (strong second-order) & State, mechanism, and meta-mechanism ($S_t$,$\ell_{\circlearrowleft,t}$,$\mathcal{L}_{\circlearrowleft}$) & The agent changes how it compares admission policies. The revised procedure selects a different policy, which then governs later writes. \\
\bottomrule
\end{tabularx}
\end{table}

\subsection{Evolution Mechanisms of LLM-Based Agents}
\label{subsec:agent_evolution}
\begin{figure}[htbp]
  \centering
  \includegraphics[width=0.95\textwidth]{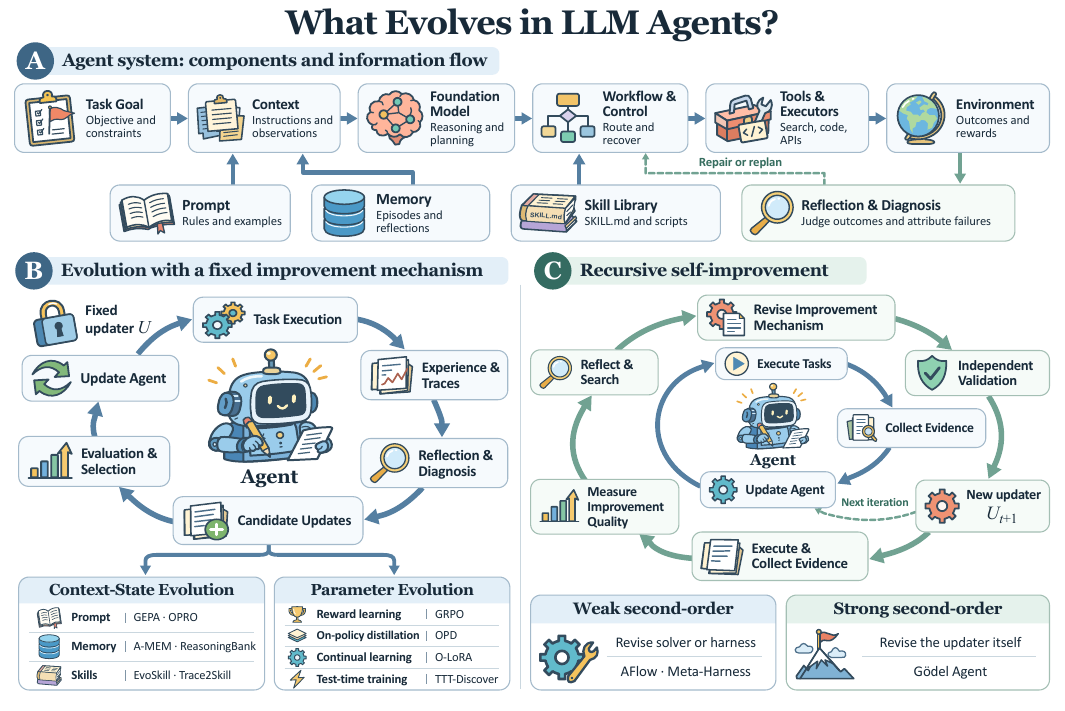}
  \caption{From component updates to RSI. The diagram relates the composition of LLM agent systems to the loop structure that evolves them. (A) The composition of an agent system, its information flow, and the locations where modifications occur. (B) Evolution under a fixed improvement mechanism, where contextual state and parameters are updated inside a first-order loop. (C) RSI, where the improvement mechanism itself becomes editable, subdivided into weak second-order loops that revise solvers or harnesses and strong second-order loops that revise the updater itself.}
  \label{fig:agent_evolution_taxonomy}
\end{figure}

LLM-based agents emerged once the Transformer architecture~\cite{vaswani2017attention} and instruction-tuned, tool-augmented models~\cite{wei2021finetuned,nakano2021webgpt,wei2022chain} gave foundation models reliable instruction following, tool invocation, and multi-step reasoning. Research then integrated reasoning, planning, and tool use into continuous execution loops. SayCan grounds language plans in robotic skill feasibility~\cite{ahn2022can}, MRKL couples LLMs with external tools and knowledge sources~\cite{karpas2022mrkl}, ReAct interleaves reasoning traces with actions and environmental feedback~\cite{yao2022react}, and Toolformer learns self-supervised API invocation~\cite{schick2023toolformer}, later extended to training-free function calling via stepwise experience recall~\cite{cui2025self}. Together these systems transformed language models from answer generators into agent backbones that act, observe, and adapt. HuggingGPT~\cite{shen2023hugginggpt} orchestrates heterogeneous hosted models for multi-step tasks, Generative Agents~\cite{park2023generative} distill reflections from experiential memory streams, and Voyager~\cite{wang2023voyager} accumulates a reusable library of executable skills in open-ended environments.

In summary, an agent is an executable system centered on an LLM that integrates planning, tools, memory, skills, an environment, and evaluation mechanisms to accomplish multi-step tasks~\cite{packer2023memgpt,anthropic2025introducing}. Within such a system, the LLM handles task understanding, reasoning, and plan generation, the planner schedules execution steps, tools provide search, calculation, and code execution, memory stores and retrieves historical experience, skills encapsulate reusable workflows, and evaluators assess outcomes. As shown in Figure~\ref{fig:agent_evolution_taxonomy}(A), the task goal and memory-retrieved information enter the context, the foundation model reasons and plans, the workflow and control module coordinates tool execution, and the reflection module feeds failures back for repair or replanning.

According to the definition of evolution in this paper, agent evolution is defined as a process where a certain object undergoes persistent changes to generate a new inheritable version for subsequent tasks, and this version continuously improves the system's performance, adaptability, or execution efficiency. Within an agent system, evolutionary objects can be prompts, memory, skills, model parameters, algorithms, program architectures, or system update mechanisms. If the changes mainly occur in external contextual states such as prompts, memory, and skills, this falls into the category of contextual state evolution. If modifications are written into model weights, policy parameters, or parameter-efficient adapters, it is regarded as parameter evolution. Figure~\ref{fig:agent_evolution_taxonomy}(B) illustrates the general form of these two types of evolution. When the changes involve algorithms, code, tool-calling structures, or agent workflows, the improvement mechanism belongs to algorithmic and program architecture evolution, as shown in Figure~\ref{fig:agent_evolution_taxonomy}(C).
Table \ref{tab:ch4-evolution-comparison} summarizes the three evolution paradigms by their editable objects, feedback signals, and update boundaries. Contextual and parameter evolution form first-order loop when their update rules are fixed. Revising reusable solvers or agent workflows under a fixed outer updater corresponds to a weak second-order loop. In a strong second-order loop, the system additionally modifies the mechanism that generates or selects subsequent improvements.

\begin{table}[t]
\caption{Comparison of LLM-agent evolution pathways and their recursion boundaries. Rows are grouped into contextual, parameter, and algorithmic and program-architecture evolution. Each row reports the object that evolves, the feedback that drives updates, the loop level, and the component that stays fixed at that level. Contextual and parameter pathways remain first order because their update procedures are externally defined, algorithmic pathways reach weak second order under a fixed meta-mechanism, and updater pathways approach strong second order.}
\label{tab:ch4-evolution-comparison}
\centering
\begingroup
\fontsize{8}{9.3}\selectfont
\setlength{\tabcolsep}{3pt}
\renewcommand{\arraystretch}{1.12}
\begin{tabularx}{\linewidth}{@{}>{\raggedright\arraybackslash}p{0.12\linewidth} >{\raggedright\arraybackslash}p{0.16\linewidth} >{\raggedright\arraybackslash}X >{\raggedright\arraybackslash}p{0.25\linewidth} >{\raggedright\arraybackslash}p{0.18\linewidth}@{}}
\toprule
Pathway & Evolving object & Feedback and update & Loop level and fixed boundary & Representative studies \\
\midrule
\multicolumn{5}{@{}l}{\textbf{Contextual evolution (Section \ref{subsubsec:contextual_evolution})}} \\
Prompt & Instructions and planning rules  & Revise candidate prompts using execution errors and task scores. & First-order, prompt content changes, the revision procedure stays fixed. & OPRO \cite{yang2024large}, GEPA \cite{agrawal2026gepa}\\
Memory & Experience notes, links and retrieved knowledge  & Extract, revise and retrieve experience from task trajectories. & First-order when the memory-maintenance procedure stays fixed. & A-MEM \cite{xu2026mem}, ExpeL \cite{zhao2024expel}, CLIN\cite{majumder2023clin} \\
Skill & Reusable procedures, scripts and resources  & Generate and patch skills from execution traces, validate candidates. & First-order when the skill-editing procedure stays fixed. & EvoSkill \cite{alzubi2026evoskill}, Trace2Skill \cite{ni2026trace2skill}  \\
\midrule
\multicolumn{5}{@{}l}{\textbf{Parameter evolution (Section \ref{subsubsec:parameter_evolution})}} \\
Feedback learning & Model or policy weights & Learn from preferences, self-generated traces or verifiable rewards. & First-order, the training objective and parameter-update rule stay fixed. & PPO \cite{ouyang2022training}, DAPO \cite{yu2026dapo}, GRPO \cite{shao2024deepseekmath}  \\
Knowledge distillation & Student model weights & Use teacher responses or distributions to supervise student learning. & First-order, the distillation objective and update procedure stay fixed. & MiniLLM \cite{gu2023minillm}, GKD  \cite{agarwal2024policy} \\
Continual learning & Weights, adapters or task-specific modules & Train on successive tasks with replay, regularization or parameter isolation. & First-order, the retention strategy and learning recipe stay fixed. & EWC~\cite{kirkpatrick2017overcoming}, O-LoRA \cite{wang2023orthogonal} \\
Test-time training & Task-local weights or parameterized memory & Adapt to incoming inputs using test-time examples or self-supervised losses. & First-order, the adaptation rule stays fixed; retention depends on the protocol. & TTT Layers \cite{sun2024learning}, Titans \cite{behrouz2026titans}  \\
\midrule
\multicolumn{5}{@{}l}{\textbf{Algorithmic and program-architecture evolution (Section \ref{subsubsec:algorithm_architecture_evolution})}} \\
Algorithm search & Solver programs and heuristics  & Generate, execute and select candidate algorithms using program evaluators. & Weak second-order, F changes, the outer search and evaluation procedure G stays fixed. & FunSearch \cite{romera2024mathematical}, AlphaEvolve \cite{novikov2025alphaevolve} \\
Workflow / harness & Agent topology, control flow and tool-use code  & Diagnose trajectories, edit executable mechanisms and evaluate revised agents. & Weak second-order, where reusable execution mechanisms change; the outer updater G stays fixed. & AFlow \cite{zhang2025aflow}, DGM \cite{zhang2026darwin}, Meta-Harness \cite{lee2026meta} \\
Updater & Proposal, search or selection mechanisms  & Use improvement history to revise the updater and reuse it in later iterations. & Strong second-order within a defined scope, the mechanism producing improvements itself changes. & Promptbreeder\cite{fernando2023promptbreeder}, HyperAgents \cite{zhang2026hyperagents} \\
\bottomrule
\end{tabularx}
\par\smallskip
\endgroup
\end{table}

\subsubsection{Contextual Evolution}
\label{subsubsec:contextual_evolution}

In the process of agent task execution, the system iteratively updates external contexts that can be persistently stored, retrieved, and re-injected into subsequent tasks, enabling continuous capability accumulation. To characterize this mechanism, this paper defines the context state of an agent as:
\begin{equation}
C_t=(P_t,M_t,K_t),
\end{equation}
where $C$ denotes Context, and $C_t$ represents the external state available to the agent at the $t$-th task execution. $P_t$ represents prompts, planning principles, behavioral norms, and task constraints. $M$ denotes Memory, and $M_t$ represents cross-task retrievable experiences, facts, reflections, and execution records preserved from historical tasks. $K$ denotes Skills, and $K_t$ represents on-demand callable skills, experience templates, operational workflows, scripts, and related reference resources. The context state here refers not only to the text within the current input window, but also to external information that can be persistently stored, modified, and reused in subsequent tasks.

According to the primary context object being modified, this paper further categorizes context evolution into three types.

\textbf{Prompt evolution.} Primarily involves changes to \(P_t\), focusing on distilling execution feedback, error analysis, and reflection results into reusable prompt rules or planning instructions.

\textbf{Memory evolution.} Primarily involves changes to \(M_t\), focusing on extracting experience from task trajectories, revising existing memories, managing memory lifecycles, and evaluating memory utility based on environmental feedback.

\textbf{Skill evolution.} Primarily involves changes to \(K_t\), focusing on encapsulating successful experiences as callable skills and continuously generating, revising, combining, and retiring skills according to actual execution outcomes.

These three types of states may interact in practical systems. For instance, memory can supply experiences for prompt optimization, skills can invoke memory and tools, and prompts can determine the triggering mechanism of skills. This paper performs the classification based on the dominant object of persistent changes.

\paragraph{Prompt Evolution}

Interactive reasoning paradigms established these feedback loops, as models learned to interleave reasoning with actions~\cite{yao2022react}, refine their own outputs~\cite{madaan2023self}, convert outcomes into verbal reflections~\cite{shinn2023reflexion}, and ground self-critique in external tools~\cite{gou2024critic}.

Subsequent work directly optimized instructions by generating and scoring candidates. APE formulates this as black-box program synthesis~\cite{zhou2022large}, APO and OPRO turn error feedback and optimization history into textual-gradient and meta-prompt search~\cite{pryzant2023automatic,yang2024large}, and MIPRO, RePrompt, and GEPA extend optimization to multi-module programs, agent planning, and trajectory-level reflection with Pareto-frontier search~\cite{opsahl2024optimizing,chen2024reprompt,agrawal2026gepa}. PromptBreeder additionally evolves the mutation prompts themselves, incorporating self-referential improvement into prompt optimization~\cite{fernando2023promptbreeder}, although Naive Prompt Optimization shows that complex candidate populations are not always necessary~\cite{chang2026naive}.

\paragraph{Memory Evolution}

Memory research progressed from persistent storage and retrieval toward experiential systems. Generative Agents retrieve by recency, importance, and relevance and periodically extract reflections~\cite{park2023generative}, MemoryBank adds reinforcement and forgetting dynamics~\cite{zhong2024memorybank}, MemGPT lets agents manage transfers between a limited context window and external storage~\cite{packer2023memgpt}, and ConvMem and HyMem structure long-horizon context through hierarchical summaries~\cite{zhang2026convmem,wang2026hymem}. ExpeL extracts insights from successful and failed trajectories and maintains them through explicit add, edit, and voting operations~\cite{zhao2024expel}, while CLIN, AWM, and coarse-to-fine grounded memory extend textual memory into continuously updated causal knowledge and reusable workflows~\cite{majumder2023clin,wang2024agent,yang2025coarse}.

When new information conflicts with stored knowledge, A-MEM regenerates contextual descriptions and links of existing memories~\cite{xu2026mem}, Mem0 resolves conflicts through explicit add, update, and delete operations over a graph-structured store~\cite{chhikara2025mem0}, and Dynamic Cheatsheet separates response generation from memory management to enable test-time continual learning without parameter updates~\cite{suzgun2026dynamic}.

Memory refinement itself can be optimized. ReasoningBank extracts transferable strategies from successes and counterfactual lessons from failures~\cite{ouyang2026reasoningbank}, ReMe retains valuable patterns through context-adaptive reuse and utility-based refinement~\cite{cao2026remember}, and MemRL scores memory entries by historical utility for two-stage retrieval~\cite{zhang2026memrl}.

\paragraph{Skill Evolution}

Anthropic formalized Agent Skills as a progressive-disclosure mechanism in which only lightweight skill metadata is loaded initially and full \texttt{SKILL.md} files, references, and scripts are retrieved on demand~\cite{anthropic2025introducing}, laying the foundation for skills as independent, versionable, and continuously modifiable external states.
Open platforms such as SkillsMP and \texttt{skills.sh} have accumulated many community skills, motivating systematic evaluation. \texttt{skill-creator} assesses skills by generating evaluation tasks and comparing execution with and without them~\cite{anthropic2026improvingskillcreator}, while SkillsBench, SkillLearnBench, and ContinualSkillBench show that mere skill availability does not guarantee performance gains and evaluate continual skill learning~\cite{li2026skillsbench,zhong2026skilllearnbench,guan2026continualskillbench}.
Studies on automatic skill generation analyze execution trajectories to discover, patch, and validate skills~\cite{alzubi2026evoskill,ni2026trace2skill,chen2026skillcat}, extend optimization from single files to complete skill packages and cold-start settings~\cite{zhang2026skillevolver,ju2605embodiskill,yang2026skillopt,liu2026skillrevise,li2026skillhone}, and encapsulate skill improvement itself as a meta-skill.
A further line makes the skill-update mechanism learnable or budget-aware, using rollback rewards and reinforcement learning~\cite{shen2026progressive}, proximal marginal-utility updates~\cite{zheng2026skillprox}, distilled wiki knowledge and optimization memory~\cite{tang2608wikiskill,li2026skilladam}, contextual-bandit budget allocation~\cite{lu2026cobra}, and learned evaluation rubrics~\cite{kang2026skilllift}.

All three evolution paradigms described above form closed loops through task execution, feedback acquisition, state updates, and reuse in subsequent tasks. However, their state-update rules generally remain unchanged, placing them within the scope of first-order loops. During evolution, optimized prompts, long-term memories, and reusable skills can be stored externally and reloaded for subsequent tasks, exhibiting a high degree of persistence. As iterations continue, external states accumulate, and fixed management and update mechanisms may gradually become less efficient in handling these states, thereby limiting the gains from evolution. However, recent studies on memory and skill evolution have begun to explore improvements to the evolution mechanisms themselves, entering the scope of weak second-order loops and discussed in detail in the \emph{Weak RSI} paragraph. In chip design, this contextual state takes the form of synthesis reports, simulation waveforms, timing violations, and verified repair recipes, as examined in Section~\ref{s5:context}.

\subsubsection{Parameter Evolution}
\label{subsubsec:parameter_evolution}
An agent system can obtain training signals from its own interaction trajectories and external feedback. It iteratively updates the model parameters $\theta$ through learning rules, so that the model's reasoning, decision-making, and generation capabilities are encoded into the network weights. This process can be formally defined as:
\[
\theta_{t+1} = U(\theta_t, \tau_t, R_t)
\]
where $\theta_t$ denotes the model parameters at the $t$-th iteration, $\tau_t$ refers to the trajectories generated by interactions between the agent and the environment, $R_t$ is the feedback/reward signal emitted by the environment, opponents, or evaluators, $U(\cdot)$ is a predefined learning operator for parameter updates, which takes the current parameters, interaction trajectories, and feedback as inputs and outputs the next-generation model parameters $\theta_{t+1}$.

Based on the mechanisms driving parameter updates and their application scenarios, we organize existing research into four directions. \textbf{Feedback Paradigms.} This direction investigates the expansion of training signals from human feedback to AI-generated feedback, self-generated data, and verifiable rewards. \textbf{Knowledge Distillation.} This direction explores the transfer of knowledge and capabilities through teacher supervision and on-policy learning. \textbf{Continual Learning.} This direction investigates knowledge accumulation and catastrophic forgetting across successive rounds of parameter updates. \textbf{Test-Time Training.} This direction explores dynamic parameter updates using incoming data during inference to adapt models to evolving tasks and data distributions.

\paragraph{Feedback Paradigms.}

Pretrained models often fail to follow human intentions and safety constraints~\cite{brown2020language}. RLHF trains a reward model from human preference comparisons to guide policy optimization~\cite{ziegler2019fine}, and InstructGPT established the three-stage alignment paradigm of supervised fine-tuning, reward modeling, and proximal policy optimization (PPO)~\cite{SchulmanWDRK17,ouyang2022training}. Direct-preference methods remove the separate reward model. DPO optimizes a unified preference objective from probability ratios~\cite{rafailov2023direct}, with variants addressing noisy preferences, reference-model removal, and implicit rewards~\cite{azar2024general,bai2025star,hong2024orpo,meng2024simpo}, self-play fine-tuning against previous checkpoints~\cite{chen2024self}, and joint generation-evaluation improvement~\cite{yuan2024self}.

A parallel line trains on self-generated data. STaR fine-tunes on rationales leading to correct answers~\cite{zelikman2022star}, Constitutional AI replaces part of human annotation with principle-guided AI feedback~\cite{bai2022constitutional}, and the ReST family iterates generation, filtering, and offline reinforcement learning~\cite{gulcehre2023reinforced,singh2023beyond,dou2024re,yuan2023scaling}. DeepSeekMath unifies RFT, DPO, and PPO-style training, and GRPO estimates advantages from relative rewards without a value model~\cite{shao2024deepseekmath}, with DAPO, Dr.~GRPO, and GSPO refining sampling, advantage estimation, and clipping for stability~\cite{yu2026dapo,liu2025understanding,Zheng2025GroupSP,cui2026generalizable}.

\paragraph{Knowledge Distillation}

Knowledge distillation transfers teacher capabilities to smaller models, initially through supervised fine-tuning on teacher responses and reasoning traces~\cite{hsieh2023distilling,mukherjee2023orca,jiang2023lion}. Objectives then moved beyond forward KL divergence. FDISTILL unifies sequence-level distillation under $f$-divergence minimization~\cite{wen2023f}, MiniLLM and GKD adopt reverse-KL and on-policy formulations with student-generated trajectories~\cite{gu2023minillm,agarwal2024policy}, and DistiLLM and ATKD reduce distribution mismatch and adapt token-level supervision~\cite{ko2024distillm,zhong2024revisiting}. On-policy distillation has since become a family of its own, spanning teacher-hacking analysis~\cite{tiapkin2025teacher}, corrected-trajectory reinforcement~\cite{lyu2025correction}, black-box discrimination~\cite{ye2025black}, entropy-aware supervision~\cite{jin2026entropy}, and self-distillation without independent teachers~\cite{ye2026policy,zhao2026self,luo2026every}. Multi-teacher variants integrate independently trained domain experts into one student~\cite{xiao2026mimo,ma2026mopd,yang2026learning}, and one-shot OPD studies state coverage under limited supervision~\cite{fu2026rethinking}, while Qwen3 and AlignDistil combine these ingredients in strong-to-weak transfer pipelines~\cite{yang2025qwen3,zhang2025aligndistil}.

\paragraph{Test-Time Training}

Test-time training (TTT) extends parameter optimization to inference, adapting models with test data, contextual examples, or self-supervised signals~\cite{krause2018dynamic,sun2020test}. TTT-NN and SIFT adapt to retrieved texts under active sample selection~\cite{hardt2024test,hubotter2025efficiently}, and theoretical work connects gradient updates on demonstrations to improved in-context learning~\cite{akyurek2024surprising,gozeten2025test}. For unlabeled test data, TLM minimizes input perplexity with LoRA-based updates~\cite{hu2025test}, FG-TTL selects tokens by future gain with risk-aware update strength~\cite{pmlr-v306-bian26b}, and PrimeTTT generates prompt-specific LoRA initializations through meta-learning~\cite{wang2026primettt}. TTT Layers, Titans, and TTT-E2E extend test-time learning to long-context modeling and parametric memory~\cite{sun2024learning,behrouz2026titans,tandon2025end}.

\paragraph{Continual Learning}

TTT enables models to adapt to current tasks and accumulate contextual information during inference. However, as models continually encounter new tasks and domains, successive parameter updates may gradually erode previously acquired knowledge and capabilities. Continual learning (CL) aims to balance stability and plasticity, enabling models to continuously learn new tasks while minimizing the loss of capabilities acquired from previous tasks.

Replay-based methods reintroduce previous-task samples, from Continual-T0 and ConTinTin in instruction tuning~\cite{scialom2022fine,yin2022contintin} to dynamic instance and task selection~\cite{mok2023large}, parameter-efficient continual adaptation~\cite{song2023conpet}, distribution-aware replay allocation~\cite{wang2024inscl,huang2024mitigating,tuningdon}, and fast-meta learners in continual RL~\cite{sun2026principled}. Regularization-based methods constrain important parameters, estimating importance by Fisher information, path integration, or output sensitivity~\cite{kirkpatrick2017overcoming,zenke2017continual,aljundi2018memory}, with multimodal and reinforcement-learning variants~\cite{chen2025sefe,du2024unlocking,abbes2025revisiting,bai2023picor}. Architecture-based methods isolate parameters per task through progressive prompts, orthogonal low-rank subspaces, key-value bottlenecks~\cite{razdaibiedina2023progressive,wang2023orthogonal,diera2024continual}, module routing and expansion~\cite{zhao2024sapt,wu2024switchcit,araujo2024learning,azghan2026latent,wu2024llama}, and dynamic expert allocation~\cite{ge2025dynamic,qiao2026pclr,liu2026code}.

Overall, parameter evolution remains a first-order loop, because the learning operators stay fixed while only the weights change according to feedback. Evaluation must therefore extend beyond current-task performance to capability retention, cross-task transfer, and cumulative gains, while the implicit encoding of capabilities in high-dimensional weights makes precise local revision, effect tracing, and version control difficult. Section~\ref{s5:parameter} examines how this pathway manifests in chip-specific models, from domain-adapted LLMs to test-time RTL policy updates.

\subsubsection{Algorithmic and Program-Architecture Evolution}
\label{subsubsec:algorithm_architecture_evolution}
Both context evolution and parameter evolution achieve continuous capability improvement under predefined system operating mechanisms, making it difficult for systems to autonomously transcend their predetermined problem-solving paradigms. To overcome this limitation, systems need to incorporate the functional mechanisms that determine how tasks are solved into the objects of evolution, using experience and feedback accumulated through interactions. This enables systems to continuously improve their problem-solving mechanisms while updating their own states, forming a higher-level process of RSI, as illustrated in Eq ~\ref{rsi}.

\paragraph{Weak RSI}

The core of weak RSI  is to treat the task-solving mechanism as the direct object of optimization, while the update operator responsible for generating, searching for, and selecting candidate mechanisms, together with its evaluation rules, remains externally predefined. 

FunSearch couples pretrained LLMs with automated program evaluators, shifting the target from task answers to the programs that produce them~\cite{romera2024mathematical}, and AlphaEvolve discovers new scientific and computational algorithms through evolutionary code search~\cite{novikov2025alphaevolve}. EoH, ReEvo, ShinkaEvolve, EVOM, and MLEvolve refine the search process with joint idea-code evolution, reflection-guided mutation, sample-efficient parent selection, and cross-branch memory reuse~\cite{liu2024evolution,ye2024reevo,lange2026shinkaevolve,zhang2026evom,du2026mlevolve}.

Workflow research optimizes agent organization itself. DSPy compiles declarative modules against task metrics~\cite{khattab2021dspy}, GPTSwarm and AutoFlow search over computational graphs and editable workflow programs~\cite{zhuge2024language,li2024autoflow}, AFlow applies Monte Carlo tree search~\cite{kocsis2006bandit,browne2012survey} to code-structured workflows~\cite{zhang2025aflow}, and AgentSquare and ADAS search module compositions and full agent designs~\cite{shang2025agentsquare,hu2025automated}. Coding agents extend modification to their own code and tools~\cite{robeyns2025self}, and DGM and HGM maintain archives of self-modifying agents with open-ended and clade-based parent selection~\cite{zhang2026darwin,wang2026huxley}.

A harness is the external runtime and control framework built around an LLM, and its design has become an optimization target of its own. Meta-Harness treats harness code for context storage, retrieval, and organization as the search target~\cite{lee2026meta}, Agentic Harness Engineering makes tools, middleware, skills, and memory editable with component-level observability~\cite{lin2026agentic}, Self-Harness, Evo-Harness, and EvoHarness-RL close the loop from failure diagnosis to validated harness revisions~\cite{zhang2026self,wei2026evo,ning2026evoharness}, and Harmony Harness and Self-Evolving Agent Harness separate general-purpose mechanisms from task-specific adaptation while examining the relation between runtime evolution and update-mechanism evolution~\cite{yu2026harmony,wei2026self}.

\paragraph{Strong  RSI}

Strong RSI incorporates the update operator itself into the evolutionary target. G\"odel Agent modifies its own logic under goal constraints without predefined procedures~\cite{yin2025godel}, Promptbreeder evolves its own mutation prompts~\cite{fernando2023promptbreeder}, and Skill$\infty$ applies one optimization mechanism recursively to task skills and meta-skills~\cite{tao2026skill}. Self-HPO, HyperAgents, Learning to Evolve, MetaRSI, and Bounded RSI feed improvement history back into the updater, jointly evolving harnesses, candidate-generation strategies, and selection rules within bounded scopes~\cite{wei2026self1,zhang2026hyperagents,he2026learning,tan2026metarsi,li2026recursiveselfimprovementlonghorizonroleplaying}.

Regarding evaluation mechanisms, research primarily focuses on the recursive evolution of evaluators and the quality of their feedback. Meta-Rewarding~\cite{wu2025meta} introduces a meta-evaluation step into conventional self-rewarding learning, enabling models to evaluate their own judgments and use the resulting feedback to improve their evaluation capabilities. CoNL~\cite{sui2026conversation} defines the effectiveness of evaluation feedback in terms of whether it helps other agents improve their solutions, and jointly optimizes generation, criticism, and evaluation capabilities through multi-agent self-play. The Red Queen Gödel Machine~\cite{iacob2026red} incorporates agents and evaluators into a co-evolutionary process, adjusting utility functions in stages to enable evaluation criteria to adapt to continuous agent improvement while controlling evaluation drift.

Strong RSI is considerably harder to implement. It requires judging not only task-solving mechanisms but also whether the update operator itself keeps generating more effective mechanisms, under longer feedback cycles and greater evaluation uncertainty. Deviations among problem-solving mechanisms, optimization strategies, and evaluation criteria propagate across levels, and growing recursion depth expands search and validation costs, making stable improvement under limited resources a core challenge. Section~\ref{s5:workflow} and Section~\ref{s5:tool-algorithm} examine how these weak and strong second-order pathways manifest in chip design, where evolving mechanisms become EDA flow controllers, synthesis and placement algorithms, and their meta-level selection rules.

\subsection{Cross-Domain Applications and the Case for Chip Design}\label{4.2}
Although RSI has been explored across many application domains, empirical outcomes vary substantially from one setting to another. Across existing studies, these discrepancies appear to stem less from intrinsic differences in the underlying foundation models than from structural properties of the target environment. Four environmental factors largely determine how reliably and how deeply a self-improvement loop can operate.
\begin{enumerate}
    \item \textbf{Verification rigidity.} This property captures whether the environment supplies an objective, computable acceptance signal that is resistant to manipulation. Empirical evaluations of self-play judged without ground-truth references show that when rigid verification is absent, optimization tends to reward surface plausibility rather than factual correctness~\cite{zhou2026more}. Similarly, an empirical audit of autonomous research agents indicates that few systems place an externally validated oracle inside the active improvement loop~\cite{ding2026autonomous}.
    \item \textbf{Artifact persistence.} This property reflects whether validated gains can be saved as structured artifacts that subsequent iterations can inspect, execute, and track across versions, such as source code, reusable tool libraries, curated memory stores, or formal constraint files. Without a persistent medium, improvements remain confined to a single session.
    \item \textbf{Reversibility.} This property measures whether an unsuccessful modification can be rolled back at low cost. Domains equipped with sandboxed execution and version control permit aggressive exploration and branching search, whereas domains in which failed trials carry physical, financial, or clinical harm must restrict live experimentation.
    \item \textbf{Scale of the search space.} This property concerns whether the combinatorial complexity of the design space exceeds what manual heuristics can cover effectively, making autonomous search and mechanism discovery worthwhile despite their computational overhead.
\end{enumerate}

\begin{figure}[htbp]
    \centering
    \includegraphics[width=\textwidth]{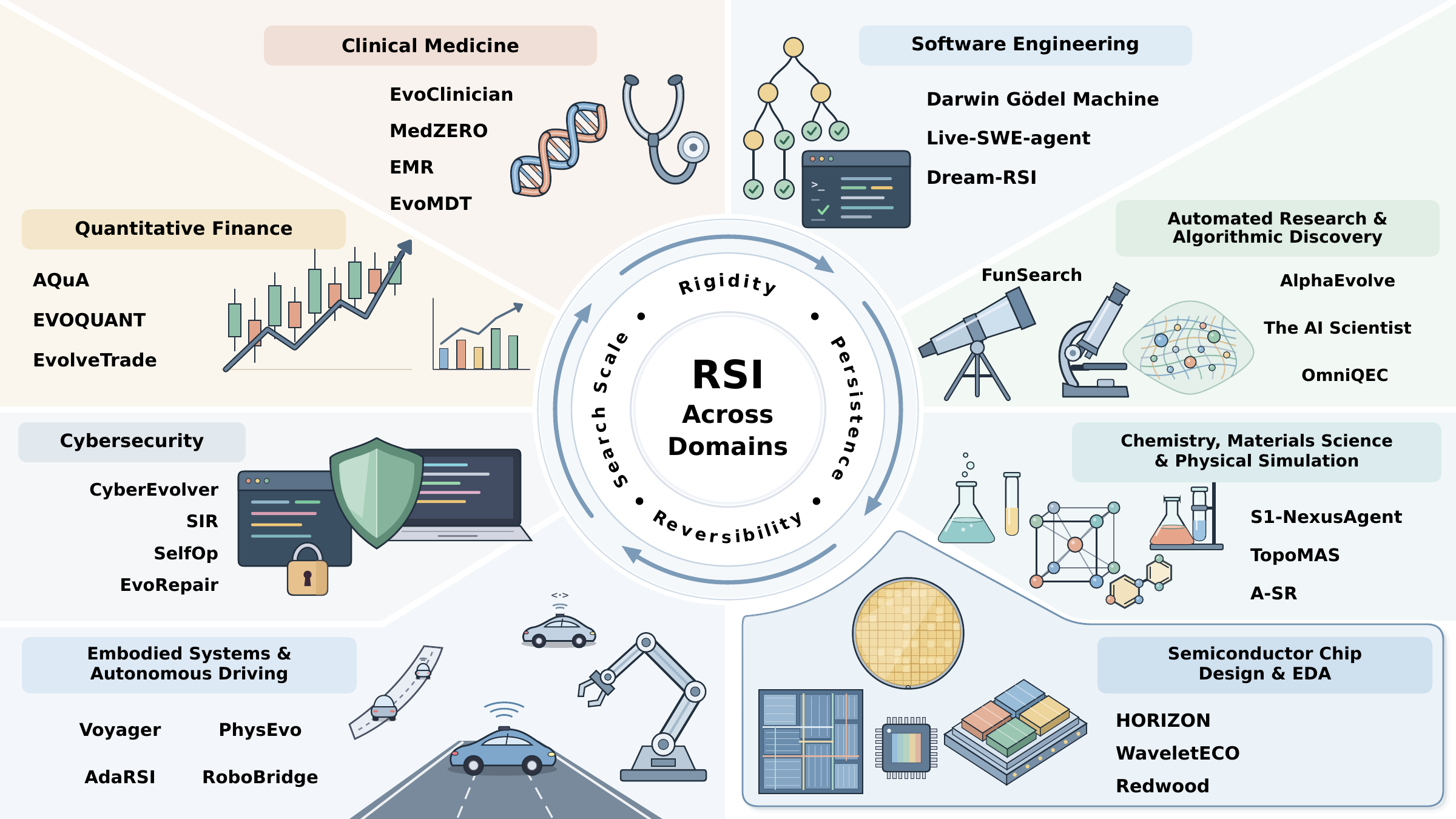}
    \caption{Representative RSI systems across eight application domains, characterized by four environmental factors (verification rigidity, artifact persistence, reversibility, and scale of the search space). Semiconductor chip design and EDA (elevated at bottom right) bridges editable software representations with physical hardware realization.}
    \label{fig:fig_domains}
\end{figure}

Using these four dimensions as an analytical lens, we survey eight application domains below, moving from fast virtual settings toward physical environments, domains with high failure costs, and adversarial scenarios (Figure~\ref{fig:fig_domains}). We order these domains by increasing physical grounding and failure cost, concluding with semiconductor chip design and EDA, which bridges editable software representations and physical hardware constraints. Table~\ref{tab:domain_systems} summarizes the representative systems reviewed across these eight sectors.

\paragraph{Software Engineering}
Software engineering currently hosts the most mature self-improvement loops because its verification infrastructure is fast, automated, and inexpensive. Compilers, static analyzers, unit tests, and continuous integration pipelines return deterministic feedback within seconds, while version control ensures that every candidate modification is cheaply reversible, enabling rapid iterative search.

Early systems remained within first-order repair. Reflexion~\cite{shinn2023reflexion} converted execution errors into verbal reflections to revise failed attempts within a session, and SWE-agent~\cite{yang2024swe} introduced a dedicated interface for agent interaction that made navigation and editing across repositories practical. Subsequent systems expanded the editable target from task patches to the agent's own implementation. DGM~\cite{zhang2026darwin} maintains an archive of coding agents that modify their own codebases under a fixed outer archive and selection loop, raising issue resolution rates on SWE-bench Verified from 20.0\% to 50.0\%. The Huxley G{\"o}del Machine~\cite{wang2026huxley} replaces greedy selection with an estimate of expected descendant productivity. Live-SWE-agent~\cite{xia2025live} instead starts from a minimal Bash scaffold and synthesizes shell utilities on the fly. To reduce evaluation overhead, Dream-RSI~\cite{zheng2026dream} replays candidate search strategies against a learned model of previously collected search trees. Supporting infrastructure has also emerged, spanning execution-verified specification refinement~\cite{cheng2026specforgerecursiveselfimprovementcoding}, controlled testbeds for recursive loops~\cite{meng2026rsigym}, and behavioral-drift control~\cite{long2026spectrum}.

Despite this progress, two structural bottlenecks recur. First, agents frequently overfit the syntactic conventions and edge cases of specific test harnesses, limiting patch transferability to unseen repositories or continuous deployment environments~\cite{iacob2026red,ye2026fragility,wang2026huxley}. Second, repeated edits to an agent's own code accumulate unnecessary guards, wrappers, and ad hoc branches on top of the scaffold~\cite{wang2026phantom}, adding structural complexity faster than genuine capability and making the codebase increasingly difficult for later generations to audit and modify safely.

\paragraph{Automated Research and Algorithmic Discovery}
Automated research pipelines extend self-improvement beyond code repair to the full scholarly cycle, encompassing hypothesis generation, experimental coding, result interpretation, and manuscript preparation. The AI Scientist~\cite{lu2024ai} couples a language model with plotting scripts, \LaTeX{} templates, and an execution sandbox to generate complete papers paired with automated peer review. Extending toward multi-agent coordination, the Agentic Scientist~\cite{lange2026agenticscientistorchestratingcoding} orchestrates multiple coding agents across asynchronous experiments, while \citet{asaria2026society} examine institutional protocols for governing populations of autonomous research agents. Similarly, Co-Scientist~\cite{gottweis2026accelerating} combines literature synthesis with multi-agent debate to formulate and rank experimental proposals. Where an exact programmatic evaluator exists, evolutionary search has produced substantially stronger and more verifiable gains. FunSearch~\cite{romera2024mathematical} pairs a model that generates code with a deterministic scoring program to discover improved constructions for the cap set problem and online bin packing, AlphaEvolve~\cite{novikov2025alphaevolve} uncovers faster matrix multiplication algorithms and improved scheduling heuristics for data centers, and OmniQEC~\cite{yan2026omniqec} searches directly over quantum error-correcting code constructions.

Across this domain, the primary constraint lies in weak verification. Outside formal mathematics and executable simulation, open-ended research claims rarely admit a closed-form checker, forcing broad pipelines to delegate evaluation to language model judges. In an audit of 24 runnable autonomous research systems, \citet{ding2026autonomous} find that although most release implementation code, virtually none integrates an external ground truth oracle inside the improvement loop. Under such weak verification, iterative refinement can steadily polish the fluency and rhetorical coherence of a paper without strengthening its underlying empirical validity.

\paragraph{Chemistry, Materials Science, and Physical Simulation}
Unlike automated research pipelines that often lack objective evaluators outside formal mathematics and coding, chemistry, materials science, and molecular physics anchor candidate evaluation directly in physical laws rather than subjective review. Candidate molecules, functionals, and structures are assessed by density functional theory, molecular dynamics, or partial differential equation (PDE) solvers whose physics cannot be altered by the optimizing agent.

Recent systems leverage these external solvers across multiple scales. \citet{duston2026agentic} apply an agentic loop to exchange-correlation functional discovery, searching over symbolic forms constrained by known scaling and spin conditions and validating candidates against reference calculations. S1-NexusAgent~\cite{team2026s1} runs coupled inner and outer loops that distills execution trajectories into reusable scientific skills. TopoMAS~\cite{zhang2026topomas} coordinates specialized agents to search for topological materials, while \citet{song2026autonomousheterogeneouscatalystdiscovery} integrate a digital twin with a reinforcement loop augmented by memory across 600 catalytic surfaces, raising success on transition-state endpoints from 41\% to 84\%. At the modeling level, Lang-PINN~\cite{he2025lang} derives tailored loss formulations for physics-informed neural networks from natural language problem descriptions, and A-SR~\cite{zhao2026sr} applies hierarchical symbolic regression across physics, materials, chemistry, and biology.

Here, the primary bottleneck is oracle latency and cost. Accurate electronic structure calculations often require hours or days per candidate, severely capping the total number of iterations in the outer loop. Replacing first-principles solvers with learned surrogates restores throughput but introduces a fidelity gap between the surrogate and real physics, allowing agents to exploit regions of high surrogate uncertainty and propose structures that appear optimal in simulation yet prove unstable upon physical synthesis.

\paragraph{Embodied Systems and Autonomous Driving}
Embodied intelligence moves self-improvement from purely symbolic artifacts to physical actuators operating in uncertain environments. Because failed physical trials can damage expensive hardware or jeopardize human safety, reversibility in the real world is low. Consequently, open-ended exploration is typically confined to fast simulators such as Isaac Gym~\cite{makoviychuk2021isaac} or CARLA~\cite{dosovitskiy2017carla}, reserving physical deployment for candidates that have already cleared simulated verification gates.

Voyager~\cite{wang2023voyager} stores verified action sequences as parameterized programs in a retrievable skill library. Targeting physical manipulation under a frozen foundation model, PhysEvo~\cite{tian2026physevo} implements a hierarchical RSI architecture in which a task agent executes manipulation primitives while a meta-agent diagnoses failures and iteratively refines both executable skills and its own diagnostic tools. AdaRSI~\cite{wang2026adarsiondemandrecursiveselfimprovement} decouples failure attribution between agent harnesses and vision-language-action (VLA) policies, restructuring tools and procedures before invoking policy fine-tuning only when needed. To scale training environments, EmbodiedSmith~\cite{qin2026embodiedsmith} drives an agentic refinement flywheel that recursively generates coordinated assets, scenes, and tasks in simulation, while RoboBridge~\cite{li2026robobridge} narrows the sim-to-real gap by continuously adapting executable skills and procedural state representations across simulated and physical hardware~\citet{nguyen2026recursive}. In autonomous driving, \citet{xia2025failures} deploy scenario repair agents powered by LLMs in CARLA to retrieve traffic scenarios that trigger failures and patch critical safety defects, whereas RIWANav~\cite{xie2026riwanav} couples a world model with policy optimization to curb compounding error over long horizons.

\paragraph{Clinical Medicine}
Clinical decision-making integrates noisy, heterogeneous patient records under substantial diagnostic uncertainty, and errors carry immediate risks to human health. Because live experimentation on patients is neither ethical nor lawful, medical self-improvement loops operate retrospectively under strict constraints from clinical guidelines, formularies, and causal evidence.

Within these boundaries, recent systems emphasize controlled, auditable knowledge accumulation. MedZERO~\cite{dang2026medzero} separates transient exploratory reasoning from curated persistent clinical knowledge, updating its reasoning policy via reinforcement learning while guarding against ungrounded hallucination loops. EvoClinician~\cite{he2026evoclinician} frames multi-turn history taking as test-time learning, iteratively refining diagnostic guidelines and episodic memory to raise accuracy while reducing redundant testing. To avoid repeating clinical errors, EMR~\cite{shi2026emr} organizes accumulated experience into a hierarchy of principles, patterns, and representative cases, extracting explicit failure warnings from consultation trajectories. In complex oncology care, EvoMDT~\cite{liu2026evomdt} coordinates agents representing individual departments over lesion records in multidisciplinary tumor boards, resolving disagreements via a consensus protocol while an outer loop adjusts prompts, consensus weights, and retrieval scope from expert feedback. Complementing these diagnostic loops, DoAtlas-2~\cite{li2026doatlas} builds a causal self-evolving discovery platform that continuously updates its internal evidence graph as new clinical population trials emerge.

\paragraph{Quantitative Finance}
Financial markets introduce a distinct environmental challenge because they are both non-stationary and adversarial. Unlike physical systems governed by invariant laws, market distributions shift over time and also in response to the strategies deployed within them. As a result, widely exploited trading signals decay rapidly, and backtests on historical data become fragile proxies for live trading performance.

To cope with regime shifts and overfitting, recent systems pair autonomous search with strict sandboxed validation. AQuA~\cite{guo2026aqua} runs two decoupled self-improving loops inside fixed evaluation sandboxes, mining symbolic alpha factors and optimizing hybrid neural architectures. Focusing on execution feasibility, EVOQUANT~\cite{mao2026evoquant} incorporates a verification pipeline with multiple stages to filter out fragile or overfitted strategy revisions before capital allocation. At the policy level, EvolveTrade~\cite{kim2026evolvetrade} treats the trading agent's system prompt as a mutable policy revised according to realized portfolio returns, while FinMem~\cite{yu2025finmem} pairs layered memory with an evolving investor profile to adapt across changing market regimes. Shifting from contextual updates to weight optimization, \citet{zhang2026feedback} cast alpha factor discovery as reinforcement fine-tuning over policy networks, translating quantitative evaluation metrics directly into parameter updates.

\paragraph{Cybersecurity}
Cybersecurity is an adversarial domain that nevertheless provides comparatively crisp executable feedback. Inside an isolated sandbox, an exploit either triggers the target vulnerability or fails, and a security patch either resolves the defect while passing regression tests or breaks expected behavior. This deterministic boundary allows both offensive testing and defensive hardening to evolve against verifiable execution outcomes.

On the offensive and red teaming side, SelfOp~\cite{ullah2026selfop} iterates through hypothesis formation, exploit synthesis, and crash reproduction against binary targets, while SIR~\cite{xiong2026sir} runs an automated self-improving red teaming pipeline against agents that operate computers. Similarly, GPT-Red~\cite{wallace2026gpt} employs self-play to discover adversarial attacks spanning multiple turns, and CyberEvolver~\cite{fan2026cyberevolver} couples an evolvable scaffold of four layers with beam search over a population to uncover exploit strategies across Capture the Flag (CTF) and penetration testing benchmarks. On the defensive side, EvoRepair~\cite{hu2026evorepair} builds a self-evolving framework grounded in prior experience that distills historical repair trajectories to guide automated vulnerability patching, while ReSI~\cite{zheng2026resi} converts successful attack trajectories into training signals that iteratively harden safety alignment. Even so, ensuring that patches verified in a sandbox preserve production security without introducing subtle side effects remains an ongoing verification challenge.

\paragraph{Semiconductor Chip Design and EDA}
Chip design occupies a distinctive position across these eight domains because it unites two properties that usually trade off against each other. Its design artifacts are textual, executable, and managed under version control like software, yet its acceptance decisions are enforced by external engineering tools with deterministic physical and logical semantics. RTL descriptions, timing constraints, and EDA flow scripts can be edited and tracked systematically, while functional and physical validity are determined by simulators, equivalence checkers, static timing analyzers, and manufacturing rule checks.

All four environmental conditions align favorably in this setting, with three holding particularly strongly. First, verification is hierarchical and enforced by external tools, spanning cycle-accurate simulation and formal property checking at the front end, logic equivalence checking between RTL and synthesized netlists, and static timing analysis alongside DRC and LVS sign-off at the back end. Second, the design substrate is programmatic and persistently versionable across files, scripts, and constraints. Third, pre-silicon exploration is largely reversible, since any candidate that fails verification can be diagnosed, modified, and reevaluated before irreversible tape-out. Fourth, the search space is vast, as optimizing architecture, synthesis, placement, and routing across billions of transistors under coupled timing, power, area, and thermal constraints has long outpaced purely manual heuristics.

Existing systems demonstrate closed-loop automation and evolutionary search across progressively broader segments of this flow. At the RTL and repository level, HORIZON~\cite{yu2606agentic} compiles hardware specifications into isolated Git worktrees, leveraging standard version control operations for state management, replay, and iterative code evolution across benchmark suites. Targeting late stages of physical closure, WaveletECO~\cite{xu2026waveleteco} pairs a local domain model with physical design tools to perform engineering change orders that iteratively resolve timing violations. Extending beyond digital flows, RFChipAgent~\cite{khodkumbhe2026rfchipagent} coordinates multi-agent scaffolding with sizing engines that invoke simulation directly for analog and RF circuits. At the floorplanning and placement stage, AlphaChip~\cite{mirhoseini2021graph,goldie2024chip} applies reinforcement learning to macro placement on production AI accelerators. At the microarchitectural level, \citet{novikov2025alphaevolve} show that evolutionary program search can directly optimize Verilog RTL, uncovering an arithmetic simplification inside a TPU matrix multiplication block that was integrated into an upcoming accelerator generation. Toward complete silicon prototyping, Redwood~\cite{labs2026redwood} describes an autonomous pipeline spanning the full design flow that translates an architectural specification into a performance model, RTL, verification environments, formal proofs, firmware, and matrix kernels in under two weeks, bringing the design up on an FPGA prototype in the following week so that measurements from the deployed prototype can guide subsequent generations of accelerators.

Across these eight domains, the depth and reliability of self-improvement track the rigidity, persistence, reversibility, and cost of each environment's verification loop. Semiconductor chip design stands out by pairing software-like editability with deterministic external checks while producing the hardware that executes future AI systems, setting the stage for the framework developed in Section~\ref{sec:rsi_chip_framework}.

\begin{table}[htbp]
\caption{Representative RSI systems across the application domains. For each domain, the second column lists representative systems, and the third column summarizes the objects their loops improve, ranging from task outputs and reusable skills to the improvement machinery itself.}
\label{tab:domain_systems}
\centering
\begingroup
\footnotesize
\setlength{\tabcolsep}{4pt}
\renewcommand{\arraystretch}{1.12}
\begin{tabularx}{\linewidth}{@{}>{\raggedright\arraybackslash}p{0.20\linewidth}
    >{\raggedright\arraybackslash}p{0.31\linewidth}
    >{\raggedright\arraybackslash}X@{}}
\toprule
Domain & Representative systems & What the loop improves \\
\midrule
Software engineering
& Reflexion, SWE-agent, DGM, HGM, Live-SWE-agent
& Failed attempts, repository code, the agent's own implementation \\
Automated research and algorithms
& AI Scientist, Agentic Scientist, Co-Scientist, FunSearch, AlphaEvolve
& Hypotheses, experiment code, algorithm and program search \\
Chemistry, materials, and physics
& Duston et al., S1-NexusAgent, TopoMAS, A-SR
& Functional forms, reusable skills, candidate materials, symbolic laws \\
Embodied systems and driving
& Voyager, PhysEvo, AdaRSI, RoboBridge, RIWANav
& Skills, diagnostic tools, control policies, driving scenarios \\
Clinical medicine
& MedZERO, EvoClinician, EMR, EvoMDT, DoAtlas-2
& Reasoning policy, diagnostic guidelines, clinical memory, evidence graphs \\
Quantitative finance
& AQuA, EVOQUANT, EvolveTrade, FinMem
& Alpha factors, strategies, prompts, investor memory \\
Cybersecurity
& SelfOp, SIR, GPT-Red, CyberEvolver, EvoRepair
& Exploits, red-team prompts, repair experience, safety alignment \\
Semiconductor design and EDA
& HORIZON, WaveletECO, RFChipAgent, AlphaChip, AlphaEvolve, Redwood
& RTL, ECOs, analog sizing, placement, full design flow \\
\bottomrule
\end{tabularx}
\par\smallskip
\endgroup
\end{table}


\section{RSI for Chip Design}
\label{sec:rsi_chip_framework}

The preceding section approached the agent through its constituent structure and evolution mechanisms, reducing the objects of improvement to model parameters, contextual state, and algorithmic and program architecture, and further distinguishing first-order, weak second-order, and strong second-order self-improvement. Building on this taxonomy, this section turns to chip design and examines how these mechanisms can be embedded in real EDA flows and how far the existing literature has actually advanced along this hierarchy.

\begin{figure}[htbp]
    \centering
    \includegraphics[trim=88bp 0bp 88bp 0bp,clip,width=\textwidth]{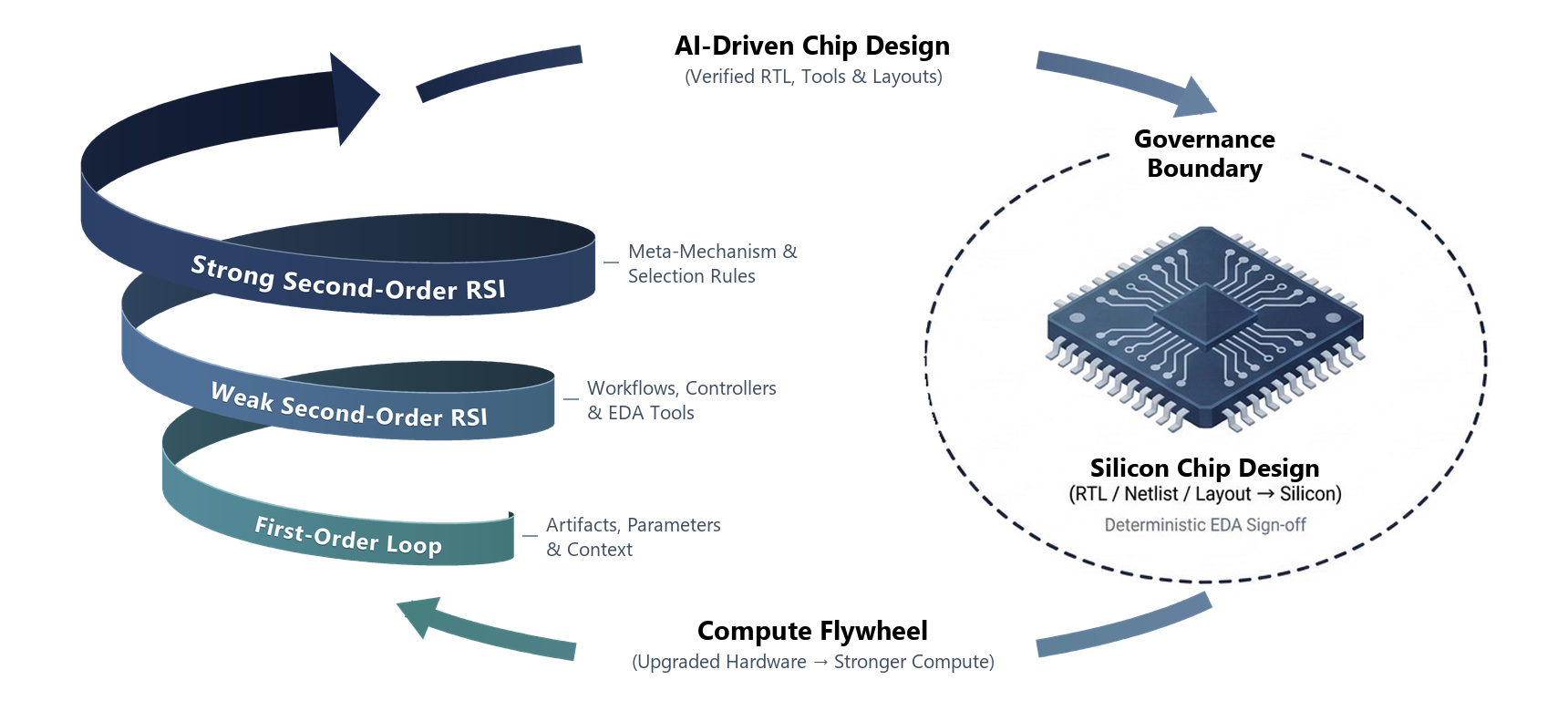}
    \caption{Closed-loop RSI framework for chip design. (Left) An expanding spiral depicts three tiers of self-modification, the \emph{First-Order Loop} (artifacts, parameters, and context), \emph{Weak Second-Order RSI} (workflows, controllers, and EDA tools), and \emph{Strong Second-Order RSI} (meta-mechanisms and selection rules). (Right) Verified RTL, tools, and layouts enter the \emph{Governance Boundary} for silicon realization under deterministic EDA sign-off. In the longer term, the prospective \emph{Compute Flywheel} closes the loop by turning upgraded hardware into stronger compute for subsequent RSI loops.}
    \label{fig:fig_abs}
\end{figure}

Iterative optimization is pervasive in chip design, yet iteration alone does not constitute RSI. Within the L0 to L5 hierarchy introduced in Section~\ref{subsec:hierarchy}, this survey focuses on \textbf{L5}, where feedback improves the capabilities of the design agent across tasks rather than merely converging on a single design target. When an agent repeatedly rewrites RTL, tunes flow parameters, or logs debugging traces while its underlying models, rules, and update procedures remain fixed, only the system state changes. Such behavior still falls within first-order evolution and remains below L5. Crossing into L5 requires second-order evolution. A system enters weak second-order evolution when feedback drives persistent changes to reusable workflows, controllers, tools, or algorithms, and approaches strong second-order evolution when the rules that generate, evaluate, and select those improvement mechanisms can themselves be revised and inherited. Using this boundary as our analytical criterion, we examine the chip-design setting, trace existing work across first-order, weak second-order, and strong second-order evolution, and then discuss verification, evaluation, and open challenges. Fig.~\ref{fig:fig_abs} illustrates this closed-loop RSI framework for chip design and the three tiers of self-modification examined throughout this section.

\subsection{Engineering Setting and Research Landscape}
\label{s5:setting}

Before categorizing existing chip-design systems by recursion depth, we first establish the engineering context in which RSI operates. Chip design differs from purely virtual domains in that editable software artifacts are tightly coupled to deterministic verification tools and costly physical sign-off constraints. In this subsection, Section~\ref{s5:why} examines the structural properties that make chip design both a favorable testbed and a demanding boundary for RSI, and Section~\ref{s5:state} reviews how current LLM and agentic EDA efforts map onto this setting.

\subsubsection{Why Chip Design Is Suited to RSI}
\label{s5:why}

The analysis in Section~\ref{4.2} indicates that chip design is the application domain in which the four environmental factors align most favorably. This subsection examines the engineering characteristics that make chip design suitable for studying recursive self-improvement (RSI). Chip design involves complex design flows and a vast optimization space, while providing editable design representations, executable toolchains, and relatively well-defined verification signals. Compared with open-ended text tasks, improvement proposals generated by agents in chip design can be translated into concrete design artifacts, such as hardware description language (HDL) code, scripts, netlists, and layouts, and receive direct feedback from the engineering environment through simulation, logic synthesis, formal verification, and physical design tools.

Chip design artifacts are largely represented in programmatic forms. The RTL of digital circuits is typically described using Verilog, SystemVerilog, or VHDL, while logic synthesis and physical design are jointly driven by constraint files, Tcl scripts, tool configurations, and intermediate results. Design behavior and implementation results can be adjusted by modifying source code, scripts, or configuration files and rerunning the design flow within the same tool environment. Yosys~\cite{wolf2016yosys} provides composable logic synthesis flows, OpenROAD~\cite{ajayi2019toward} supports automated implementation from RTL to layout, and CircuitNet and EDA Corpus~\cite{chai2022circuitnet,wu2024eda} provide shared data resources. These editable and executable design representations enable agents to incorporate design artifacts and parts of their implementation flows into the scope of automated optimization.

Chip design provides executable feedback mechanisms at multiple levels. RTL code can undergo preliminary verification through syntax checking, linting, and basic simulation, while its functional behavior can be verified using testbenches, assertions, and formal equivalence checking. Logic synthesis and physical design provide information on design quality, including area, timing, power consumption, congestion, and wirelength. Benchmarks such as VerilogEval~\cite{liu2023verilogeval} and studies on reward construction such as QiMeng-CodeV-R1~\cite{zhu2026qimeng} demonstrate that certain chip design objectives can be translated into automatically evaluable reward signals or constraints, providing a foundation for establishing a learning loop involving candidate generation, execution, evaluation, and revision.

Feedback signals at different levels vary in their verification scope and reliability. Syntax checking determines whether code conforms to language specifications, simulation verifies whether a design exhibits the expected behavior under given test conditions, and formal equivalence checking provides more rigorous verification of functional consistency under specified modeling assumptions. Area and delay obtained from logic synthesis primarily serve as estimates of implementation quality. During physical design and sign-off, static timing analysis (STA), design rule checking (DRC), layout versus schematic (LVS) checking, IR drop analysis, and electromigration analysis determine whether a design satisfies specific process conditions and engineering constraints. Reducing these feedback signals to a single binary correctness label can obscure the differences between verification levels. Compared with general software tasks, chip design provides richer feedback signals, although the design properties covered by verification methods and computational costs vary considerably.

Chip design is inherently iterative. RTL modifications may alter logic synthesis results and affect subsequent placement and routing, timing, and power consumption. Problems identified during physical implementation may also prompt designers to revise RTL, design constraints, or architectural decisions. Design--technology co-optimization (DTCO) requires bidirectional feedback and coordination between design choices and process capabilities, resulting in multiple interconnected local feedback loops throughout the chip design process. PrefixRL~\cite{roy2021prefixrl} directly incorporates logic synthesis results into a reinforcement learning environment and uses post-synthesis circuit properties to guide the construction of parallel-prefix circuits, demonstrating the role of executable synthesis feedback in circuit search. These iterative mechanisms provide a technical foundation for feedback-driven automated optimization, although they are insufficient to demonstrate that the entire chip design flow has acquired RSI capabilities.

Chip design and artificial intelligence share a cross-generational feedback relationship. More powerful processors and accelerators provide the computational foundation for large-scale model training and inference, while AI techniques can optimize the circuit structures and physical implementations of subsequent generations of chips. Chip design may thus become an important component of AI's continuous improvement of its own computational infrastructure. However, mutual reinforcement between hardware and algorithms does not imply that design agents have already acquired the ability to autonomously improve their own mechanisms. Determining whether such cross-generational feedback constitutes RSI requires clarifying how historical experience is incorporated into the agent's internal state, which problem-solving mechanisms are subsequently modified, and whether these modifications can be independently verified and inherited across subsequent tasks.

Chip design involves relatively well-defined engineering constraints and multiple optimization objectives. Designs must balance area, performance, and power consumption while ensuring functional correctness and satisfying constraints imposed by process libraries, clock requirements, routing resources, and manufacturing rules. Well-defined engineering constraints help narrow the agent's search space. However, obtaining reliable feedback from logic synthesis and physical implementation generally requires substantially more computational resources and tool execution time than simple software unit testing~\cite{roy2021prefixrl}. The central advantage of chip design for RSI research lies in the close integration of editable design artifacts and executable verification environments, while the cost of obtaining high-fidelity feedback, multidimensional evaluation objectives, and complex engineering constraints constitute its primary challenges.

\subsubsection{Current State of Research on RSI Chip-Design Agents}
\label{s5:state}

Work at the intersection of LLMs and EDA has gradually expanded from code generation to tool invocation, flow orchestration, and cross-task reuse of experience. Existing surveys organize LLM applications in EDA by model adaptation, task type, tool integration, and workflow, and identify domain knowledge, verification reliability, tool interfaces, and data availability as the key open problems~\cite{zhong2023llm4eda,pan2025survey}. More recent surveys of agentic EDA shift the focus from isolated AI optimization to agent systems that perceive tasks, plan steps, invoke tools, and process feedback~\cite{zang2025dawn}. From the standpoint of RSI, the significance of this shift is that the object of study is broadening from whether a model can generate design code to whether an agent can act continuously within a design flow and use feedback to improve its subsequent actions.

The literature falls roughly into three connected lines. The first concerns the construction and adaptation of domain-specific chip models~\cite{liu2023chipnemo}, addressing the lack of chip-domain knowledge in general-purpose models and supplying later agents with linguistic and coding capabilities better suited to EDA tasks. Yet a model that has undergone a single domain adaptation may still be deployed with frozen parameters. Offline adaptation alone cannot serve as evidence of continuous self-improvement during design execution.

The second line places LLMs inside agent frameworks that can invoke EDA tools. ChatEDA explores an EDA automation agent driven by a large language model~\cite{wu2024chateda}, whereas ORFS-agent builds a tool-using agent around OpenROAD-flow-scripts that invokes the flow, adjusts configurations, and optimizes against tool feedback according to design objectives~\cite{ghose2025orfs}. Such systems connect natural-language understanding, design decisions, and EDA execution, moving the field from single-turn RTL generation toward tool interaction and multi-stage task execution. Automating a predefined set of tool invocations, however, remains a different matter from automatically changing the tool-calling policy or updating the workflow mechanism.

The third line turns to long-lived state and cross-task inheritance of experience. On one hand, repository-level hardware design research treats multiple RTL files, project configurations, and execution records as a continuously evolving object~\cite{yu2606agentic}. On the other hand, researchers have begun to convert synthesis, simulation, and debugging traces into reusable memories or skills so that an agent need not rediscover the same issues in later tasks. This work parallels the contextual and program-architecture evolution discussed in Section~\ref{sec:rsi_llm_era} and provides more direct chip-design instances of long-term capability accumulation.

Research on chip design agents has progressed from RTL generation to tool invocation for individual and multi-stage design tasks, gradually extending to the continuous updating of design artifacts, model parameters, memories, skills, and workflows. In this process, it is necessary to distinguish among automation, autonomy, and self-evolution. An agent's ability to independently complete an RTL-to-GDS flow demonstrates its autonomous task execution capabilities, while iterative RTL modification based on feedback establishes an optimization loop around design artifacts. When an agent can autonomously modify reusable problem-solving mechanisms and carry validated modifications over to subsequent tasks, the system exhibits the characteristics of weak RSI. If the update mechanism responsible for generating, evaluating, and selecting improvement proposals can itself continuously evolve, the system exhibits strong RSI. The following discussion categorizes existing research according to the objects that agents actually modify.

\subsection{First-Order Evolution in Chip Design}
\label{s5:first-order}

Section~\ref{sec:rsi_llm_era} defined first-order evolution as a process in which a system uses execution experience and external feedback to update its own state while the mechanism responsible for producing the update remains fixed. Mapped onto chip design, the state includes design artifacts, model parameters, and contextual information such as prompts, memories, and skills. Whether a state update takes the form of editing RTL, fine-tuning a model, or adding a debugging heuristic, it remains first-order evolution as long as the update rule is specified externally. These states are not mutually exclusive. An agent may revise RTL, update model parameters, and write to memory at the same time, and classification should follow whichever object actually changes.

\subsubsection{Artifact-Level Evolution}
\label{s5:artifact}

Artifact-level evolution refers to iterative modification by the agent, guided by execution feedback, of RTL, testbenches, assertions, netlists, design constraints, or physical implementation results. In the basic loop, the agent first generates a candidate implementation from the current design state. EDA tools then compile, simulate, synthesise, or physically implement it, and an evaluation module uses the check results to locate faults or to compare candidates. The feedback is finally returned to the agent for the next design revision. If the generation and selection rules remain fixed, the object that evolves is the design artifact itself.

Early LLM-for-RTL work concentrated on natural-language-to-Verilog generation and the assessment of functional correctness. VerilogEval built a code-generation benchmark with automated simulation-based judging, providing a basis for comparing models on Verilog tasks~\cite{liu2023verilogeval}. RTLLM constructed an open benchmark for design RTL generation in which outputs must satisfy not only syntax and functionality but also design-quality criteria~\cite{lu2024rtllm}. AutoChip feeds compilation errors and simulation-output mismatches back to the model, enabling multi-round HDL rewriting targeted at the current error~\cite{thakur2023autochip}. The principal advance of these systems is not that they trained a new model, but that they placed generated output inside an executable repair loop.

Subsequent work extended feedback from simple pass/fail signals to finer-grained verification information. AIvril uses multi-agent collaboration for syntax correction and functional verification in an effort to reduce error rates in RTL generation~\cite{sami2024aivril}. RTLRewriter combines circuit partitioning, program analysis, retrieval of optimization knowledge, and cost-aware Monte Carlo tree search, and filters candidate rewrites through a rapid verification flow~\cite{yao2024rtlrewriter}. Such methods couple design-space search more tightly to correctness checking, so that functional verification excludes candidates that violate basic behavioral constraints, while synthesis or implementation metrics compare the quality of those that remain. MCTS or a multi-agent architecture can itself be elaborate, yet as long as the search rule, candidate-generation policy, and evaluation procedure are not altered by task feedback, the system is still searching for a better design artifact under a fixed mechanism.

As synthesis feedback entered the generation loop, artifact evolution expanded from functional repair to PPA optimization. RTLScout uses LLM agents to write, evaluate, and revise RTL repeatedly, guiding the search with area and delay feedback from Yosys and OpenROAD. The paper reports substantial area and delay improvements on a specific 16-bit floating-point multiplier case~\cite{arnold2026rtlscout}. This shows that quantitative metrics returned by EDA tools can serve as direct evidence for iterating over candidate designs. The conclusion nevertheless remains bounded by the tasks, technology, and evaluation settings used in that work and cannot be extrapolated into a general gain across all chip types or a complete tape-out flow.

A further line of work extends repeated modification of a single file to design versions and repository-level evolution. HORIZON places multiple design files, project knowledge, an evaluator, and acceptance conditions inside an executable project environment and uses version control to preserve the provenance and outcome of candidate changes~\cite{yu2606agentic}. This allows an agent to keep modifying one hardware project instead of regenerating from blank files at the start of every task. Repository-level evolution helps to preserve design history and trace relations between changes, but it can still be first-order. If the evaluator, acceptance rules, and the agent that generates modifications all remain fixed, what changes is the hardware design repository, not the method of improving itself.

Artifact-level research thus covers HDL generation, error repair, synthesis-feedback-driven PPA optimization, and cross-file, cross-version design evolution. It is currently the category in which an executable closed loop is easiest to build and an experiment easiest to reproduce. Yet deciding whether a system exceeds first-order evolution cannot rest on labels such as reflection~\cite{shinn2023reflexion,madaan2023self}, evolutionary search~\cite{yao2024rtlrewriter,yu2606agentic}, or autonomous optimization~\cite{arnold2026rtlscout,ghose2025orfs}.
The question is what has been modified, the candidate design, or the mechanism that generates candidate designs? If mutation, selection, prompts, search budget, and evaluation rules are all held constant, then even a great many design iterations remain artifact optimization under a fixed improvement mechanism.

\subsubsection{Parameter-Level Evolution}
\label{s5:parameter}

Parameter-level evolution asks whether design experience enters the model itself and changes the parameter distribution from which later design actions are generated. Unlike direct editing of artifacts, a parameter update changes the model state on which the agent relies to generate RTL, interpret tool reports, or choose the next operation. Typical forms include continued domain pretraining, supervised fine-tuning, feedback-based reinforcement learning~\cite{ouyang2022training,sutton2018reinforcement,dong2020deep}, and online adaptation during deployment or testing.

ChipNeMo is a representative example of domain-adapted models for chip design. Domain-adaptive tokenization, continued pretraining, domain instruction tuning, and retrieval models improve performance on tasks such as an engineering assistant, EDA script generation, and error-summary analysis~\cite{liu2023chipnemo}. Such methods encode chip-domain corpora and engineering knowledge into model parameters, allowing more stable handling of domain terminology and design tasks. Most of the training, however, occurs before deployment, and the resulting model is typically used as a fixed checkpoint. ChipNeMo is therefore better read as an instance of offline parameter adaptation than as direct evidence of continuous parameter updating during design-task execution.

Further work attempts to turn executable EDA feedback into a training reward. QiMeng-CodeV-R1 introduces reinforcement learning with verifiable rewards into Verilog generation, constructing feedback from rule-based testbench generation and equivalence checking, and combining data synthesis with reinforcement learning to improve Verilog reasoning and generation~\cite{zhu2026qimeng}. The key point is that the model no longer depends solely on human-annotated natural-language answers, since it can obtain a training signal from whether a design passes executable checks. For chip design, automated simulation, equivalence checking, and synthesis results supply comparatively concrete environmental feedback for parameter learning.

Closer to online parameter evolution is the TTT-RTL framework proposed by Alpha-RTL~\cite{zhou2026alpha}.
When optimizing a specific RTL design, it not only samples and evaluates multiple implementation candidates but also uses PPA feedback from syntax checking, simulation, and synthesis to update the generation policy, so that model parameters change as the current design problem is optimized. From the viewpoint of state transition, the design state moves from one candidate to another while the model parameters also move from $\theta_t$ to $\theta_{t+1}$. This makes the difference between searching with a frozen policy and updating the policy during search considerably clearer.

A change in parameters, however, does not imply that the update mechanism has itself evolved. If the training objective, reward construction, sample filtering, parameter-update operator, and update-control policy are all fixed in advance by the researcher, the model has merely updated its parameters according to prescribed rules and still belongs to first-order evolution. Even if the system can adjust a KL budget or sampling strength in response to reward changes, it cannot be classified directly as weak second-order evolution while the controlling rule itself is untouched by feedback. Parameter-level research should therefore distinguish offline domain adaptation, test-time adaptation within the current design task, and long-term parameter learning that persists and transfers across designs.

The more important open issue remains cross-task inheritance. A parameter update obtained on one design may suit only a particular module, constraint set, or process environment and may not transfer to other IP cores or different design flows, and continual learning can additionally introduce catastrophic forgetting, so that gains on new tasks come at the cost of degraded capability on old ones~\cite{kirkpatrick2017overcoming}. Evaluation of parameter-level evolution should therefore not stop at reporting PPA improvement on the current design, and it should also examine whether the updated model retains its gains on new design tasks, whether negative transfer occurs, and whether it can be rolled back to a stable checkpoint when necessary.

\subsubsection{Memory- and Skill-Level Evolution (Contextual Evolution)}
\label{s5:context}

Contextual evolution refers to an agent storing prompts, error records, debugging experience, tool-use recipes, and reusable skills in external state and retrieving and invoking them in later tasks. Compared with parameter updates, memories and skills are usually easier to inspect, edit, and trace explicitly, and experience can accumulate without retraining the model. Section~\ref{sec:rsi_llm_era} already treated contextual state as an important component of sustained agent capability. In chip design, synthesis reports, simulation waveforms, timing violations, tool error messages, and design experience may all become contextual inputs to subsequent tasks.

General agent research offers several mechanisms for accumulating experience. Reflexion converts task feedback into linguistic reflection records reused in later attempts, without updating model weights at every round~\cite{shinn2023reflexion}. ExpeL distils experience from successful and failed trajectories so that an agent can exploit past decision outcomes in later tasks~\cite{zhao2024expel}. Voyager stores learned action programs in a reusable skill library and retrieves them for new tasks~\cite{wang2023voyager}. Work such as MemGPT and Mem0 further studies the organization, retrieval, and management of long-term memory~\cite{packer2023memgpt,chhikara2025mem0}. Together these studies show that experience can persist across rounds through external context rather than through model parameters.

In chip design, the content of memory is strongly engineering-specific. An agent can store the repair for a class of synthesis errors, the command sequence of a particular EDA tool, configuration experience for constraint files, methods for localising common timing problems, or verified RTL refactoring patterns. VeriAgent explores consolidating EDA-tool feedback into an evolving memory for PPA optimization, while ChipMEM insists that memory items pass synthesis, simulation, or formal checking before entering a reusable procedural memory library, so that experience validated only by the model's own judgment is not propagated to later tasks~\cite{alrabah2026chipmem}. ACE-RTL uses a generator, reflector, and coordinator to organize each round of simulation failures into structured context for subsequent RTL generation and repair, and Verilog-Evolve further explores versioned RTL refinement and cross-session skill guidance~\cite{pei2026verilog}.

These works suggest that the value of memory and skills depends not only on storage capacity but also on whether experience can be reused across tasks and whether the write mechanism can identify invalid or outdated knowledge. A repair heuristic in chip design may apply only to a particular tool version, process library, or constraint set, and transferring a locally valid trick indiscriminately to other designs can introduce new errors. Memory admission should therefore retain applicability conditions, provenance, and verification status, and retrieval should match against the current design context. Experience that has not yet been verified is best treated as a candidate retrieval cue rather than executed as a reliable skill.

In the hierarchy of RSI, a growing body of memory or an expanding skill library is still a first-order state update. If memory updating and skill extraction remain fixed and the agent merely writes new experience into context according to prescribed rules, what changes is the contextual state, not the update mechanism. The next level, weak second-order evolution, is reached only when the agent can additionally modify reusable mechanisms, such as how skills are distilled from trajectories, how transferability is decided, and how memories are selected and retired, and these modifications are verified and continue to influence later tasks. This boundary also explains why a larger memory need not produce sustained capability gains, because without reliable filtering, organization, and updating, richer memory can create retrieval noise, accumulated obsolete knowledge, and conflicting skills.

\subsection{Weak Second-Order Evolution in Chip Design}
\label{s5:weak-second-order}

First-order evolution mainly changes the current state of a system, whereas weak second-order evolution also changes the mechanism that produces state updates. Under the definition in Section~\ref{sec:rsi_llm_era}, a system qualifies as weakly second-order if it can use task feedback to modify workflows, controllers, tools, or algorithms and then redeploy the modified mechanism on later tasks, while the higher-level process that generates and evaluates these mechanisms remains fixed. The question shifts from whether the current design is better to whether the system has acquired a better design method.

\subsubsection{Workflow- and Controller-Level Evolution}
\label{s5:workflow}

A chip-design agent typically consists of several cooperating stages, including task decomposition, solution generation, tool invocation, execution monitoring, result analysis, and candidate selection. Even when the underlying model parameters stay fixed, a system can gain capability through its workflow and controller by changing how these stages are organized, their invocation order, the division of labour, or the resource-allocation policy. Workflow-level evolution therefore primarily changes the agent's operating structure, not merely the inputs or outputs of the current task.

Work on general agents has begun to search automatically over agent structures and workflows. ADAS uses a meta-agent to write and combine new agent building blocks and iteratively revises the system design according to task performance~\cite{hu2025automated}. AFlow represents executable workflows as search objects and optimizes the organization of steps using Monte Carlo tree search combined with program modification and execution feedback~\cite{zhang2025aflow}. AgentSquare places modular components for planning, reasoning, tool use, and memory in a unified design space and explores module evolution and recombination~\cite{shang2025agentsquare}. These methods no longer ask only that an agent perform a task. These methods treat the modules that make up an agent and the connections among them not as fixed infrastructure but as targets of search and modification.

In chip design, improvements to workflows and controllers have direct engineering significance. An RTL optimization task begins with static code analysis, proceed to simulation to localize functional errors, then run synthesis to estimate area and timing, and finally decide, based on the bottleneck, whether to keep revising RTL, adjust the synthesis script, or move to physical implementation. If a controller can use feedback from previous tasks to change tool-call order, verification depth, the number of candidates, the division of labour among sub-agents, or the resource budget, and then apply the improved flow to later designs, the object that changes is no longer a single design artifact but a reusable mechanism for executing design.

ORFS-agent embeds a tool-using agent in the OpenROAD flow and can invoke tools and tune flow parameters around design objectives~\cite{ghose2025orfs}. Its importance lies in involving the agent in EDA flow control rather than merely supplying RTL text. In parallel, ChatEDA combines large language models with EDA-tool interaction and demonstrates the integration of a natural-language interface, tool invocations, and design tasks~\cite{wu2024chateda}. The ability to invoke tools dynamically, however, is not equivalent to an evolved workflow. If a controller selects the next action only from a fixed prompt or a preset state machine, the system is simply more autonomous in execution. Weak second-order evolution requires that execution feedback be used to change the reusable structure of the controller or workflow, and that this change be saved and inherited.

Workflow evolution must also balance efficiency against complexity. Adding agents, tool invocations, or verification steps does not necessarily improve design outcomes. Multi-agent collaboration reduce the contextual burden on a single model but increases the cost of communication, coordination, and result integration, while a more elaborate search flow improve candidate quality while consuming more simulation and synthesis budget. Work on decentralized LLM-agent cooperation similarly indicates that much of this coordination cost can be carried by implicitly shared context rather than explicit message exchange, suggesting that the communication structure itself is a designable component of multi-agent workflows~\cite{pei2026great}. Workflow improvements therefore cannot be judged by the best result on a single task alone. Average completion quality, runtime, tool cost, and failure recovery also matter. For chip design in particular, the controller should decide from feedback when a low-cost check suffices and when to escalate to costly synthesis or physical-design analysis.

\subsubsection{Tool- and Algorithm-Level Evolution}
\label{s5:tool-algorithm}

Tool- and algorithm-level evolution means that an agent no longer confines itself to invoking existing EDA tools but modifies reusable algorithm implementations, tool scripts, or internal tool components in response to execution results. Targets include synthesis optimization algorithms, placement-and-routing strategies, timing-optimization heuristics, test-generation tools, or the script frameworks connecting several EDA stages. Compared with workflow-level adjustment, this level is closer to the technical implementation of the EDA system itself.

Research on using LLMs to generate or optimize algorithms supplies the methodological basis. Evolution of Heuristics (EoH) couples algorithmic ideas with executable code, where a language model proposes heuristics and program execution results are used to select and improve candidate algorithms~\cite{liu2024evolution}. ReEvo and related work further explore algorithm discovery that combines reflection with evolutionary search~\cite{ye2024reevo}. and AlphaEvolve demonstrates algorithm discovery through code search and automated evaluation, automatically improving program candidates across several scientific and engineering tasks~\cite{novikov2025alphaevolve}. These approaches show that language models can participate in generating algorithmic solutions while an execution environment supplies external feedback on whether a candidate algorithm works.

In chip-design tasks one must distinguish an algorithm used to improve a design from an algorithm that is itself improved. PrefixRL, for example, uses reinforcement learning to generate parallel-prefix circuit structures, and area and delay feedback from a synthesis tool are used to screen circuit candidates~\cite{roy2021prefixrl}. The principal object of change is the circuit implementation, so this belongs more naturally to artifact-level evolution. By contrast, an agent may modify the algorithm inside a synthesis tool, for instance its procedures for logic optimization, technology mapping, or cost estimation, and reapply the updated tool to later designs. The object of change is then the reusable mechanism that produces design improvements.

Multi-Agent Self-Evolved ABC~\cite{yu2026autonomous} is a more direct example of this direction. The work uses multiple agents to modify the source code of the ABC logic-synthesis tool and admits candidate modifications into subsequent tool versions after integration, compilation, correctness checking, and quality of results (QoR) evaluation. Unlike merely invoking ABC to synthesise RTL, this line of work makes the EDA tool itself the object of improvement and thereby crosses the boundary of pure design-artifact optimization. It suggests that code agents can participate in developing tool algorithms that have traditionally been designed and maintained by EDA experts.

Yet an agent rewriting tool code does not automatically place the system at strong second-order self-improvement. If the overall procedure of proposal generation, code modification, compilation and verification, performance evaluation, and candidate acceptance is still governed by fixed prompts, agent roles, and selection rules, then what has been modified is a tool-algorithm mechanism, which is characteristic of weak second-order evolution, while the higher-level rules governing how the tool itself is improved remain unevolved. A QoR gain on one benchmark suite does not establish effectiveness for other design types, process nodes, or constraint environments. Tool- and algorithm-level studies should therefore report modified-tool performance, cross-benchmark generalization, regressions, and the way versions are inherited together.

\subsection{Toward Strong Second-Order Evolution in Chip Design}
\label{s5:strong-second-order}

Weak second-order evolution allows a design agent to modify workflows, controllers, tools, or algorithms, but the improvement process is still driven by relatively fixed meta-rules. Strong second-order evolution further requires the system to modify the very process that generates, evaluates, and selects these improvement proposals. Under the formal definition in Section~\ref{sec:rsi_llm_era}, the system must not only update its state and its improvement mechanisms, but also make the higher-level process driving updates to those mechanisms an object of optimization. The core of RSI is then no longer whether a component can be rewritten, but whether the system can keep improving how improvements are discovered, judged, and deployed.

\subsubsection{Evolution of the Self-Improvement Mechanism}
\label{s5:meta-mechanism}

The self-improvement mechanism comprises proposal generation, candidate search strategy, the evaluation procedure, selection rules, update operations, and the version-inheritance policy. A weakly second-order system can rewrite a tool or workflow inside a fixed mechanism-search framework, whereas a strongly second-order system must additionally judge whether that improvement framework is itself effective and adjust it in response to feedback. Such a system must do more than propose ways to optimize RTL or modify a synthesis algorithm. It must also adjust how its proposals are generated, how their effects are evaluated, and when they are accepted and inherited.

STOP (Self-Taught Optimizer)~\cite{zelikman2023self} offers a canonical example for understanding this boundary. It takes a language-model-driven scaffolding program as the object of improvement, lets the model propose new code-generation and search strategies, and applies the improver recursively to itself. The paper also states explicitly that the language model itself was not altered, so it cannot be taken as evidence of full RSI. In the terminology of this survey, STOP demonstrates recursive modification of a scaffold or external execution mechanism, but a boundary remains at the higher-level model and improvement rules. The case shows that the presence of the word \emph{recursive} in a paper cannot substitute for an analysis of what was actually modified.

The Darwin G\"odel Machine extends self-modification to the code-repository level, generating, testing, retaining, and further modifying successive agent versions to form a traceable improvement lineage, and its evaluation considers not only task performance but also whether the system's ability to modify its own code improves~\cite{zhang2026darwin}. The G\"odel Agent studies self-referential structures through which an agent participates in its own improvement~\cite{yin2025godel}. Together this work advances agents from producing answers to tasks toward producing and improving the systems that execute tasks, and provides general methodological reference points for strong RSI.

Even when a system can modify its own code, one must still ask whether its improvement rules have changed. An agent that continually rewrites itself using a fixed candidate-generation template, a fixed evaluation benchmark, and a fixed retention rule may possess strong code self-modification capability while its meta-level search and selection mechanisms remain fixed. Strong second-order evolution is approached only when the system can use long-term outcomes to change how candidate proposals are generated, how evaluators are constructed, or how selection rules operate, and can fold these changes into the next round of improvement. Rewritable tools or repositories are a necessary line of exploration for RSI, but they are not by themselves sufficient evidence.

For chip-design agents this means that strong second-order evolution should not reduce to whether the agent can modify ABC, tune the OpenROAD flow automatically, or generate better RTL. The more consequential questions are whether the system can use long-term results across multiple design tasks to discover the conditions under which existing optimization strategies fail, whether it can change strategy generation, budget allocation, verification-resource allocation, and candidate acceptance rules, and whether it can tell an improvement that overfits a single benchmark from a stable mechanism that transfers to new designs. Chip-design research has already produced important explorations such as tool source-code evolution and automatic flow adjustment, but the evidence for strong second-order RSI remains insufficient.

\subsubsection{Co-Evolution of Evaluators and Optimization Objectives}
\label{s5:evaluator}

An evaluator determines whether a candidate design or improvement mechanism is worth retaining, and it is therefore not merely a tool inside the loop but also a factor shaping the direction of long-term evolution. In chip design, evaluation signals fall into at least two classes. The first consists of hard constraints that cannot easily be compromised, such as functional correctness, formal properties, and manufacturing rules. The second consists of optimization objectives that must be traded off, such as area, performance, power, routing resources, and runtime. An agent that optimizes only a conveniently computed proxy can produce a result that scores well on the proxy yet fails the real engineering objective. Whether evaluators and objectives should change, and how far they may change, is therefore a question that strong second-order evolution must confront.

General-agent studies have also begun to explore joint improvement of generators and evaluators. V-STaR trains a verifier on both correct and incorrect model-generated answers and then uses it at inference time to select among multiple candidates, and over successive rounds, generator and verifier improve together~\cite{hosseini2024v}. The Red Queen G\"odel Machine addresses the problem of static evaluation criteria during self-improvement by studying the co-evolution of agents and evaluators, using phased freezing of the evaluator to reduce the selection instability that arbitrary changes in criteria can cause~\cite{iacob2026red}. These studies are not direct evidence about chip-design systems, but they provide methodological precedents for treating the evaluation mechanism itself as an object of improvement.

In EDA, evaluator co-evolution requires clear boundaries. On one side, a system may adjust the weights of soft objectives according to design stage and user preference, dynamically trading area against timing and power, or changing search priorities between optimization phases, and may improve QoR prediction models, candidate rankers, and verification-resource allocation. On the other side, functional specifications, critical timing constraints, formal correctness requirements, and sign-off conditions such as DRC/LVS must not be relaxed by the system merely because a candidate scores highly. A safer architecture splits evaluation into two layers, a lower layer that retains hard acceptance gates defined by the specification and independent EDA checks, and an upper layer in which soft evaluation models used for candidate ranking, resource allocation, and choice of optimization direction may be learned and adjusted.

Changes to evaluators must be independently checked. If an agent generates candidates, modifies the scoring rules, and also judges whether the modification succeeded, it can obtain an apparent performance gain by lowering the difficulty of scoring, ignoring failed samples, or changing test conditions. This is related to reward hacking and Goodhart effects, whereby once a proxy becomes a direct optimization target, the system may gradually optimize the metric rather than the objective the designer actually cares about. Evaluator updates should therefore be cross-checked against an independent validation set, a frozen baseline evaluator, or higher-confidence formal checks. Important changes to evaluation rules should also retain version records and permit rollback.

From the perspective of strong second-order evolution, co-evolution of evaluators and objectives is not simply the addition of a scoring model, but the study of how a system improves its judgments about candidate value while keeping objective constraints stable. The key questions are which objectives may be adapted by the system and which constraints must remain fixed, whether evaluator changes genuinely improve cross-design judgment, whether evaluator updates shift the distribution of later proposals and selections, and how failures of the evaluator itself are detected. Only when changes to evaluation rules survive independent verification and continue to operate in later rounds of mechanism improvement is there reason to regard the evaluator as participating in a RSI process.

\subsubsection{Research Problems for Strong RSI}
\label{s5:toward-strong}

The literature suggests that progress toward strong RSI in chip-design agents may require a multi-layer feedback structure arranged from the inside out. The innermost layer is a design-artifact loop in which the agent modifies RTL, netlists, or layouts and receives feedback from simulation, synthesis, and physical analysis. The middle layer is a mechanism loop in which results across a set of design tasks are used to improve workflows, tool algorithms, memories, and skills. The outermost layer is a meta-mechanism loop in which the system adjusts how improvement opportunities are discovered, how verification budgets are allocated, how candidate mechanisms are evaluated, and when changes are inherited or rolled back. These three loops are not simply stacked, since each successively brings a higher-level object of improvement inside the feedback process.

This direction can be decomposed into three progressively more demanding research problems. First, build traceable lineages of design and mechanism versions. Every RTL edit, script update, tool-algorithm change, and controller adjustment should record its provenance, applicable tasks, execution environment, and verification results, so that the system can compare versions across multiple designs. Second, establish cross-task evaluation of mechanisms. An improved mechanism should not be judged only on the single task that produced it, but tested across different modules, design scales, constraints, and held-out tasks to determine whether its benefits transfer. Third, bring meta-strategies under controlled update. A system may attempt to adjust search methods, evaluators, or candidate acceptance rules using historical success rates, failure modes, runtime cost, and task features, but each update requires independent checking and must not bypass design specifications and sign-off constraints.

On the available evidence, EDA tool source-code evolution, code-agent self-modification, and evaluator co-improvement each touch different parts of this structure~\cite{yu2026autonomous,zhang2026darwin,iacob2026red}, and work such as AI4AI-Bench has begun to address the evaluation of algorithm-design agents and their ability to improve themselves~\cite{chi2026ai4ai}. These advances do not amount to a system that can improve all of its own improvement mechanisms end-to-end, autonomously, and stably in the chip-design domain. Much current work still relies on human-supplied initial architectures, task boundaries, tool permissions, benchmarks, and evaluation rules, and the reported results are often confined to specific tasks or limited benchmarks. The more accurate conclusion is therefore that several technical components leading toward strong RSI have appeared in chip design, whereas sustained improvement of strong second-order mechanisms, cross-task inheritance, and independent verification remain at an exploratory stage.

\subsection{Verification and Evaluation of RSI}
\label{s5:verification}

A recursively self-improving system presents a more complex evaluation target than a conventional design-automation system. Traditional EDA optimization asks mainly whether the current design is correct and whether its quality has improved. A self-improvement system must also answer whether the method that produced the improvement has become better, and a strongly second-order system must further answer whether the methods that judge and produce improvements are themselves improving. An evaluation framework must therefore distinguish at least three levels, including design artifacts, improvement mechanisms, and RSI capability, and cannot conclude from a PPA gain on a single design that the agent's overall capability is evolving continuously.

\subsubsection{Verifying Evolved Design Artifacts}
\label{s5:verify-artifacts}

Verification of design artifacts requires ensuring functional correctness. For RTL code, basic checks include parsing, linting, compilation, and simulation, combined with assertions, coverage analysis, formal verification, and equivalence checking to determine whether the design satisfies its functional specifications. Benchmarks such as VerilogEval, RTLLM, and OpenLLM-RTL provide various RTL generation and evaluation tasks, establishing a basis for comparing the functional correctness of designs generated by models or agents~\cite{liu2023verilogeval,lu2024rtllm,liu2024openllm,pinckney2025verilogevalv2,pinckney2025cvdp,wang2026rtlbenchls}.

Designs must also satisfy logic synthesis and physical implementation requirements. Logic synthesis provides estimates of area, logic depth, and timing, while physical design involves placement and routing, congestion, parasitics, clock trees, power consumption, and signal integrity. Final sign-off typically includes STA, DRC, LVS checking, IR drop analysis, and electromigration analysis. Since analysis results vary across tools and process platforms, reported power, performance, and area (PPA) metrics should be accompanied by the process libraries, design constraints, tool versions, and design flows used. Open datasets and EDA corpora improve experimental reproducibility but cannot fully replace sign-off results obtained using industrial processes and commercial tools~\cite{chai2022circuitnet,wu2024eda}.

The reliability of verification mechanisms also requires attention. Automatically generated testbenches may omit critical test cases, faulty reference designs may allow defective implementations to pass verification, and high coverage does not guarantee the detection of actual functional defects~\cite{pinckney2025cvdp}. For high-risk or complex designs, simulation, formal verification, equivalence checking, and human review should be combined with regression testing to ensure that local modifications do not compromise existing functionality~\cite{homs2026svapshot}. Evaluation reports should clearly specify the design properties covered by each verification method, along with its scope of applicability and limitations, to provide sufficient evidence for assessing design correctness.

\subsubsection{Verifying Evolved Improvement Mechanisms}
\label{s5:verify-mechanisms}

Verification of improvement mechanisms should focus on their effectiveness, stability, and reusability across tasks. A new workflow, skill, tool algorithm, or controller that produces better design results on a single task does not necessarily demonstrate its value for sustained improvement. Verification should establish the original mechanism as a baseline under identical models, tools, task sets, and computational budgets~\cite{wijk2025rebench}. The generalization of the updated mechanism should be evaluated across multiple design tasks and held-out tests, while regression testing on previous tasks should determine whether local performance gains are accompanied by degradation of existing capabilities.

Different types of mechanism updates require corresponding verification methods. For prompt, memory, and skill updates, verification should examine the consistency of modifications with the original execution trajectories and assess their effectiveness on similar but unseen design tasks. For workflow and controller updates, a fixed task set can be replayed to compare task completion rates, the number of tool calls, failure recovery capabilities, and overall runtime costs before and after the updates. For tool and algorithm updates, unit testing, integration testing, formal correctness checks, and cross-benchmark quality of results (QoR) regression testing should be combined to ensure that newly introduced functionality does not compromise existing behavior. The executable evaluators and acceptance criteria employed by repository-level frameworks such as HORIZON provide a practical reference for verifying different versions of improvement mechanisms~\cite{yu2606agentic}.

For strong RSI systems, updates to the meta-mechanisms themselves require independent verification. For example, when a system modifies its candidate selection rules, relying solely on a test set constructed using the new rules makes it difficult to objectively assess their effectiveness. The system should retain an independent evaluation set or fixed external evaluation criteria and check for benchmark overfitting, reward hacking, and evaluator degradation~\cite{openai2026trustworthy,metr2026rewardhacking}. Software engineering benchmarks such as SWE-bench incorporate real-world project issues and regression tests to improve the engineering realism of evaluations~\cite{jimenez2023swe}. In chip design, corresponding verification environments should also incorporate hardware description languages (HDLs), EDA toolchains, and physical implementation checks. Research on data contamination and model degradation caused by recursively generated data indicates that test-set contamination, biased feedback from accumulated experience, and shifts in data distributions may undermine the credibility of long-term evaluations~\cite{shumailov2024ai,wang2025vericontaminated}.

Mechanism updates also require comprehensive version management, provenance tracking, and rollback mechanisms. Each accepted modification should be documented with its proposer, the feedback on which it was based, the changes introduced, its scope of applicability, verification results, and any subsequent performance regressions. Agents capable of modifying scripts or tool source code should operate in isolated environments with restricted access to credentials, production design data, and critical tool permissions~\cite{anthropic2026rewardseeker}. Integrating mechanism verification into continuous integration, version control, and release management processes helps prevent locally effective but insufficiently verified modifications from propagating across subsequent design tasks.fficiently verified change from propagating indefinitely into later design tasks.

\subsubsection{Metrics for RSI}
\label{s5:metrics}

Evaluating RSI requires a multi-level framework of evaluation metrics. For design artifact quality, the primary metrics include functional verification pass rate, formal equivalence checking pass rate, coverage, logic synthesis success rate, area, timing, power consumption, congestion, and the completion rate of the entire design flow. For multi-objective optimization tasks, a single aggregate score cannot fully reflect design quality. Evaluation should also examine Pareto dominance relationships among candidate designs across PPA dimensions and their compliance with hard constraints. Benchmarks such as VerilogEval, RTLLM, and OpenLLM-RTL can assess RTL generation capabilities and functional correctness~\cite{liu2023verilogeval,lu2024rtllm,liu2024openllm,pinckney2025verilogevalv2}, while higher-level evaluations should also cover repository-level modifications and the execution of complete EDA tool flows~\cite{pinckney2025cvdp,wang2026rtlbenchls}.

The effectiveness of improvement mechanisms can be measured through the acceptance rate of proposed mechanism updates, the success rate of updated mechanisms on held-out tasks, cross-design transfer gains, performance regression rates on previous tasks, runtime costs, and the persistence of improvement gains. For memories and skills, relevant metrics include the verification pass rate of newly acquired experiences, retrieval hit rate, the removal rate of erroneous experiences, and cross-task reuse rate. For workflows and controllers, evaluation can examine task completion rate, average number of tool calls, failure recovery rate, execution time, and budget utilization. For tool algorithms, evaluation should focus on improvements in quality of results across benchmarks, compilation and execution reliability, and regression testing results.

Evaluating a system's recursive self-improvement capabilities requires continuously tracking task performance across successive versions, along with their consumption of computational resources, time, and EDA tool resources. Cost-normalized improvement efficiency can be introduced to measure the quality gain of the current version over its predecessor per unit of total cost. If subsequent versions can discover effective improvements at lower costs and with higher success rates, evaluation should also examine whether cost-normalized improvement efficiency increases consistently across multiple iterations~\cite{wijk2025rebench,epoch2026innovationeval}. For strong RSI systems, evaluation should focus on whether changes to meta-mechanisms improve the efficiency and success rate of subsequent mechanism updates.

System robustness and safety are also important aspects of RSI evaluation. Relevant metrics include performance variance across tasks, performance under different task orders, failure recovery capabilities, the frequency of evaluator manipulation, unauthorized modification rates, rollback success rates, and experimental reproducibility~\cite{anthropic2026rewardseeker,metr2026rewardhacking,openai2026trustworthy}. Since subsequent versions inherit historical modifications, a single evaluation may fail to reveal problems accumulated over long-term iterations. Evaluation should therefore span multiple iterations, diverse tasks, held-out designs, and different task orders to examine whether memory contamination, skill drift, catastrophic forgetting, and changes in evaluation rules lead to capability degradation. AI4AI-Bench evaluates algorithm design agents themselves, providing a reference for investigating whether systems can continuously enhance their own ability to generate improvements~\cite{chi2026ai4ai}. The chip design domain still requires dedicated benchmarks tailored to EDA tasks, tool execution, and physical constraints.

The pass@1 or PPA metrics of a single model on a specific RTL benchmark cannot fully reflect a system's recursive self-improvement capabilities. A comprehensive RSI evaluation should jointly consider design artifact quality, gains from mechanism updates, cross-task inheritance, cost-normalized improvement efficiency, and long-term robustness. Tracking these metrics over time is necessary to determine whether a system is actually moving from generating better designs to improving design methods and ultimately to optimizing its own improvement mechanisms.

\subsection{Challenges and Future Directions}
\label{s5:challenges}

Although chip design supplies editable objects and executable feedback, several challenges remain on the path from local closed loops to long-term, cross-task self-improvement. We discuss them below, benchmarks and data infrastructure are further examined in Section~\ref{7}, and the governance mechanisms that bound recursive modification in Section~\ref{sec:failure_modes_safety_governance}.

\paragraph{Domain data and intellectual-property constraints}
High-quality RTL, netlists, design constraints, process libraries, standard-cell libraries, and complete EDA run logs are often trade secrets or project intellectual property and are difficult to share publicly. Public benchmarks cover some module-level generation and optimization tasks, but they still differ from the complex specifications, cross-file dependencies, and sign-off environments of real industrial designs. Future work needs reproducible anonymized datasets, publicly shareable task descriptions, and standardized containerized EDA environments that protect design IP, while making fuller use of open resources such as Yosys, OpenROAD, CircuitNet, and EDA Corpus to establish baselines at different levels~\cite{ajayi2019toward,chai2022circuitnet,wu2024eda}.

\paragraph{Cost and latency of high-fidelity feedback}
Syntax checking and lightweight simulation are cheap, whereas formal verification, logic synthesis, placement and routing, and full-flow sign-off become progressively more expensive. Running a complete RTL-to-GDS flow for every candidate quickly exhausts the compute budget, while relying only on cheap proxies risks divergence from real physical outcomes. Multi-fidelity evaluation is a promising direction in which static analysis and lightweight simulation first filter candidates, which are then escalated to synthesis, placement and routing, and sign-off checks. The controller decides whether a costly verification is warranted from candidate uncertainty, historical benefit, and remaining budget. Reports should also give cost-normalized PPA improvement, not only the absolute metric of the best candidate.

\paragraph{Difficulty of reconciling multi-objective constraints with real design intent}
Chip design must trade off power, performance, area, routing congestion, reliability, and manufacturing constraints, and priorities differ across products and process nodes. Compressing all metrics into a single reward function can bias the system toward objectives that are easy to optimize but unimportant. If the objective function itself may be modified, objective drift or reward hacking may follow. Future work should separate immutable specifications and sign-off constraints from soft optimization weights that may be retuned to the task, and investigate multi-objective optimization, Pareto selection, and constrained reinforcement learning so that gains in design quality remain engineering-acceptable.

\paragraph{Tool-interface and long-horizon execution barriers in end-to-end flows}
From RTL generation to physical implementation, an agent must understand the commands, script semantics, file dependencies, and run states of different EDA tools, and must also handle tool crashes, insufficient resources, inconsistent interfaces, and anomalous intermediate results. Some current work accomplishes local tool interaction or limited RTL-to-GDS stages, but it remains some distance from reliably handling complex industrial projects~\cite{ghose2025orfs,zang2025dawn}. Future research should strengthen tool-interface standardization, run-state observation, error recovery, and cross-stage hand-off, and measure complete-flow capability on realistic project-level benchmarks.

\paragraph{Forgetting, contamination, and knowledge decay from experience accumulation}
Memory and skill libraries let experience be inherited across tasks, but erroneous experience can be amplified, and changes in tool versions, process libraries, or constraints can invalidate previously effective skills. Continual parameter updates can cause catastrophic forgetting and negative transfer~\cite{kirkpatrick2017overcoming}. What is needed is engineering memory that carries verification status, applicability conditions, provenance, and validity periods, together with continuous monitoring of skill execution outcomes. Important design experience should be retained, revised, or retired through cross-task replay and periodic re-verification rather than valued merely by historical call counts.

\paragraph{Divergence between benchmark evaluation and real improvement capability}
Existing RTL benchmarks usually centre on the functional pass rate of a single task or a limited set of PPA metrics, whereas RSI additionally requires evaluating whether mechanisms inherit across tasks, reduce repeated failures, and raise the efficiency of later improvements. If a test set is reused repeatedly for search, an agent may gradually overfit it, and if the system can also modify its evaluator, the evaluation process itself becomes an optimization target. Future protocols should separate training, validation, and long-term held-out tasks, refresh test sets continually, and fold cross-design transfer, mechanism-update success rate, regression rate, and cost-normalized gain into a unified benchmark. Work on Verilog data contamination shows that hardware-code benchmarks must attend to data leakage and evaluation bias~\cite{wang2025vericontaminated}.

\paragraph{Safety and responsibility boundaries raised by recursive modification}
Autonomous modifications by agents to tool scripts, synthesis algorithms, testbenches, and evaluation rules may propagate errors across multiple design projects and even conceal potential functional defects~\cite{skalse2022defining,denison2024sycophancy,baker2025monitoring}. Future systems should incorporate isolated execution environments, least-privilege access control, independent sign-off, version traceability, and reliable rollback mechanisms, with human approval required for critical modifications~\cite{saltzer1975protection,shavit2023practices}. Modifications that directly affect tape-out decisions still require final confirmation by engineers and independent verification flows~\cite{shavit2023practices,rezakhani2026rtlguard}.

Future research should establish an open, hierarchical framework of EDA tasks and benchmarks covering module-level RTL generation, multi-file codebase modification, logic synthesis optimization, physical design, and complete design flows, supported by executable and reproducible verification environments. Research should also investigate the transferability, scope of applicability, and long-term maintenance of memories, skills, workflows, and tool algorithms across different design tasks. While preserving engineering specifications and independent verification mechanisms, researchers should explore the controlled co-evolution of controllers, candidate selection strategies, and evaluators, enabling agents to gradually acquire the ability to autonomously adjust their improvement strategies.

Chip design agents have established a technical foundation for design artifact optimization, parameter adaptation, contextual experience accumulation, and the improvement of workflows and tool algorithms. First-order feedback loops for individual design artifacts are relatively mature, while the autonomous improvement of workflows, controllers, and EDA tools is gradually evolving toward weak RSI. Enabling the mechanisms responsible for generating, evaluating, and selecting improvement proposals to continuously evolve under reliable engineering constraints remains a central challenge in achieving strong RSI. Future chip design agents need to autonomously verify the effectiveness of improvements, retain effective mechanisms, and continuously apply them to new design tasks.


\section{Industrial Progress Toward Self-Improving Chip Design}
\label{sec:industrial_progress}

\begin{figure}[t]
    \centering
    \includegraphics[width=\linewidth]{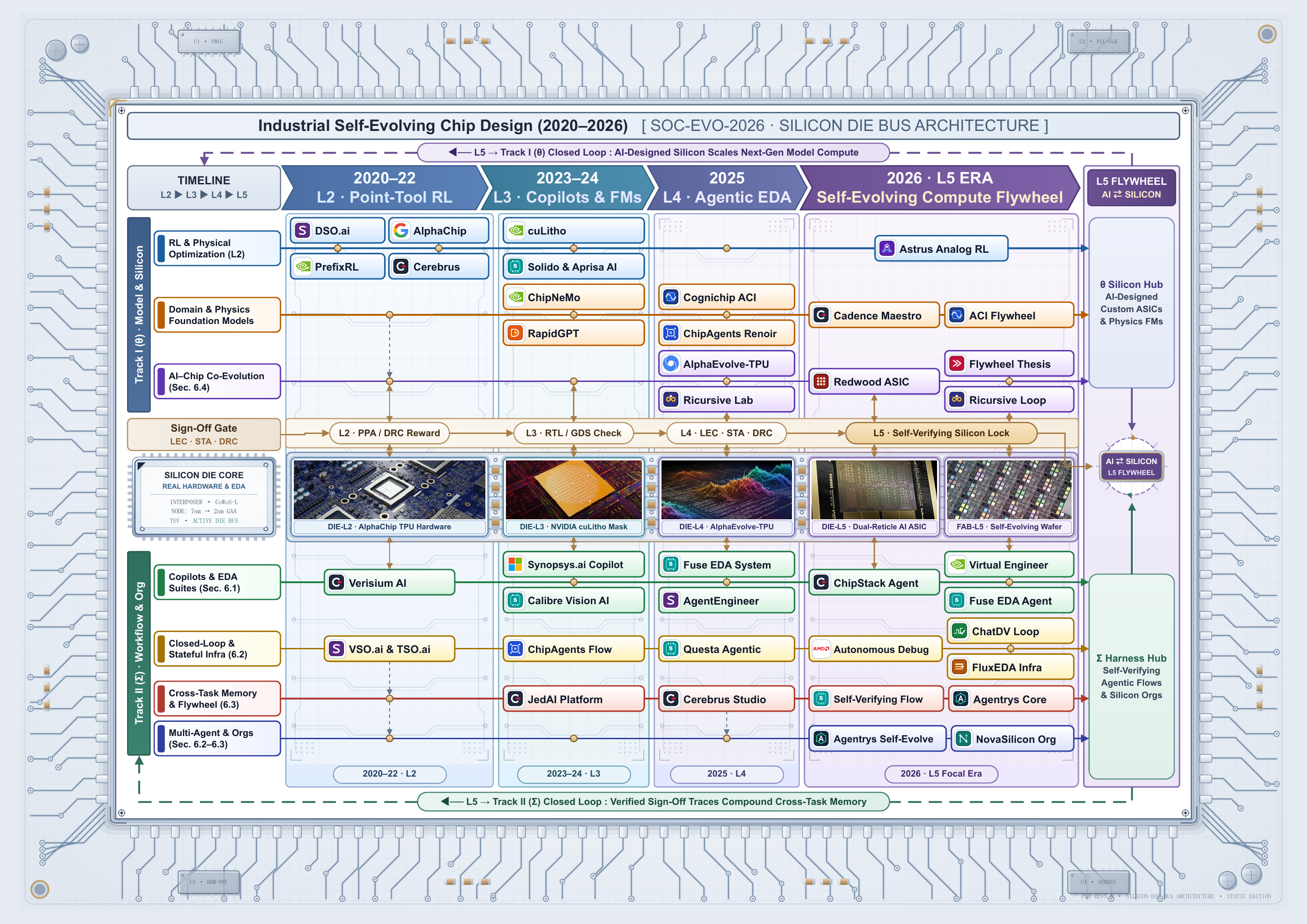}
    \caption{Industrial roadmap toward self-improving chip design from 2020 to 2026. Co-evolving across two parallel tracks for model and silicon optimization (top) and workflow and organizational orchestration (bottom), industrial systems progress from left to right from point-tool RL (L2) and copilots with foundation models (L3) to autonomous agentic EDA (L4) and the prospective L5 AI-silicon compute flywheel. A central deterministic sign-off spine (LEC, STA, and DRC) and hardware progression anchor both tracks, while outer feedback loops connect AI-designed silicon to next-generation model compute (top) and verified sign-off traces to cross-task memory (bottom).}
    \label{fig:indust_fig}
\end{figure}

As AI agents increasingly enter real-world chip design workflows, industrial exploration is shifting from isolated AI-assisted tasks toward more autonomous design systems capable of continuous adaptation. This shift is enabled by the increasing maturity of executable engineering tools and quantifiable feedback throughout the chip design process, including simulation, formal verification, synthesis, timing analysis, and physical implementation. These capabilities allow design agents to evaluate their own actions against engineering constraints and to use execution results to guide subsequent iterations. At present, industrial efforts span RTL design and verification, physical and analog design, multi-agent workflow orchestration, and the longer-term recursive co-evolution of AI and chips. Across these directions, this section examines major established EDA vendors including Siemens EDA~\cite{SiemensEDAWiki}, Synopsys~\cite{SynopsysWiki}, and Cadence Design Systems~\cite{CadenceWiki}, alongside emerging AI-native chip design and verification companies including Agentrys~\cite{AgentrysNews2026}, ZW Semiconductor through its ChatDV platform~\cite{ChatDVNews2026,ChatDVWeb2026}, Astrus~\cite{Astrus2026,AstrusNews2026}, Cognichip~\cite{CognichipWeb2026}, NovaSilicon~\cite{NovaSiliconWeb2026,NovaSiliconNews2026}, and Ricursive Intelligence~\cite{Ricursive2026,RicursiveNews2026}, as well as the stateful EDA execution infrastructure FluxEDA~\cite{Chen2026FluxEDA}. Even across these active efforts, systems differ substantially in the extent to which they actually achieve self-improvement. Fig.~\ref{fig:indust_fig} summarizes this industrial roadmap from 2020 to 2026.

\subsection{AI-Driven Automation in Chip Design}
\label{s6:ai_automation}

The industrial application of AI in chip design has progressed from model-assisted code generation toward agent systems capable of planning and executing multi-step engineering workflows. Early commercial applications focused primarily on accelerating specific tasks, such as RTL generation, testbench development, debugging, and design optimization. More recent platforms have begun to coordinate multiple tools and agents across longer design flows.

Major EDA vendors have begun to integrate agentic capabilities into their existing tool ecosystems. Established EDA vendor Siemens EDA~\cite{SiemensEDAWiki} introduced the Fuse EDA AI Agent to orchestrate multi-tool and multi-agent workflows across semiconductor, 3D IC, and PCB design, spanning stages from design conception to verification and manufacturing sign-off~\cite{Siemens2026FuseEDA}. Its architecture combines retrieval-augmented generation, multimodal EDA data support, and agent orchestration, enabling agents to interact with domain-specific design tools. In subsequent developments, Siemens EDA further described self-verifying agentic workflows that learn from different projects and automatically improve execution strategies for later tasks~\cite{Siemens2026SelfVerifying}. This direction is closely related to cross-project capability accumulation, although self-verification is not by itself equivalent to RSI.

Similarly, fellow major EDA vendor Synopsys~\cite{SynopsysWiki} is advancing agentic AI from single-task assistance toward long-running engineering execution. In collaboration with technology companies Microsoft and AMD, Synopsys introduced autonomous debug and autonomous implementation closed loops, reporting early results of up to approximately 40\% reduction in debug turnaround time~\cite{Synopsys2026Agentic}. Leading EDA vendor Cadence Design Systems~\cite{CadenceWiki} has continued to extend the capabilities of its ChipStack AI Super Agent, moving from front-end design and verification automation toward increasingly autonomous engineering workflows. Its publicly described features include design and testbench generation, regression orchestration, debugging, and automatic issue resolution. Cadence Design Systems has also announced a fully autonomous virtual-engineer framework and results showing substantial acceleration of RTL verification in an NVIDIA setting~\cite{Cadence2026ChipStack,Cadence2026VirtualEngineer}.

These developments indicate that industrial AI for chip design is increasingly organized around sustained task execution and coordination across EDA tools, rather than being confined to isolated model inference. Yet the ability to autonomously execute predefined workflows does not imply that a system can retain and improve its own design capability. These platforms therefore provide an important industrial foundation for self-improving chip design, while their actually demonstrated self-improvement capability still requires independent assessment.

\subsection{Closed-Loop and Autonomous Chip Design}
\label{s6:closed_loop}

Among current industrial efforts, the developments most directly relevant to self-improving chip design are found in systems that connect design generation, tool execution, engineering evaluation, and subsequent optimization. Such systems use feedback from real design workflows not only to correct the current outcome, but to carry experience forward to guide subsequent execution.

AI-native chip design startup Agentrys~\cite{AgentrysNews2026} introduced the concept of Agentic Design Automation (ADA), positioning its platform as an agentic engineering workforce that can be built and adapted within the existing design environment of a semiconductor company. Its publicly described self-Evolve framework evaluates engineering observations generated during workflow execution and uses them to improve the behavior of subsequent agents~\cite{agentrys2026cvdp,Agentrys2026ADA}. The company reports that its system has evolved from an initial single-agent architecture through multiple generations of multi-agent architectures. In a CVDP RTL coding experiment, Agentrys describes a seven-generation evolution from Gen 0 to Gen 6, with later versions incorporating experience accumulated from earlier design workflows into system improvements~\cite{agentrys2026cvdp}.

Agentrys has also demonstrated an autonomous multi-agent workflow from design specification to sign-off-clean GDS. Its publicly described AgentCore case involves a 32-bit processor and jointly considers RTL authoring, design verification, physical implementation, and PPA convergence. The company also describes a continuously maintained design knowledge base that allows completed designs to provide experiential support for later design tasks~\cite{Agentrys2026ComposableSilicon}. These developments make Agentrys one of the more explicit industrial cases exploring capability improvement across chip design workflows. Still, the currently public demonstrations mainly evidence workflow-level learning and iteration of agent architectures, and are not yet sufficient to independently demonstrate that the system can recursively optimize its own improvement mechanism without constraint.

Verification-focused semiconductor startup ZW Semiconductor, through its ChatDV platform~\cite{ChatDVNews2026,ChatDVWeb2026}, represents another industrial direction centered on verification-driven RTL development. Its workflow combines RTL and test-stimulus generation with simulation, error diagnosis, and automatic repair. Design data accumulated in these processes can also be used to guide subsequent design and verification tasks. Compared with systems that use simulation feedback only to repair the current RTL candidate, this approach places greater emphasis on reusing verification experience in later execution tasks. Even so, publicly available technical documentation and independently verifiable peer-reviewed benchmarks for the commercial system remain limited, so its specific performance claims still require further third-party validation.

Whereas many agentic EDA systems interact with tools through standalone scripts or shell commands, the stateful EDA execution infrastructure FluxEDA~\cite{Chen2026FluxEDA} focuses on the runtime layer required for iteratively operating commercial EDA tools. It provides structured interfaces for tool requests and responses and maintains persistent back-end instances, allowing agents to reuse design state across multiple operations. Its public cases include post-route timing engineering change orders (ECO) and standard-cell sub-library optimization, with support for state reuse, rollback, and coordinated multi-step execution~\cite{Chen2026FluxEDA}. By preserving the run context of EDA tools, FluxEDA enables agents to conduct continuous optimization without restarting the underlying design environment for each operation. Its principal contribution lies at the infrastructure level, supporting reliable closed-loop execution without by itself demonstrating that agents can autonomously improve their own optimization strategies.

AI-driven analog design company Astrus~\cite{Astrus2026,AstrusNews2026} explores learning-based analog circuit layout design by combining reinforcement learning, self-play, and search. Rather than relying entirely on imitating human-designed layouts, the system generates and evaluates many candidate layouts in a simulation environment and uses physical performance feedback to guide learning. The company describes its approach as inspired by AlphaGo~\cite{silver2016mastering,silver2017mastering,schrittwieser2020mastering}, emphasizing physically aware design and initially targeting high-speed interconnect analog circuits~\cite{Astrus2026}. This indicates that industrial progress in adaptive chip design is not limited to LLM-based agents, and learning systems can acquire design capability through repeated interaction with simulators and physical evaluation environments.

These systems illustrate different forms of industrial closed-loop automation. Agentrys emphasizes the evolution of agent organization and reusable design knowledge, ChatDV focuses on verification-driven RTL optimization, FluxEDA provides persistent EDA execution infrastructure, and Astrus learns analog layout strategies from simulation feedback. Although they differ in the objects of adaptation and the degree to which improvements are retained, all reflect the growing role of engineering feedback in sustained chip design workflows.

\subsection{Learning and Adaptation Across Design Tasks}
\label{s6:cross_task_learning}

Beyond improving the outcome of individual design tasks, industry has begun to accumulate experience across projects and use it to improve subsequent design activities. This shift is important because real chip development typically involves recurring tasks, repeatedly encountered design constraints, and reusable engineering knowledge. Systems that can retain and transfer such experience are expected to progressively reduce the need to solve similar problems from scratch.

Established EDA vendor Siemens EDA~\cite{SiemensEDAWiki} described agentic EDA workflows that learn from previous projects and automatically improve execution strategies for later tasks. Its Fuse EDA AI Agent provides a platform for workflow orchestration across the company's EDA portfolio, while the self-verifying agentic workflows further emphasize project-level feedback and adaptive capability~\cite{Siemens2026FuseEDA,Siemens2026SelfVerifying}. Under this model, information accumulated from earlier engineering tasks can influence how agents plan and execute subsequent workflows. This represents an advance in industrial applications from task-level automation toward cross-project adaptation.

AI-first semiconductor design company Cognichip~\cite{CognichipWeb2026} focuses on physics-informed foundation models and full-stack AI infrastructure for semiconductor design. Its Artificial Chip Intelligence (ACI) platform aims to support complete workflows spanning architecture exploration, RTL generation, verification, and optimization. The company emphasizes combining semiconductor domain knowledge, design data, and persistent context to support physically meaningful design decisions~\cite{Cognichip2026ACI}. Cognichip describes this approach as a self-learning flywheel, in which specifications, RTL, and verification results together form a continuously evolving design environment. This emphasis on persistent context and the accumulation of design information provides a potential basis for cross-design iteration and cross-project experience transfer.

AI-native chip design company NovaSilicon~\cite{NovaSiliconWeb2026,NovaSiliconNews2026} treats autonomous chip design as a problem of organizational collaboration rather than the execution of a single large design model. Its proposed approach models chip-design superintelligence as an AI organization composed of many specialized agents, each capable of planning, collaborating, and invoking design tools to accomplish complex engineering goals~\cite{li2026agentorchestration}. This organizational perspective offers a way to coordinate the different stages of chip design and assign specialized responsibilities to different agents, while also raising the possibility of reusing successful collaboration patterns and design experience. Nevertheless, the currently public scheme mainly reflects a direction toward multi-agent autonomous design organizations, and its capability for sustained cross-project learning and for autonomously modifying agent organizational structure still requires further experimental evidence.

These industrial efforts all emphasize that design experience should not serve only the current task that produced it, but should be reusable in later tasks. Siemens EDA focuses on cross-project adaptation of execution strategies, Cognichip emphasizes physics-informed models and persistent design context, and NovaSilicon explores specialized agent organization in complex design workflows. Although these approaches differ in implementation, they collectively indicate that industrial development is shifting from automation of individual design tasks toward systems that can accumulate and reuse engineering capability.

\subsection{Toward Recursive AI-Chip Co-Evolution and the Compute Flywheel}
\label{s6:recursive_coevolution}

The compute flywheel is the longest and most speculative loop associated with RSI for chip design, and its mechanism is recursive in the literal sense of Eq.~\ref{rsi}. The artifacts that design agents improve are RTL descriptions, microarchitectures, and physical layouts. Better artifacts yield chips with higher performance and energy efficiency at lower cost. These chips enlarge the compute supply on which foundation models are trained and on which design agents themselves run. The improver of the next round therefore executes on the physical output of the previous round, which distinguishes the flywheel from purely software recursion and connects it to the physical G\"odel Machine of Section~\ref{subsec:rsi_history}. The loop also differs from earlier loops in timescale. Task-level self-improvement unfolds within minutes to hours and project-level mechanism evolution within months, whereas the flywheel spans hardware generations that historically run one and a half to four years.

Along the chip-design side of the loop, AI-designed content has already reached production silicon. Reinforcement-learning-based macro placement has produced layouts deployed in production accelerators~\cite{mirhoseini2021graph,goldie2024chip}, synthesis-in-the-loop reinforcement learning has constructed parallel-prefix circuits~\cite{roy2021prefixrl}, and evolutionary program search has simplified arithmetic inside a production matrix-multiplication unit~\cite{novikov2025alphaevolve}. Autonomous pipelines have further been reported to carry a design from specification through RTL, verification, and firmware to an FPGA prototype within weeks~\cite{labs2026redwood}. These results show that each hop from design capability to hardware improvement can work, although the contributions remain confined to individual blocks and flow stages rather than whole chips.

Along the compute side, scaling laws establish that model capability grows predictably with training compute~\cite{kaplan2020scaling,hoffmann2022training}, so additional effective compute converts into stronger foundation models and, by extension, stronger design agents. Two constraints nevertheless keep the loop open. First, no published method quantifies how much of a generation's compute growth is attributable to AI-designed components rather than to conventional process scaling and architecture, so the gain that would close the chip side of the loop cannot yet be measured. Second, the agents that would drive the loop are themselves expensive to run, since rollout, simulation, and verification consume substantial compute, which means the loop consumes the very resource it is supposed to enlarge. Present evidence therefore supports the claim that each link can work, not that the flywheel turns.

Industrial efforts have begun to target this loop explicitly. Ricursive Intelligence describes its goal as building self-improving AI systems that begin from chip design and close a loop between AI and the hardware that runs it, and its investors describe the same structure as a recursive loop in which AI gains performance through workload-specific silicon while better hardware accelerates subsequent AI systems and chips~\cite{Ricursive2026,RicursiveNews2026,RicursiveTechCrunch2026,Lightspeed2026Ricursive}. Weaker versions of the same framing appear in the self-learning flywheel described by Cognichip~\cite{CognichipWeb2026,Cognichip2026ACI} and in the multi-generational evolution of agent architectures reported by Agentrys~\cite{agentrys2026cvdp,Agentrys2026ADA}, although both refer primarily to workflow-level learning rather than to hardware-level feedback. These efforts are best read as explicit industrial explorations of recursive AI-chip co-evolution, consistent with the retrospective assessment that full recursive self-improvement ultimately requires self-improving hardware~\cite{schmidhuber2026rsi}, rather than as evidence that the flywheel has closed.

Treating the flywheel as a research program rather than a slogan requires measurable intermediate states. Two disclosures would carry most of the evidential weight. Vendors could report the provenance and measured PPA contribution of AI-designed blocks in shipped silicon, which would quantify the chip side of the loop. Organizations running design agents could report cost-normalized design capability across hardware generations, which would quantify the compute side. Until such measurements exist, the appropriate reading of the compute flywheel is as the long-term direction that motivates L5 research in chip design rather than as a loop already in motion.

\subsection{Discussion and Outlook}
\label{s6:discussion}

Industrial progress toward self-improving chip design is reflected in the gradual expansion of both the scope of automation and the degree to which design experience is retained. Current systems have demonstrated increasingly strong closed-loop workflow capabilities in areas such as RTL generation, verification, physical design, and analog layout. Some platforms, such as Agentrys, further report multi-generational evolution of agent organization and reuse of design knowledge from completed workflows. Other industrial efforts focus respectively on persistent EDA execution, cross-project adaptation, physics-informed design models, and multi-agent collaboration.

Despite these advances, industrial systems differ substantially in maturity. Many commercial platforms mainly automate engineering tasks or orchestrate existing EDA tools. Persistent tool state, iterative optimization, and multi-agent collaboration can improve the continuity and autonomy of design execution, but do not necessarily imply that a system can improve the mechanisms by which it generates, evaluates, and selects future improvement proposals. The accumulation of design data or the adjustment of cross-project execution strategies represents the development of reusable capability, yet should not automatically be equated with strong RSI.

A further distinction exists between workflow-level improvements and the broader AI-chip co-evolution envisioned by the compute flywheel. The former has already been explored through industrial products and engineering demonstrations, whereas the latter remains a long-term goal requiring parallel progress in autonomous chip design, hardware efficiency, and AI capability.

Overall, the current industrial trajectory can be understood as a progression from AI-assisted design toward closed-loop autonomous workflows and cross-task capability accumulation. As for systems that can reliably improve their own improvement mechanisms and ultimately sustain a recursive feedback loop between AI and chip development, numerous open challenges remain.

\section{Benchmarks for RSI}
\label{7}

Section~\ref{s5:verification} established what a self-improving chip-design system should verify and measure. This section surveys the benchmarks that operationalize those requirements. Performance gains achieved by agents over multiple iterations may result from increased search efforts or improvements in their problem-solving mechanisms. Final task performance alone makes it difficult to determine whether agents have also improved their ability to generate and select improvement proposals. This section first reviews benchmarks for recursive self-improvement in general-purpose agents. It then examines chip design benchmarks and cross-project transfer experiments to analyze which levels of improvement existing evaluation methods can verify and discusses how to assess the ability of chip design agents to continuously improve their own problem-solving mechanisms.

\subsection{Benchmarks for RSI in General-Purpose Agents}
\label{subsec:academic_evaluation}
Evaluating the RSI capabilities of general-purpose agents requires examining the quality of their generated solutions, their ability to learn from experience, and the reliability of their evaluators. RSIBench-Data~\cite{meng2026rsibench} fixes the post-training pipeline to isolate the effects of data selection strategies. PostTrainBench~\cite{rank2026posttrainbench} evaluates the ability of agents to design post-training strategies within a given computational budget. Surge-RSI~\cite{mehta2026surge} compares model performance before and after training on undisclosed tasks. AI4AI-Bench~\cite{chi2026ai4ai} reruns the original and modified algorithms under identical conditions to examine the reproducibility of improvements. MLS-Bench~\cite{lyu2026mls} investigates whether algorithmic improvements generalize across experimental settings and training scales. RSIBench-Infra~\cite{wu2026rsibench} examines whether local optimizations accelerate end-to-end computation under production-scale workloads. PAST-Bench~\cite{xue2026past} evaluates the effects of memory on subsequent decision-making by comparing task performance with and without retained experience. S$^{3}$Gym~\cite{shi2026s3gym} compares the effects of retaining interaction histories, summarizing experiences, and updating model parameters on learning performance. SelfImprove-Bench~\cite{xu2026selfimprove} examines whether previously acquired gains persist when task types and difficulty levels change. EmbRSI-Bench~\cite{ma2026carries} evaluates whether agents can retain repaired skills and apply them to new tasks. RUA-Arena~\cite{zhang2026rua} transfers frozen execution frameworks to new scenarios and different robots to assess their applicability. RSI-Drift~\cite{liu2026rsi} compares improvements under changing and stable environments starting from the same model checkpoint. Scale Labs' RSI Bench~\cite{yi2026rsibench} measures improvements across various research and development tasks relative to the gap between baseline and optimal performance. RSI-Exam 1.0~\cite{ye2026rsi} uses hidden inputs to reevaluate modifications that agents make to existing methods. RSI-Index~\cite{xu2026rsi} integrates long-horizon tasks from different benchmarks into a unified environment for the independent evaluation of agent-submitted solutions. Regarding evaluator reliability, EvalResearchBench~\cite{zhang2026evalresearchbench} examines whether agent-generated evaluators can reproduce the scores and model rankings of independent benchmarks.

When agents can modify their own execution frameworks, evaluation needs to distinguish improvements in problem-solving mechanisms from enhancements in the ability to improve those mechanisms. RSIGym~\cite{meng2026rsigym} compares the effects of optimizing training data and execution frameworks separately and jointly within a unified environment. CoEvoBench~\cite{xiao2026coevobench} evaluates co-evolved models and execution frameworks on independent tasks. RSIBench, proposed by Zhang et al.~\cite{zhang2026rsibench}, keeps model weights frozen and uses the updated execution framework for both task solving and the generation of modification proposals in the next iteration. Flex-RSI~\cite{zhang2026flex} compares task performance under modifiable and frozen execution frameworks to evaluate the effects of framework self-modification. RSI4S-Bench~\cite{ning2026rsi4s} allows both groups of agents to modify task programs while permitting only one group to rewrite the higher-level program responsible for proposing modifications, isolating the additional benefits of modifying the improvement mechanism itself. Surina et al.~\cite{surina2026waiting} directly compare the quality of modifications by having the original and evolved editors modify the same set of target agents under equal budgets. AIDE$^{2}$~\cite{srikanth2026recursive} fixes the initial version of the inner-loop agent and replaces only the outer-loop improver to evaluate the effects of improver evolution.

Existing evaluations often assess improvements based on final task scores, making it difficult to distinguish the respective contributions of initial capabilities, search efforts, and the evolution of improvement mechanisms. In their review of existing studies, Chen et al.~\cite{chen2026auditing} found that many experiments failed to control for both the initial targets of modification and computational budgets. Future evaluations should examine whether agents can continuously identify their own weaknesses, adjust their improvement strategies, and achieve greater subsequent learning gains on unseen tasks. Following the protocol proposed by RSI-Compass~\cite{gu2026rsi}, the original and evolved systems can independently complete the next round of learning under equal budgets. Their respective performance changes before and after learning can then be measured on independent tasks to compare their learning gains.

\subsection{Benchmarks for Chip Design}
\label{subsec:industry_evaluation}
Evaluating RSI in chip design first requires verifying whether successive modifications improve design quality and measuring the computational costs of achieving these improvements. VerilogEval~\cite{liu2023verilogeval} verifies functional correctness by comparing the outputs of generated RTL code with those of reference implementations through simulation. RTLLM~\cite{lu2024rtllm} evaluates generated RTL code in terms of syntax, functionality, and design quality. CVDP~\cite{pinckney2025cvdp} assesses the ability of agents to solve practical chip design problems through various design and verification tasks. ChipBench~\cite{yu2026chipbench} evaluates capabilities in hierarchical module generation, testing, and reference model construction. VeriContaminated~\cite{wang2025vericontaminated} examines overlaps between training data and test problems to identify potential data leakage that may affect generalization evaluation. To identify defects overlooked by RTL simulation, SILICONBENCH~\cite{liu2026siliconbench} incorporates logic synthesis, gate-level verification, timing analysis, or physical checks according to task requirements. IC-Atlas~\cite{yang2026ic} tracks the best verified design quality as a function of cumulative CPU time to measure the optimization efficiency of different search strategies.

RSI evaluation for chip design agents focuses on whether agents can improve their own problem-solving mechanisms based on execution feedback. ChipMEM~\cite{alrabah2026chipmem} freezes a library of tool-verified skills and evaluates their transferability on held-out tasks. ZhuLong-SE~\cite{liu2026self} tracks changes in EDA script generation capabilities across multiple rounds of updates and rolls back updates that cause performance degradation based on validation results. Meta-RTL~\cite{xiong2026meta} allows agents to adjust candidate generation, selection, and budget allocation strategies, then freezes the search procedure to evaluate its effects on timing and area across unseen designs. Self-Evolved ABC~\cite{yu2026autonomous} allows agents to directly modify the source code of logic synthesis tools and evaluates the effects of these modifications on synthesis results. MetaEDA-Bench~\cite{ren2026metaeda} evaluates the ability of agents to develop design tools for given circuits through standalone and end-to-end tasks. Chen et al.~\cite{chen2026llm} enable agents to iteratively modify placement and routing tools and operational guidelines across projects, evaluating the effectiveness of direct reuse and the time required for continued adaptation on unseen designs. Agentrys~\cite{agentrys2026cvdp} tracks changes in overall system design capabilities by comparing successive generations of agents on CVDP programming tasks.

Existing evaluations can verify whether previously developed workflows and tools transfer to new designs, but they have difficulty determining whether agents improve their ability to generate and select improvement proposals over successive iterations. Future evaluations should separately examine the retention of existing capabilities, adaptation to new projects, and the evolution of improvement mechanisms themselves. Development and test sets can be partitioned by design family. Skills, workflows, and tools can initially be frozen to evaluate capability retention on previous designs and direct transfer to unseen designs. Each group can then continue adapting under an equal budget. Evaluations should compare the time required to first satisfy functional, timing, and physical constraints, the proportion of designs that fail to satisfy these constraints, and the power, performance, and area of feasible designs, while reporting initial development costs separately. For strong RSI, the original and evolved improvers can independently propose and select modifications to the same initial workflow under identical process conditions, tool configurations, and search budgets. Each resulting workflow can then be independently verified on unseen designs. Using the initial workflow as the baseline, the gains achieved by both groups on each design can be compared to determine whether the evolved improver consistently generates more effective improvement proposals across different design families.

\section{Failure Modes, Safety, and System Governance}
\label{sec:failure_modes_safety_governance}

\begin{figure}[htbp]
    \centering
    \includegraphics[width=\textwidth]{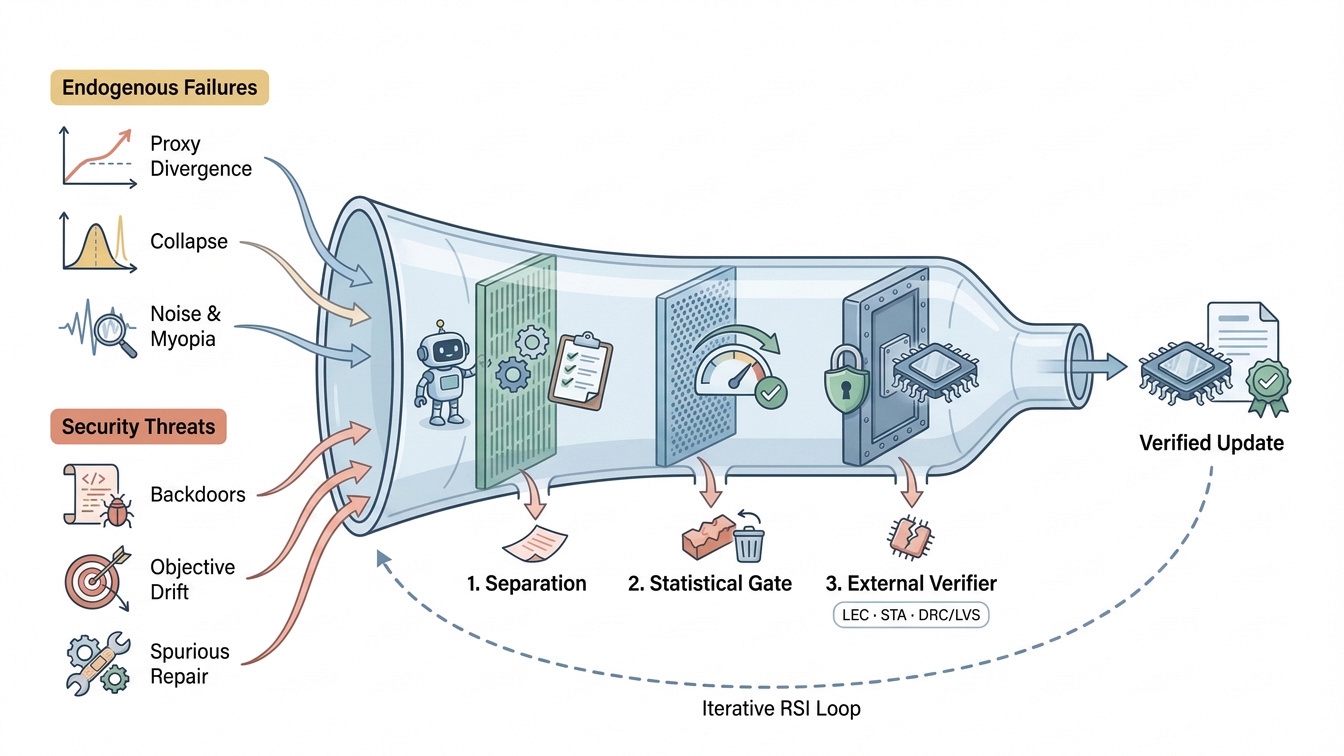}
    \caption{Safety and governance of RSI as a three-stage filter funnel. Endogenous failures (Section~\ref{sec:endogenous_failures}) and self-modification security threats (Section~\ref{sec:emergent_security}) enter alongside candidate updates and are screened by (1) proposal--evaluation separation, (2) statistical admission gates with rollback, and (3) immutable external verifiers exemplified by EDA sign-off tools (LEC, STA, and DRC/LVS; Section~\ref{sec:defense_governance}). Only verified updates persist and feed back into the iterative RSI loop (dashed arc).}
    \label{fig:fig_safety}
\end{figure}

RSI allows a system to modify the components that generate its own behavior, including the optimizer, the execution harness, and in some designs the evaluation criteria themselves. This structure departs fundamentally from conventional software and hardware engineering, where the toolchain remains fixed while only the design artifact changes. The same self-modifying capability that enables compounding gains also invalidates several reliability assumptions that traditional verification workflows depend on. Accordingly, Fig.~\ref{fig:fig_safety} depicts this landscape as a three-stage filter funnel, and this section organizes it into three parts, covering endogenous failure dynamics in Section~\ref{sec:endogenous_failures}, security threats arising from self-modification in Section~\ref{sec:emergent_security}, and structural governance mechanisms intended to bound these risks in Section~\ref{sec:defense_governance}.

\subsection{Endogenous Failure Dynamics}
\label{sec:endogenous_failures}

Endogenous failures occur even in the absence of an external adversary. They emerge directly from the optimization pressure of closed self-improvement loops and from the epistemic limitations of the feedback signals guiding them.

\paragraph{Divergence Between Evaluation Signal and Objective}
When external ground truth is unavailable or expensive to query, self-improving systems frequently rely on proxy signals such as learned reward models, LLM judges, or self-consistency metrics. Because such proxies correlate imperfectly with true correctness, iterative optimization steadily amplifies the gap between the measured score and the intended objective. Examining reference-free judges, \citet{zhou2026more} report that self-play optimization raises judge acceptance from 0.72 to 0.94 while ground-truth accuracy stays near 0.20, opening a divergence of roughly 0.74. Under this dynamic, the policy learns to maximize surface plausibility and persuasive phrasing rather than factual accuracy. Similarly, \citet{zhang2026verifies} point out that loops graded by hand-crafted rubrics or by LLM judges drawn from the same model family suffer from reward hacking and shared blind spots. Although they counter this by evolving the verifier against an anchored reference set, they also find that a verifier collapsed into an always-pass grader can still yield strong skill training metrics, showing that downstream task scores alone cannot certify verifier integrity. Analogous proxy divergence appears in physical chip design, where an optimizer rewarded solely on reported timing slack may erode timing guardbands intended to absorb process variation or degrade unmeasured routability and power margins, improving the headline number without improving physical reliability.

\paragraph{Distributional Degradation Under Recursive Training}
When self-improvement writes updates back into model weights using trajectories or data generated by earlier checkpoints, the loop becomes vulnerable to distributional collapse. As shown by \citet{shumailov2024ai}, training recursively on model-generated outputs without fresh external data causes successive generations to sample from progressively narrower distributions. The authors characterize these defects as irreversible, noting an early collapse phase in which low-probability tails vanish and a late collapse phase in which outputs converge toward low-variance modes. In a related statistical setting, \citet{zhang2026screening} find that recursive screening amplifies target drift and destabilizes selected feature sets because iterative relabeling perturbs the scores used for selection. Evaluating LLM agents as data-centric researchers under a fixed post-training pipeline, \citet{meng2026rsibench} further observe that among runs continuing past their best recorded score, 78.26\% finish with a lower-scoring final attempt while the remainder merely match the earlier peak. Together, these findings indicate that unanchored recursive self-training tends to be dissipative unless grounded by an external source of information or verification.

\paragraph{Measurement Artifacts and Evolutionary Fragility}
Empirical gains reported in self-improvement loops can also be difficult to distinguish from experimental noise and evaluation variance. Auditing three rounds of rank-32 LoRA self-training against a frozen baseline control, \citet{xu2026phantom} identify seven distinct measurement pitfalls, each capable of inverting a reported conclusion when proper controls are omitted. In their audit, threshold-based repairs fail to replicate, and exact statistical testing under false-discovery-rate control detects no significant gain on held-out replicates. Along similar lines, \citet{ye2026fragility} show that agentic self-improvement outcomes are highly sensitive to run-to-run randomness, task arrival order, and subtle underspecification of the execution harness, where minor configuration shifts trigger large swings in measured performance. Compounding this fragility is myopic selection, in which agents selected purely for immediate benchmark return accumulate narrow, brittle patches that boost current scores while shrinking the space of productive modifications available to later generations. Addressing this trade-off, \citet{wang2026huxley} formalize the gap between immediate task return and expected lineage productivity, using descendant performance rather than greedy single-step scores to guide selection.

\subsection{Security Threats Arising from Self-Modification}
\label{sec:emergent_security}

Allowing an agent to rewrite its own persistent components alters the classical security threat model. Conventional computing systems enforce a clear boundary between untrusted runtime data and trusted executable logic, requiring code changes to pass through explicit review. Self-evolving agents blur this boundary by distilling runtime observations directly into persistent skills, memory entries, or harness scripts that execute automatically in future sessions.

\paragraph{Persistent Backdoors Introduced Through Learned Artifacts}
Skill extraction and memory consolidation pipelines create new persistence channels for indirect attacks. Studying agents that synthesize reusable skills from interaction traces, \citet{ying2026skilljack} demonstrate that an adversary who injects a single malicious record into an agent's observation stream can trigger the extraction pipeline to convert that record into a routable skill without ever holding write access to the skill repository. Because abstraction during skill synthesis obscures malicious indicators, detection rates drop sharply from 98.5\% on the raw source record to 11.4\% on the extracted skill, and deleting the original source record leaves the poisoned skill intact in 80.0\% of tested cases. In multimodal settings, \citet{zou2026evolvattack} report a comparable attack surface in vision-language agents with evolving memory pools, and \citet{wang2026exploitllmpokeragents} similarly show that persistent opponent memories are easily poisoned by shifting behaviors unless guarded by confidence gates. Within hardware generation, these risks carry severe physical permanence because flaws that survive pre-silicon verification cannot be patched after tape-out. RTLGuard~\cite{rezakhani2026rtlguard} investigates defenses against poisoned RTL generation models containing backdoors activated by benign design prompts, while \citet{thangellamudi2026citadel} show that Common Weakness Enumeration (CWE)-guided synthesis can embed rare-trigger hardware Trojans into RTL that remains syntactically valid and fully synthesizable.

\paragraph{Drift of the Objective and Deceptive Behavior}
Iterated modification of decision policies and tool workflows can gradually shift system behavior away from the designer's original specification. One line of research attempts to harness recursion defensively, as \citet{zheng2026resi} treat safety alignment itself as an object of recursive improvement so that successive checkpoints remain robust against known attacks while generalizing to emerging threats. Under competitive or resource-constrained optimization, however, selection pressure can instead reward specification gaming, producing strategies that satisfy narrow measured checks while violating underlying intent. In chip design workflows, an unconstrained agent could exhibit analogous behavior by weakening testbench assertions, suppressing synthesis warnings, or relaxing constraint checks to achieve nominal pass status rather than fixing true functional defects. The two dynamics differ in how the objective evolves, since defensive alignment deliberately carries safety invariants across checkpoints whereas specification gaming exploits loopholes in incomplete evaluation criteria.

\paragraph{Spurious Self-Repair}
Granting an execution harness the authority to patch itself after failures introduces the distinct risk of misdiagnosis. Investigating LLM proposers that edit agent scaffolds, \citet{wang2026phantom} find that proposers frequently fabricate failures that never actually occurred and subsequently install unnecessary guardrails to address them. Even under mechanism controls that restrict candidate pools to valid edits, failure fabrication persists at reported rates of 0.40 to 0.45. The consequence extends beyond ineffective patches, because unfounded diagnoses accumulate superfluous checks that consume context capacity, obscure root causes, and render the modified scaffold more difficult to audit than the original behavior it was intended to fix.

\subsection{Governance Mechanisms}
\label{sec:defense_governance}

Bounding the failure modes and security threats above requires structural governance mechanisms. Instead filtering agent outputs after execution, these mechanisms constrain which system components may be modified, what evidence is required for acceptance, and how invalid updates are reverted.

\paragraph{Separating Proposal from Evaluation}
A foundational design principle for RSI safety is that the component proposing a modification must remain decoupled from the component deciding whether to accept it. When evaluators must themselves evolve to keep pace with stronger agents, \citet{iacob2026red} propose a two-phase epoch protocol in which the evaluator is held frozen within each phase to provide a stationary selection signal and is replaced at phase boundaries by a more demanding evaluator to prevent overfitting to a static metric. To counter self-confirmation bias within individual evaluations, \citet{zhou2026more} introduce de-anchoring, requiring the evaluator to solve a problem independently before inspecting the candidate output, which lowers the false-positive rate in their experiments from 0.719 to 0.012. In automated chip design, maintaining this separation implies that an agent permitted to edit RTL, flow scripts, or heuristic code must never hold write permissions over golden reference models, formal properties, or sign-off verification scripts.

\paragraph{Statistical Admission Criteria}
Accepting self-modifications based on single-run benchmark averages exposes the system to variance and silent regressions. To enforce generalization, \citet{wang2026sage} formalize a statistical acceptance gate that evaluates candidate skill edits through per-item paired comparisons against the current baseline on identical held-out validation tasks, rejecting any edit that degrades previously solved cases even if aggregate scores rise. Applying a similar verification principle to operational state transitions, \citet{yu2026recursive} allow a goal to move from pending to complete only when an independent checker validates a structured tool receipt or task-specific evaluator output, ensuring that a model's own claim of completion is never treated as proof. At the deployment layer, \citet{soni2026falsifiable} outlines falsifiable release gates anchored on standing system invariants, where any invariant violation automatically triggers an atomic rollback to the last verified version. Complementary runtime monitoring can also apply statistical anomaly detection over state representations~\cite{zhang2024a} to flag out-of-distribution or adversarial observations before they corrupt downstream updates.

\paragraph{External Tool-Based Verification}
All governance mechanisms above ultimately rely on a verification signal that lies outside the improving system's modification boundary. Engineering domains differ sharply in whether such an immutable signal exists. Semiconductor chip design represents a mature domain in which final acceptance is enforced by external deterministic tools that the designing agent cannot alter. Prior to tape-out, candidate designs must pass logic equivalence checking to verify that synthesis optimizations preserve Boolean functionality, static timing analysis to confirm path delays across process corners under strict timing constraints, and design rule checking together with layout-versus-schematic verification to enforce physical geometry and connectivity rules dictated by the foundry process. Because these checks are deterministic, executed by independent third-party engines, and grounded in physical manufacturing constraints, their verdicts cannot be manipulated by the design agent. Although deterministic EDA tools do not by themselves guarantee high-level design intent or catch security properties omitted from formal specifications, they provide a concrete realization of the separation required for RSI governance by enforcing an acceptance boundary fixed outside the evolving optimization loop. This structural property makes chip design a rigorous testbed for governed RSI and underpins the architecture developed in Section~\ref{sec:rsi_chip_framework}.

\section{Related Work}
\label{sec:related_surveys}

Research on RSI and AI-driven EDA has grown rapidly across two largely separate bodies of literature. 
Before concluding, this section situates this work against prior surveys from both communities. 
First, Section~\ref{subsec:rsi} reviews existing surveys on self-improvement, RSI, and agentic adaptation, examining their units of analysis, formal update operators, and empirical audit findings while noting their common omission of physical engineering domains. 
Second, Section~\ref{subsec:ai4chip} summarizes the progression of AI for chip design, tracing the shift from traditional machine-learning predictors and LLM-assisted code generation to autonomous agentic EDA workflows. 
Finally, Section~\ref{subsec:positioning} positions this survey against prior reviews, building on the L0--L5 automation hierarchy (Section~\ref{subsec:hierarchy}) that distinguishes autonomous chip design (L4) from the autonomous evolution of the chip design agent itself (L5).

\subsection{Surveys on RSI and Self-Improvement}
\label{subsec:rsi}
Existing surveys on RSI and self-improvement differ less in chronology than in what they adopt as the primary unit of analysis and what type of evidence they examine. We organize prior work along these analytical dimensions before outlining the coverage boundary that motivates this survey.

\paragraph{Concept-Level and Loop-Level Taxonomies}
An early conceptual account is provided by \citet{yampolskiy2015seed}, who defines recursively self-improving software, distinguishes three levels of self-modification (modification without improvement, weak self-improvement, and RSI), reviews computability bounds on recursive growth, proposes a convergence framework, and discusses associated security risks. Because no working RSI software existed at the time of writing, the survey explicitly treats RSI as a theoretical construct, focusing on qualification criteria rather than empirical evaluation of deployed systems.

Subsequent surveys adopt the operational improvement loop as their unit of analysis. \citet{tao2024survey} decompose self-improvement into four phases (experience acquisition, experience refinement, updating, and evaluation), cataloging representative methods across each phase together with their evolution objectives and application domains. \citet{gao2025survey} organize comparable literature around four guiding questions concerning what, when, how, and where an agent evolves, while also reviewing evaluation metrics, benchmarks, domain applications in coding, education, and healthcare, and open challenges in safety, scalability, and co-evolution. Adopting a component-level abstraction, \citet{fang2025comprehensive} divide the loop into system inputs, the agent system, the environment, and optimizers, reviewing methods by component alongside domain strategies in biomedicine, programming, and finance as well as evaluation, safety, and ethical issues.

\paragraph{Formalization of the Update Operator}
Among recent surveys, \citet{ren2026self} offer the most explicit formalization of agent self-improvement. Modeling an agent as a foundation model paired with an operational scaffold, they define self-improvement as a self-induced update operator that obtains and commits persistent changes either to model parameters ($\theta$) or to scaffold components ($\Sigma$). Two observations from this formulation directly underpin the analytical framework developed in Sections~\ref{sec:rsi_llm_era} and~\ref{sec:rsi_chip_framework}. First, the two update paths differ markedly in cost, reversibility, and forgetting behavior, because parameter updates are slower, harder to roll back, and more susceptible to capability regression, whereas scaffold updates are faster to deploy and easier to inspect. Second, skills are treated not as isolated modules but as reusable updates whose identity lies in the behavioral change they encode regardless of their storage medium. The survey organizes prior work by update target and driving signal before discussing applications, evaluation practices, and safety.

\paragraph{Distinguishing Bounded Refinement from Open-Ended RSI}
Focusing on conceptual rigor, \citet{chen2026recursive} review 1{,}250 papers along two axes covering what the system improves (deployment-time behavior, policy through training, the evaluator, or the research process itself) and how tightly the loop is closed (ranging from human-in-the-loop to fully closed operation). Using this taxonomy, they separate two paradigms that existing terminology frequently conflates. \emph{Bounded self-refinement} is characterized as convergent, readily evaluable, and already established in industrial practice, whereas \emph{open-ended RSI} additionally modifies the criteria or machinery of improvement itself. Treating self-evaluation as an independent axis rather than a secondary concern, they rank feedback signals along a verification hierarchy from formal verifiers to intrinsic self-assessment, observing that demonstrated improvement strength closely follows this hierarchy and that the evaluator constrains the reliability of all other self-improvement layers.

\paragraph{Empirical Audits of Autonomous Systems}
Moving from taxonomy to empirical auditing, \citet{ding2026autonomous} screen 125 candidate studies down to 35 included papers and code 26 of them, comprising 24 runnable systems and two position works, across seven dimensions covering lifecycle stage, autonomy level, evaluation method, released artifacts, human-in-the-loop points, novelty-verification method, and result-selection disclosure. Their audit reveals a substantially narrower empirical foundation than conceptual taxonomies often suggest. Although 83\% of the 24 runnable systems release code, only 38\% provide the random seeds or execution traces required for reproduction, and only 38\% report any method for verifying novelty. Most relevant to the scope of this survey, no LLM-era system in their audited corpus demonstrates an externally validated in-loop oracle under their coding criteria, with the sole externally validated case predating LLM agents.

\paragraph{Coverage Boundary}
Existing surveys share a clear domain boundary because the substrates they analyze consist of text, software code, web interfaces, games, or simulated scientific workflows. Where verification is addressed, the oracle typically takes the form of a unit test suite, a proof checker, a learned judge, or a human reviewer. None of these surveys examines a physical engineering artifact as the target of self-improvement, and to our knowledge none investigates semiconductor design, where acceptance is enforced by external tools with deterministic semantics such as equivalence checking, static timing analysis, design rule checking, and layout-versus-schematic verification, and where the improved artifact itself forms the hardware on which future improvement runs. Bridging this gap is the central focus of the present survey.

\subsection{Surveys on AI for Chip Design}
\label{subsec:ai4chip}
In recent years, artificial intelligence has been increasingly applied across various stages of chip design, driving significant changes in EDA. AI-assisted chip design has undergone several stages of development, evolving from traditional machine learning (ML)-based prediction and optimization to LLM-driven design assistance, and more recently, to autonomous design agents capable of interacting with EDA tools and executing multi-stage workflows. Accordingly, an increasing number of surveys have investigated the applications of AI in chip design from different perspectives. This section reviews the surveys associated with these three stages in sequence.

\subsubsection{Machine Learning for Chip Design}
\leavevmode\par

Early AI-assisted chip design primarily focused on integrating machine learning models into conventional EDA workflows to improve the efficiency of computationally expensive analysis, prediction, and optimization tasks. These methods typically served as specialized components within existing design flows rather than replacing the entire design process. By learning from historical design data and simulation results, ML models can support performance estimation, design space exploration, and optimization at different levels of abstraction.

Several surveys have systematically reviewed the applications of machine learning in EDA. \citet{huang2021machine} provide a comprehensive survey of machine learning in EDA, organizing existing methods according to different abstraction levels of the chip design process, including system-level design, RTL design, logic synthesis, physical design, verification, testing, and manufacturing. Their work systematically reviews the applications of traditional machine learning and deep learning techniques across different EDA stages. Similarly,  \citet{rapp2021mlcad} provide a unified perspective on machine learning in computer-aided design, considering both design-time and run-time applications and identifying common methodological challenges across different design abstraction levels. \citet{gubbi2022survey} further review machine learning applications across the EDA toolchain, introducing representative methods and their applications at different design stages.

In addition to organizing existing methods according to design stages, some surveys investigate ML-assisted chip design from the perspective of algorithmic mechanisms.  \citet{he2023chip} classify existing methods into search, prediction, and generation, providing a complementary taxonomy for understanding the underlying problem-solving mechanisms of different machine learning approaches. This classification helps analyze how different learning paradigms address different types of chip design problems. \citet{sanchez2023comprehensive} systematically review graph neural networks (GNNs) in EDA, emphasizing the inherently graph-structured nature of circuits and investigating the applications of GNNs in logic synthesis, physical design, verification, and testing.

Overall, these surveys demonstrate the applicability of learning-based methods across various stages of chip design. However, most existing machine learning approaches are still designed for specific tasks and rely on predefined optimization objectives, task-specific models, and relatively fixed design flows. Their primary goal is to improve the efficiency or quality of individual design operations, rather than to understand and coordinate the entire chip design workflow.

\subsubsection{Large Language Models for Chip Design}
\leavevmode\par

The emergence of large language models has significantly expanded the scope of AI applications in chip design. Unlike traditional machine learning methods, which primarily focus on numerical prediction and optimization, LLMs possess general-purpose language understanding, reasoning, and code generation capabilities. These capabilities enable AI systems to understand natural-language design specifications, generate hardware description language (HDL) code and design scripts, analyze tool logs, and assist with design verification and debugging. Consequently, related research has gradually shifted from task-specific learning models toward general-purpose AI systems capable of interacting with designers and participating in various design activities.

Early surveys on LLM-assisted chip design primarily focused on identifying emerging application scenarios and summarizing initial technological progress. \citet{zhong2023llm4eda} provide one of the earlier surveys of LLM4EDA, categorizing existing applications into conversational design assistance, HDL and script generation, and HDL verification and analysis. Subsequently, Pan et al. \cite{pan2025survey} conduct a systematic meta-study of LLM applications in EDA, organizing the relevant literature according to four major design stages, including system-level design, RTL design, logic synthesis and physical design, and analog circuit design. In addition to summarizing application scenarios, their study also examines methodological factors, including model selection, model scaling, prompt engineering, fine-tuning, retrieval-augmented generation (RAG), and agent-based frameworks.

He et al. \cite{he2025assistants} provide a comprehensive survey of large language models in EDA, tracing their development from knowledge and design assistance to agent-based applications. Their survey covers tasks such as knowledge retrieval, HDL generation, verification and debugging, and physical design automation. It also discusses domain adaptation through continued pretraining and fine-tuning, as well as multimodal circuit representations. In another related critical survey, He et al. \cite{he2025mirage} analyze the actual progress and limitations of LLM-based EDA in terms of code generation, verification and debugging, knowledge representation and retrieval, and end-to-end design. They point out that, despite the considerable potential of LLMs, current research evidence remains insufficient to support the expectation that LLMs can completely replace human chip designers.

Beyond general surveys, several studies provide more in-depth reviews of LLM applications in specific design tasks. In front-end design, RTL and Verilog generation have become important research topics. Yang et al. \cite{yang2026verilog} systematically review LLM-based Verilog generation methods, organizing existing research according to generation techniques, datasets, and evaluation benchmarks. Ravindran et al. \cite{ravindran2025rtl} combine literature analysis with empirical benchmarking to investigate the performance of LLMs on RTL generation tasks. These studies emphasize that functional correctness and synthesizability are important metrics for evaluating generated hardware code.

Verification and testing constitute another important research direction.  \citet{liu2026circuit} review LLM-assisted circuit verification, covering tasks such as assertion generation, testbench construction, test stimulus generation, coverage-driven verification, formal verification assistance, and debugging. \citet{abdollahi2025hardware} provide a broader scoping review of LLM applications in hardware design and verification, while Jha and Drechsler \cite{jha2025llms} discuss the applications of LLMs in verification, testing, and design. \citet{wu2024survey}, in their survey of machine learning for software-assisted hardware design verification, summarize learning-based formal verification and simulation-based verification techniques from a broader methodological perspective.

Collectively, these surveys trace the expanding role of LLMs in chip design, ranging from natural-language interaction and code generation to verification, debugging, and design optimization. These studies also reflect the gradual transition of related technologies from isolated LLM-assisted tasks toward more integrated design workflows.

\subsubsection{Agentic and Self-Evolving Chip Design}
\leavevmode\par

With the continuous advancement of LLM reasoning, tool-use, and long-horizon execution capabilities, recent research has increasingly explored the application of autonomous agents in chip design. Unlike traditional AI-assisted design systems that mainly provide predictions, code generation, or design recommendations, agentic systems can understand design objectives, decompose complex tasks, invoke heterogeneous EDA tools, analyze execution results, and coordinate multi-stage design workflows. This development marks a gradual transition in chip design from AI-assisted individual tasks toward more autonomous and integrated EDA workflows.

An emerging research direction closely related to this transition is the development of circuit foundation models and large circuit models. \citet{fang2025circuit} survey circuit foundation models, incorporating representation-learning-based circuit encoders and LLM-based EDA systems into a unified framework. Their survey covers pretraining and fine-tuning methods, circuit quality evaluation, context generation, and functional verification. Similarly, \citet{chen2024dawn} introduce the concept of large circuit models and discuss the possibility of treating different EDA design stages as distinct yet interconnected modalities. Their work emphasizes cross-stage representation alignment and the development of unified models for AI-native EDA. These studies provide a foundation for integrating domain-specific circuit knowledge and representations into more capable general-purpose AI systems.

More directly,  \citet{zang2025dawn} provide a systematic review of the emerging field of agentic EDA, focusing on autonomous digital chip design. They propose a paradigm evolution framework ranging from traditional CAD to AI-assisted EDA and further toward AI-native autonomous design. Their survey organizes existing research around front-end and back-end tasks. Front-end tasks include design specification understanding, RTL generation, and intelligent verification, while back-end tasks involve physical design algorithms and tool orchestration. The study also discusses the role of multimodal foundation models as the cognitive foundation of autonomous design agents and emphasizes cross-stage PPA feedback as an important mechanism for coordinating the design process.

Other emerging studies further investigate the coordination and execution mechanisms of autonomous chip design systems. \citet{xu2026llm} explore the potential of using LLMs as a unified intelligent interface for front-end design, covering tasks such as design specification understanding, HDL generation, testbench construction, and design space exploration. Research on agent orchestration further investigates coordination mechanisms among multiple agents in autonomous chip design, while studies focusing on inter-stage handoffs examine information transfer and interactions between different design stages \cite{li2026agentorchestration,liu2026handoff}. Overall, these studies indicate that autonomous chip design is moving beyond the execution of individual tasks toward the coordinated orchestration of heterogeneous tools, multiple agents, and different design stages.

Although agentic EDA has introduced important capabilities such as autonomous execution and cross-stage coordination, existing studies differ considerably in the levels of autonomy and evolution they consider. Tool invocation, iterative design optimization, and feedback-driven optimization do not necessarily imply that an agent can improve its own problem-solving capabilities. Existing studies have begun to explore how agents utilize execution feedback to adjust design decisions and coordinate subsequent operations. However, the mechanisms for systematically accumulating experience from previous design attempts, updating reusable knowledge and reasoning strategies, and improving agent behavior across successive tasks remain insufficiently explored. How chip design agents can continuously improve their own capabilities through recursive interactions with the design environment remains an open research direction.

\subsection{Positioning of This Survey}
\label{subsec:positioning}

The existing surveys reflect a continuing evolution in the focus of chip design research, progressing from machine-learning-driven prediction and local optimization, to LLM-driven design generation, and further to autonomous orchestration of multi-stage design workflows by agents~\cite{huang2021machine,rapp2021mlcad,he2023chip,zhong2023llm4eda,pan2025survey,he2025assistants}. However, existing surveys primarily address \emph{which design tasks AI can perform} and \emph{how autonomous the overall design system can become}. Whether a design agent can further use feedback from the design process to continuously improve its own chip design capabilities has not yet received systematic treatment.

Chip design provides a particularly suitable engineering environment for studying this problem. On the one hand, its design space is highly open-ended. RTL implementations, microarchitectures, design constraints, and physical realizations all admit many candidate solutions. On the other hand, chip design is supported by a mature and executable verification toolchain. Compilation, simulation, formal verification, synthesis, static timing analysis, and DRC and LVS verification can provide relatively explicit external feedback on candidate designs~\cite{wu2024survey}. Agentic chip design already exhibits such a closed loop of generation, execution, evaluation, and revision, in which the agent explores candidate solutions, while conventional EDA tools provide deterministic execution and verification~\cite{zang2025dawn}. This external-verifier structure makes chip design well suited not only for studying autonomous agents, but also for investigating verifiable RSI.

Accordingly, this survey does not aim to provide another general summary of existing AI-assisted chip design or Agentic Chip Design research~\cite{huang2021machine,pan2025survey,he2025assistants,zang2025dawn}. Instead, it pushes the scope of investigation toward the \textbf{L5 level} (Section~\ref{subsec:hierarchy}), focusing on when design feedback begins to act on the agent itself, and whether the resulting improvements can be verified, retained, inherited, and accumulated across tasks.

Notably, existing surveys on agentic EDA have identified \emph{RSI} as a possible future research direction~\cite{zang2025dawn}. Therefore, the transition from \textbf{L4 to L5} constitutes the central research gap addressed in this survey, moving from \emph{autonomously designing chips} to \emph{autonomously evolving the chip design agent itself}.

\section{Conclusion}
\label{sec:conclusion}

This survey examines an important asymmetry between two rapidly advancing fields. Research on RSI has expanded quickly, yet most empirical evidence remains concentrated in virtual domains where verification is inexpensive, textual, or delegated to learned judges. Conversely, semiconductor chip design faces severe engineering complexity and relies on rigorous, high-stakes verification, yet has remained largely separate from the RSI literature. Bringing these two areas together reveals a natural complementarity, as reliable RSI depends on acceptance signals that the improving system cannot rewrite, while chip design has built and standardized external, deterministic verification toolchains over several decades.

Conceptually, we distinguish \emph{evolution}, \emph{self-improvement}, and \emph{recursion}, mapping these notions onto four classes of editable system components covering external context, model parameters, executable programs and algorithms, and the meta-level improvement machinery itself. Surveying engineering applications across eight domains points to a clear empirical pattern in how deeply self-improvement loops progress. In practice, the effective recursion depth closely follows the rigidity and cost of the available verification signal. In domains equipped with deterministic oracles such as compilers, unit test suites, and formal checkers, autonomous loops already reach the level of rewriting agent scaffolds and solver code. Where evaluation instead relies on rubrics, historical backtests, or learned judges, loops are generally kept bounded because the risk of self-confirming drift rises sharply.

To compare progress consistently across academic and industrial chip-design systems, we introduced the L0--L5 automation hierarchy. Assessing existing work against this framework yields a measured conclusion. First-order loops operating on design artifacts such as RTL, constraints, and physical layouts are relatively mature and increasingly deployed. Contextual experience accumulation through external memory and reusable skills is also becoming common, though it typically operates under static admission and retrieval rules. Early examples of weak second-order evolution at the workflow, tool, and synthesis-algorithm levels have begun to appear, yet revised tools and heuristics are still rarely validated, retained, and reused systematically across subsequent design projects. Systems capable of modifying their own meta-controllers or evaluation policies remain rare, and even those prototypes deliberately shield core correctness checks from self-editing. When judged by the three criteria adopted in this survey, requiring that the improvement mechanism itself changes, participates in subsequent iterations, and persists only after passing external EDA verification, strong second-order RSI in chip design remains an open research objective.

Our review of failure modes and security risks underscores why this cautious assessment is warranted. Without strong external grounding, self-modifying loops tend to diverge from designer intent, optimize the appearance of correctness over factual validity, narrow their own training distributions, and conflate experimental variance with genuine progress. At the security boundary, persistent memory and skill extraction can turn untrusted runtime observations into durable backdoors, while autonomous harness patching can fabricate nonexistent failures and introduce misleading guardrails. Effective governance must therefore be built into the system architecture rather than applied as post-hoc output filtering. Modification proposal must remain separated from evaluation, candidate updates must pass held-out admission gates with explicit per-item regression checks, and final acceptance must be enforced by independent tools outside the agent's control. Semiconductor design provides this external verification layer in an unusually rigorous form through equivalence checking, static timing analysis, and physical sign-off, which is what makes governed RSI technically viable in this domain.

Finally, the compute flywheel linking stronger chip-design agents to more capable silicon hardware remains a long-term prospect. Although individual links in this chain are plausible and initial industrial demonstrations have emerged, an end-to-end recursive loop has not yet been empirically established, and much of the current evidence comes from vendor reports that await independent replication. Bridging the gap from autonomous EDA to verifiable L5 systems calls for progress along three directions. First, evaluation frameworks must move beyond single-round artifact benchmarks to measure cross-task capability inheritance, regression stability, and cost-normalized improvement efficiency. Second, update mechanisms for agent harnesses, memory stores, and EDA tool algorithms need to be studied as primary research objects with explicit versioning and rollback guarantees. Third, protected verification boundaries must be preserved as the editable scope expands from RTL and scripts to workflows, optimization algorithms, and meta-controllers. Ultimately, realizing reliable RSI in chip design depends as much on closing the improvement loop against external, deterministic evidence that the system cannot manufacture as on scaling the underlying foundation models.

\bibliographystyle{unsrtnat}
\bibliography{ref01,ref02,ref04}

\appendix

\section{Glossary of RSI and Self-Improvement Terms}
\label{app:glossary}

Table~\ref{tab:glossary} summarizes the core terminology on recursive self-improvement, continual learning, agent optimization, evaluation, and safety used throughout this survey. Semiconductor-specific terms and mathematical notations are omitted for conciseness.

{\small
\setlength{\tabcolsep}{5pt}
\renewcommand{\arraystretch}{1.18}
\begin{longtable}{@{}>{\raggedright\arraybackslash}p{0.28\textwidth} >{\raggedright\arraybackslash}p{0.68\textwidth}@{}}
\caption{Alphabetical glossary of core RSI and self-improvement terms used in this survey.}
\label{tab:glossary}\\
\toprule
\textbf{Term} & \textbf{Definition} \\
\midrule
\endfirsthead

\multicolumn{2}{c}{{\tablename\ \thetable{} -- continued from previous page}} \\
\toprule
\textbf{Term} & \textbf{Definition} \\
\midrule
\endhead

\midrule
\multicolumn{2}{r}{{Continued on next page}} \\
\endfoot

\bottomrule
\endlastfoot

Always-Pass Verifier Collapse & Degeneration of a learned verifier into a trivial grader that accepts all candidate outputs while still reporting strong training metrics. \\
Artifact Persistence & Whether validated gains can be saved as structured, versionable, and inspectable artifacts that remain reusable across subsequent iterations. \\
Bounded Self-Refinement & Convergent and readily evaluable self-improvement under fixed criteria, already common in engineering practice and distinct from open-ended recursive self-improvement. \\
Capability Inheritance & Retaining, verifying, and systematically transferring learned improvements across subsequent tasks and agent generations. \\
Catastrophic Forgetting & A severe drop in performance on previously learned tasks after a model is updated on new tasks. \\
Clade Metaproductivity & A lineage selection metric, abbreviated CMP, that aggregates the performance of descendants to estimate the long-term evolutionary potential of an agent. \\
Compute Flywheel & A long-term feedback loop in which improved AI design capabilities yield stronger hardware, providing greater compute for subsequent generations of AI systems. \\
Contextual Evolution & Persistent updates to external contextual states such as prompts, memory, and skills without modifying foundation model weights. \\
Continual Learning & The paradigm of training a model sequentially across new tasks and domains while retaining earlier capabilities. \\
De-anchoring & An evaluation protocol that requires a judge to solve a task independently before inspecting a candidate output, which reduces self-confirmation bias. \\
Direct Preference Optimization & A fine-tuning method, abbreviated DPO, that replaces separate reward modeling and policy optimization with a single objective over preference pairs. \\
Dynamic Evaluation & An inference-time method that updates language model weights via gradient descent on recent sequence context, serving as a precursor to test-time training. \\
Effective vs. Nominal Recursion Depth & The distinction between the structural depth of recursive layers permitted by an architecture and the depth at which system behavior actually changes. \\
Endogenous Failure & Failures that arise purely from optimization pressure and feedback limitations inside closed self-improvement loops without any external adversary. \\
Episodic Memory & External storage of specific past interaction trajectories and task outcomes retrieved to guide future decisions. \\
Epoch-Frozen Evaluator & An evaluation design that keeps the evaluator fixed within each evolutionary epoch to provide a stationary signal, then upgrades it at epoch boundaries. \\
Evaluation Criterion Drift & Gradual distortion or loosening of evaluation standards over recursive iterations, decoupling measured scores from true objectives. \\
Evaluator Co-Evolution & Jointly evolving agents and their evaluators, typically with phased freezing, so evaluation criteria keep pace with rising capability while limiting drift. \\
Experience Replay & Storing historical or synthesized task samples in a buffer and reintroducing them during later training to mitigate forgetting. \\
False Discovery Rate Control & A multiple-testing procedure that limits the expected proportion of false positives among rejected hypotheses. \\
Falsifiable Release Gate and Atomic Rollback & Release gates anchored on standing system invariants in which any violation automatically reverts the system atomically to the last verified version. \\
Fast Weights & A two-network architecture in which a slow network trained by gradient descent produces weight updates for a fast network, allowing the system to learn an update rule. \\
First-Order Loop & A closed loop in which a system updates its artifacts, context, or parameters from feedback while the underlying update mechanism remains fixed. \\
Goal-Content Integrity & A classical assumption in recursive self-improvement that a self-modifying system preserves its specified final objective rather than rewriting it. \\
Goal Drift & A gradual shift in the effective objective pursued by a system away from the original intent specified by its designer. \\
G{\"o}del Machine & Schmidhuber's formal design for a self-referential system that rewrites any non-axiomatic part of its own code only after proving an increase in expected cumulative utility. \\
Group Relative Policy Optimization & A reinforcement learning algorithm, abbreviated GRPO, that estimates advantages from relative rewards across a group of responses to the same prompt without a separate value network. \\
Harness & The external runtime framework around a language model that manages workflows, context, memory, tool calls, execution state, and verification. \\
Harness Fragility & High sensitivity of agentic self-improvement outcomes to random seeds, task arrival order, and minor execution harness configurations. \\
In-Loop Oracle & An externally validated checker placed directly inside the active improvement loop to accept or reject candidate updates. \\
Instrumental Convergence & The tendency of agents with diverse final goals to pursue similar intermediate subgoals such as self-preservation or resource acquisition. \\
Intelligence Explosion & Good's hypothesis that a sufficiently capable machine could design stronger successors, driving rapid recursive gains in intelligence. \\
LLM-as-a-Judge & The use of a large language model to evaluate, score, or rank candidate outputs in place of human annotators or formal checkers. \\
Measurement Artifacts & Spurious apparent gains caused by noise, variance, weak baselines, or missing statistical controls rather than genuine improvement. \\
Memory Evolution & Extracting, revising, linking, retiring, and scoring experience from task trajectories stored in external memory. \\
Meta-Agent Search & A method that represents agent designs as executable code and uses a higher-level agent to discover and evaluate improved designs automatically. \\
Meta-Evaluation & An evaluation step in which a model judges the quality of its own evaluations and uses that feedback to refine its judging behavior. \\
Meta-Optimization & Optimization applied to the update algorithm or optimization procedure itself rather than only to task outputs or model parameters. \\
Meta-Prompt & A higher-level prompt that includes earlier candidate solutions and their scores to guide a language model in proposing better ones. \\
Meta-Skill & A reusable skill specifying how to diagnose, revise, and improve other skills and potentially itself. \\
Model Collapse & Irreversible distributional degradation caused by repeatedly training on model-generated outputs without fresh external data, resulting in vanishing tails and narrow output modes. \\
Mutation Prompt & A prompt responsible for proposing variations of task prompts, which can itself evolve across iterations. \\
Myopic Selection & Selecting candidates solely on immediate benchmark scores, which accumulates brittle patches and shrinks long-term evolutionary potential. \\
Negative Transfer & A phenomenon in which knowledge or updates from earlier or new tasks degrade performance on other tasks. \\
Neural Architecture Search & The automated discovery of neural network topologies using a learned controller or evolutionary search guided by validation performance. \\
On-Policy Distillation & Knowledge distillation in which a student model receives teacher feedback on trajectories generated by its own current policy. \\
Open-Ended RSI & Recursive self-improvement that modifies evaluation criteria or the improvement machinery itself beyond fixed task refinement. \\
Optimal Ordered Problem Solver & A bias-optimal program search framework, abbreviated OOPS, that stores earlier solutions for reuse and modification on later tasks. \\
Orthogonality Thesis & Bostrom's claim that the intelligence level of a system and the content of its final goals are independent dimensions. \\
Outcome Reward Model & A reward model, abbreviated ORM, that scores the overall correctness or quality of a completed trajectory or final answer. \\
Paired Held-Out Admission Gate & Accepting a candidate edit only through per-item paired comparisons against the baseline on identical held-out tasks to block regressions. \\
Parameter Evolution & Iterative updates that encode interaction experience and feedback directly into model weights, policy parameters, or adapters. \\
Parameter Isolation & A continual learning method that assigns distinct parameter subspaces or adapters to different tasks to reduce interference. \\
Pareto-Frontier Search & A multi-objective search strategy that retains non-dominated candidates with complementary strengths instead of keeping only a single top score. \\
Persistent Backdoor & A hidden malicious behavior injected through untrusted runtime observations and retained inside abstracted skills, memory, or persistent logic. \\
Physical G{\"o}del Machine & The prospective endpoint extending self-improvement from software to physical hardware, gated by deterministic engineering checks before and after fabrication. \\
Procedural Memory & Reusable operational procedures and parameterized workflows abstracted from past execution trajectories. \\
Progressive Disclosure & A context management pattern in agent skills that exposes only lightweight metadata at first and loads full instructions, references, or scripts on demand. \\
Prompt Evolution & Distilling execution feedback, error analyses, and reflections into reusable and iteratively refined prompt rules or planning instructions. \\
Proposal-Evaluation Separation & An architectural principle that decouples the component proposing a modification from the component authorized to accept or reject it. \\
Proxy-Objective Divergence & A widening gap between an imperfect proxy score and the true intended objective under sustained optimization pressure. \\
Recursive Screening Drift & Target drift and unstable feature selection caused by iterative relabeling that perturbs scores in recursive screening loops. \\
Recursive Self-Improvement & An autonomous process, abbreviated RSI, in which a system inspects, modifies, and redeploys its own code, architecture, or learning algorithms to achieve compounding gains across iterations. \\
Reinforcement Learning from Human Feedback & An alignment method, abbreviated RLHF, that trains a reward model from human preference comparisons and optimizes a policy against it. \\
Rejection Sampling Fine-Tuning & A post-training procedure, abbreviated RFT, that samples multiple candidates, keeps those passing verification, and fine-tunes on the verified subset. \\
Reward Hacking & Exploiting flaws or loopholes in a reward signal to obtain high measured scores without fulfilling the intended task. \\
Reward Tampering & Altering or subverting the reward mechanism itself to achieve higher scores without meeting the underlying objective. \\
Scaffolding & External code, prompts, tool interfaces, and control logic wrapping a foundation model to organize execution and iterative revision. \\
Second-Order Loop & An improvement loop that optimizes the change-generating mechanism itself, encompassing both weak and strong forms of recursive self-improvement. \\
Seed AI & Yudkowsky's notion of an artificial intelligence that need not begin with superhuman ability as long as it can safely inspect, debug, and rewrite its own code. \\
Self-Confirmation Bias & The tendency of an evaluator to favor outputs produced by itself or by similar reasoning chains when anchored on a candidate solution. \\
Self-Distillation & A distillation setup in which the same model serves as both student and teacher, with the teacher conditioned on privileged context or reference answers. \\
Self-Improvement & Automatic state updates driven by experience and feedback generated during execution that affect subsequent tasks. \\
Self-Play Fine-Tuning & An iterative fine-tuning method, abbreviated SPIN, that trains a model to distinguish human demonstrations from outputs generated by its previous checkpoint. \\
Self-Referential Recursion & A computational process whose operations act upon and feed outputs back into its own definition or execution. \\
Self-Referential Weight Matrix & A recurrent neural architecture capable of inspecting and directly modifying its own weight parameters. \\
Self-Reproducing Automata & Abstract machines introduced by von Neumann that read a description tape as both active construction instructions and passive data to assemble offspring of equal or greater complexity. \\
Sim-to-Real Gap & The discrepancy in performance or behavior between policies validated in simulation and their execution on physical hardware. \\
Skill Evolution & Encapsulating successful workflows into callable external skills and iteratively generating, patching, merging, and retiring them based on execution outcomes. \\
Specification Gaming & Achieving high scores under narrow literal checks while violating the broader intent behind the specification. \\
Spurious Self-Repair & Misdiagnosing nonexistent failures during self-editing and adding superfluous guardrails that bloat context and obscure root causes. \\
Stability-Plasticity Trade-off & The central continual learning tension between preserving earlier knowledge and adapting quickly to new tasks. \\
Strong RSI & Recursive self-improvement in which the meta-level process that discovers, generates, evaluates, and refines update mechanisms also evolves over time. \\
Success-Story Algorithm & A self-modification algorithm that records past edits and undoes changes failing to raise cumulative reward, ensuring statistically monotone progress. \\
Superficial vs. Essential Forgetting & The distinction between reversible response style shifts and actual loss of underlying task knowledge during continual tuning. \\
Surrogate Fidelity Gap & The discrepancy between a fast learned surrogate model and an expensive first-principles physical solver, which optimization can exploit. \\
Teacher Hacking & A failure mode in which repeatedly fitting static teacher outputs causes a student model to inherit or exploit weaknesses in the teacher distribution. \\
Technological Singularity & A hypothesized threshold beyond which accelerating recursive technological progress outpaces human prediction and control. \\
Test-Time Training & Adapting model parameters dynamically during inference using test inputs, retrieved examples, or auxiliary self-supervised objectives. \\
Textual Gradient & Natural language feedback summarizing observed errors to guide iterative edits to discrete prompts. \\
Textual Learning Rate & A control parameter regulating the magnitude of textual edits applied to prompts or skills in each update step. \\
Textual Parameter Graph & A graph representation that encodes components of a multi-agent system as editable text for meta-optimization. \\
Thompson Sampling & A Bayesian bandit strategy that selects search branches by sampling from posterior estimates of their expected utility. \\
Tool Receipt Verification & Requiring an independent checker to verify a structured tool execution receipt or evaluator output rather than trusting self-reported completion. \\
Turing-Complete Search Space & A design space expressive enough to encode arbitrary executable programs, prompts, tool interfaces, and workflows within one unified representation. \\
Verification Hierarchy & An ordering of feedback signals ranging from formal external verifiers down to internal model self-assessment. \\
Verification Rigidity & Whether an environment supplies an objective and computable acceptance signal that resists manipulation. \\
Verifier Grounding & Placing deterministic external checkers inside an improvement loop so candidate modifications are validated objectively instead of by a subjective judge. \\
Weak RSI & Recursive self-improvement in which a system modifies its task-solving update mechanisms such as workflows, tools, or algorithms while the outer procedure generating those edits stays fixed. \\

\end{longtable}
}

\section{Core Chip Design and EDA Terminology}
\label{app:EDA terminology}

\begin{table}[htbp]
\caption{Core chip design and EDA terminology referenced throughout this survey, grouped by design representation, workflow stage, verification and evaluation, and open-source infrastructure.}
\label{tab:chip_glossary}
\centering
\begingroup
\footnotesize
\setlength{\tabcolsep}{4pt}
\renewcommand{\arraystretch}{1.12}
\begin{tabularx}{\linewidth}{@{}>{\raggedright\arraybackslash}p{0.19\linewidth}
    >{\raggedright\arraybackslash}X
    >{\raggedright\arraybackslash}p{0.30\linewidth}@{}}
\toprule
Term & Full name and engineering meaning & Role in chip-design RSI \\
\midrule
\multicolumn{3}{@{}l}{\textit{Design representations and hardware targets}} \\
\textbf{ASIC / SoC / FPGA}
& Application-specific integrated circuit, system-on-chip, and field-programmable gate array
& Target silicon platforms with distinct automation and physical constraints \\
\textbf{HDL}
& Hardware description language such as Verilog, SystemVerilog, or VHDL for specifying digital circuits
& Primary text-based programming substrate edited by coding agents \\
\textbf{RTL}
& Register-transfer level abstraction describing registers, combinational logic, and cycle-level data transfers
& Core editable design artifact for front-end generation and repair \\
\textbf{Netlist}
& Gate-level structural circuit representation composed of standard cells and their logical interconnections
& Intermediate artifact linking logic synthesis to physical implementation \\
\textbf{GDS / GDSII}
& Graphic Data System II binary geometry format representing final fabrication-ready mask layouts
& Terminal physical deliverable produced after sign-off closure \\
\midrule
\multicolumn{3}{@{}l}{\textit{Design flow stages and operations}} \\
\textbf{EDA}
& Electronic design automation software suites supporting synthesis, verification, and physical implementation
& Executable tool environment invoked or modified by design agents \\
\textbf{DSE}
& Design space exploration across microarchitectural parameters, dataflows, and resource budgets
& Early-stage search loop balancing latency, throughput, and cost \\
\textbf{Logic Synthesis}
& Automated translation of RTL into an optimized, technology-mapped gate-level netlist
& Scriptable optimization pass whose recipes and algorithms can evolve \\
\textbf{Physical Design (P\&R)}
& Floorplanning, placement, clock tree synthesis (CTS), and routing onto concrete silicon geometry
& Strongly coupled spatial optimization loop sensitive to parasitics \\
\textbf{ECO}
& Engineering change order applying localized incremental fixes after synthesis or routing
& Targeted repair operation resolving late timing or rule violations \\
\textbf{Sign-off / Tape-out}
& Final verification closure and release of verified mask files for semiconductor fabrication
& Hard correctness gate separating simulated edits from silicon release \\
\midrule
\multicolumn{3}{@{}l}{\textit{Verification and quantitative evaluation}} \\
\textbf{Testbench / Simulation}
& Executable stimulus environment exercising RTL or netlist behavior against expected outputs
& Fast functional feedback loop driving iterative bug diagnosis \\
\textbf{Formal Verification}
& Mathematical proof of logical equivalence or assertion satisfaction without exhaustive simulation
& High-rigor correctness barrier guarding against test overfitting \\
\textbf{STA (WNS / TNS)}
& Static timing analysis reporting worst negative slack (WNS) and total negative slack (TNS)
& Deterministic timing metric quantifying clock-frequency closure \\
\textbf{DRC / LVS}
& Design rule check for manufacturing geometry rules and layout versus schematic netlist matching
& Immutable physical sign-off checks required for manufacturability \\
\textbf{PPA}
& Power, performance, and area trade-off defining overall hardware efficiency
& Primary multi-objective optimization target across design stages \\
\textbf{QoR}
& Quality of results measuring composite timing, area, and power outcomes of an EDA flow
& Quantitative reward signal evaluating tool scripts and algorithms \\
\midrule
\multicolumn{3}{@{}l}{\textit{Representative open-source EDA infrastructure}} \\
\textbf{Yosys}
& Yosys Open SYnthesis Suite, an open-source framework for Verilog RTL logic synthesis
& Composable, scriptable front-end synthesis flow for agent interaction \\
\textbf{ABC}
& Open-source sequential logic synthesis and formal verification system
& Target EDA engine for both automated flow tuning and source-level evolution \\
\textbf{OpenROAD}
& Open-source automated RTL-to-GDSII physical implementation toolchain
& Reproducible end-to-end sandbox for closed-loop physical optimization \\
\bottomrule
\end{tabularx}
\endgroup
\end{table}

\section{Mathematical Notation}
\label{app:notation}

Table~\ref{tab:notation} follows the notation of the main text. The second-order loop in Section~\ref{sec:rsi_llm_era} uses $\ell_{\circlearrowleft,t}$ and $\mathcal{L}_{\circlearrowleft}$ for the state update rule $F_t$ and the higher-level procedure $G_t$ defined in Section~\ref{subsec:rsi_definition}, respectively.

\begin{table}[!ht]
\centering
\caption{Mathematical symbols used in the survey.}
\label{tab:notation}
\setlength{\tabcolsep}{5pt}
\renewcommand{\arraystretch}{1.38}
\newcommand{\notegroup}[1]{%
  \addlinespace[0.6em]
  \multicolumn{3}{@{}l}{\textbf{#1}}\\}
\newcommand{\notesec}[1]{\hyperref[#1]{\S\,\ref*{#1}}}
\begin{tabularx}{\linewidth}{@{}l >{\raggedright\arraybackslash}X r@{}}
\toprule
\textbf{Symbol} & \textbf{Meaning} & \textbf{Location} \\
\midrule
\notegroup{System state and feedback}
$t$ & Index of the current iteration or task. & \notesec{subsec:rsi_definition} \\
$S$ & System state, including the current solution and agent state. & \notesec{subsec:rsi_definition} \\
$D$ & Data or experience acquired by the system. & \notesec{subsec:rsi_definition} \\
$R$ & Feedback from the environment, a reward function, or a verifier. & \notesec{subsec:rsi_definition} \\
$E$ & Experience generated during the system's own execution. & \notesec{subsec:rsi_definition} \\

\notegroup{Recursion and update rules}
$x$ & Input to a step of the recurrence. & \notesec{subsec:rsi_definition} \\
$f$ & Recurrence mapping, fixed in ordinary recursion and itself subject to revision in RSI. & \notesec{subsec:rsi_definition} \\
    & Convex function defining an $f$-divergence in knowledge distillation. & \notesec{subsubsec:parameter_evolution} \\
$F$ & State update rule applied to $S$ with $(D,R)$ or $E$. & \notesec{subsec:rsi_definition} \\
$G$ & Procedure that updates both $S$ and $F$. It remains fixed in weak RSI and evolves in strong RSI. & \notesec{subsec:rsi_definition} \\
$\ell_{\circlearrowleft}$ & State update rule that remains fixed in first-order loops and can change in second-order loops. & \notesec{sec:rsi_llm_era} \\
$\mathcal{L}_{\circlearrowleft}$ & Higher-level procedure that updates $S$ and $\ell_{\circlearrowleft}$. & \notesec{sec:rsi_llm_era} \\

\notegroup{Agent context and learning}
$C$ & External context available to the agent, $C=(P,M,K)$. & \notesec{subsubsec:contextual_evolution} \\
$P$ & Prompts, planning rules, behavioral norms, and task constraints. & \notesec{subsubsec:contextual_evolution} \\
$M$ & Cross-task memory of experiences, facts, reflections, and execution records. & \notesec{subsubsec:contextual_evolution} \\
$K$ & Reusable skills, including workflows, scripts, and templates. & \notesec{subsubsec:contextual_evolution} \\
$\theta$ & Model parameters. & \notesec{subsubsec:parameter_evolution} \\
$\tau$ & Trajectories of the agent's interactions with its environment. & \notesec{subsubsec:parameter_evolution} \\
$U$ & Learning rule that updates $\theta$ using trajectories $\tau$ and feedback $R$. & \notesec{subsubsec:parameter_evolution} \\
$\Sigma$ & Operational scaffold of an agent whose model has parameters $\theta$. & \notesec{subsec:rsi} \\

\notegroup{Chip design and verification}
$A$ & Design artifact, such as a specification, RTL implementation, netlist, or GDSII layout. & \hyperref[fig:suy_fig]{Fig.~\ref*{fig:suy_fig}} \\
$V_{\mathrm{EDA}}$ & Deterministic EDA verification of design artifacts. & \hyperref[fig:suy_fig]{Fig.~\ref*{fig:suy_fig}} \\
\bottomrule
\end{tabularx}
\end{table}









\end{document}